\documentclass[10pt,twocolumn,letterpaper]{article}

\usepackage[pagenumbers]{cvpr} 

\usepackage{xcolor}
\usepackage{colortbl}      
\usepackage{arydshln}
\usepackage[most]{tcolorbox}
\usepackage{enumitem}
\usepackage{booktabs}
\usepackage{array}
\newcolumntype{?}{!{\color{black!18}\vrule width 0.4pt}}
\newcommand{\tabsetup}{\renewcommand{\arraystretch}{1.15}}
\newcolumntype{F}{>{\columncolor{frozenrow}}c}
\usepackage{adjustbox}
\usepackage{multirow}
\usepackage{makecell}
\usepackage{graphicx}
\usepackage{soul}
\usepackage[normalem]{ulem}
\usepackage{placeins}      

\usetikzlibrary{positioning,arrows.meta}

\definecolor{hdrblue}{HTML}{E8F1FA}
\definecolor{hdrpeach}{HTML}{FCEEE2}
\newcommand{\divrow}[1]{\multicolumn{2}{c}{\textcolor{gray}{\textsc{\scriptsize #1}}}}

\definecolor{shadecolor}{RGB}{255,255,200}
\definecolor{scriptblue}{RGB}{31,119,180}
\definecolor{scriptgreen}{RGB}{44,160,44}
\definecolor{scriptred}{RGB}{214,39,40}

\newcommand{\negresult}[1]{{\textcolor{lossrose}{\textbf{#1}}}}

\definecolor{diagBack}{HTML}{FBEEF3}\definecolor{diagAccent}{HTML}{B4537A}
\definecolor{restBack}{HTML}{EAF6F1}\definecolor{restAccent}{HTML}{3E8E73}
\definecolor{useBack}{HTML}{FDF1EA}\definecolor{useAccent}{HTML}{C9734A}
\definecolor{lfBack}{HTML}{F4F1FA}\definecolor{lfAccent}{HTML}{8E7CC3}
\definecolor{resBack}{HTML}{EAF2FB}\definecolor{resAccent}{HTML}{3D6FB0}
\newtcolorbox{summarybox}[3]{colback=#1, colframe=#1, boxrule=0pt, arc=4pt,
  left=6pt, right=6pt, top=5pt, bottom=5pt,
  before upper={{\bfseries\color{#2}#3.}~}}

\definecolor{gaingreen}{RGB}{0,128,96}
\definecolor{lossrose}{HTML}{B4537A}
\definecolor{oursrow}{HTML}{EAF6F1}
\definecolor{frozenrow}{HTML}{FBFBFA}
\definecolor{grouphead}{HTML}{7A7A7A}
\newcommand{\gain}[1]{{\scriptsize\textcolor{gaingreen}{$\uparrow$#1}}}

\newcommand{\grp}[1]{{\scriptsize\color{grouphead}\textsc{#1}}}

\usepackage{pifont}
\newcommand{\cmark}{\ding{51}}
\newcommand{\xmark}{\ding{55}}

\newcommand{\gainup}[1]{{\color{gaingreen}+#1\%}}
\newcommand{\gaindn}[1]{{\color{lossrose}\textminus#1\%}}

\newcommand{\hb}{{\scriptsize\color{grouphead}$\uparrow$}}

\usepackage{fontawesome5}

\definecolor{labelred}{RGB}{190,70,70}

\newcommand{\expheading}[1]{%
  \par\refstepcounter{subsubsection}%
  \addcontentsline{toc}{subsubsection}{\protect\numberline{\thesubsubsection}#1}%
  \noindent\textbf{\thesubsubsection\quad #1}\hspace{0.5em}}

\usepackage{xspace}
\newcommand{\molmo}{Molmo2-4B\xspace}

\newcommand{\qwenthreefivenine}{Qwen3.5-9B\xspace}
\newcommand{\qwenthreefivefour}{Qwen3.5-4B\xspace}
\newcommand{\llava}{LLaVA-OneVision-2-8B\xspace}
\newcommand{\internvideo}{InternVideo2.5-8B\xspace}

\newcommand{\useloss}{order\xspace}
\newcommand{\name}{ReGAIN\xspace}

\definecolor{hdTB}{HTML}{E3F6FF}  
\definecolor{hdVG}{HTML}{F0F1FF}  
\definecolor{hdTO}{HTML}{FFF0E1}  
\definecolor{hdTC}{HTML}{FFEDEA}  
\definecolor{hdVI}{HTML}{FFEDFA}  
\definecolor{chancerow}{HTML}{FBFBFA}   
\newcolumntype{M}{w{c}{5.4em}}       
\newcolumntype{W}{w{c}{7.6em}}       
\newcommand{\gbox}[1]{\rlap{\,#1}}   
\newcommand{\refrow}[1]{{\color{grouphead}#1}}

\newcommand{\expsep}{\par\vspace{6pt}{\color{black!15}\hrule height 0.4pt}\vspace{8pt}}

\usepackage{float}

\definecolor{exfill}{HTML}{F5F5F7}
\definecolor{exedge}{HTML}{E2E2E7}
\definecolor{exright}{HTML}{2E8B57}
\definecolor{exmuted}{HTML}{555555}

\definecolor{qualgood}{HTML}{1B8A5A}
\definecolor{qualbad}{HTML}{C0392B}
\definecolor{qualframe}{HTML}{D5DBE3}
\definecolor{qualbase}{HTML}{F3F4F6}
\definecolor{qualours}{HTML}{EAF6EF}
\newcommand{\good}[1]{\textcolor{qualgood}{#1}}
\newcommand{\bad}[1]{\textcolor{qualbad}{#1}}
\newcommand{\neu}[1]{\textcolor{black!70}{#1}}
\newcommand{\hit}{\textcolor{qualgood}{$\checkmark$}}
\newtcolorbox{qualbox}[1]{enhanced, colback=white, colframe=qualframe, boxrule=0.6pt, arc=2pt,
  left=6pt, right=6pt, top=5pt, bottom=5pt, fontupper=\footnotesize,
  title={\small\textbf{#1}}, coltitle=black, colbacktitle=qualbase, toptitle=2pt, bottomtitle=2pt}
\newtcolorbox{qualpanel}[2]{enhanced, colback=#2, colframe=#2, boxrule=0pt, arc=2pt,
  left=5pt, right=5pt, top=4pt, bottom=4pt, fontupper=\footnotesize, title={#1},
  coltitle=black, colbacktitle=#2, fonttitle=\footnotesize\bfseries, toptitle=1pt, bottomtitle=0pt, titlerule=0pt}
\newcommand{\qualscore}[1]{{\scriptsize\textcolor{black!60}{#1}}}
\newcommand{\qualsec}[1]{\par\smallskip\textcolor{black!55}{\textsc{\scriptsize #1}}\par\smallskip}
\newcounter{judgeitem}
\newenvironment{judgelist}{\begin{list}{\arabic{judgeitem}.}{\usecounter{judgeitem}\setlength{\leftmargin}{12pt}\setlength{\labelsep}{3pt}\setlength{\labelwidth}{9pt}\setlength{\itemsep}{0pt}\setlength{\parsep}{0pt}\setlength{\topsep}{1pt}}}{\end{list}}

\newtcolorbox{exbox}[1]{enhanced, colback=exfill, colframe=exedge, boxrule=0.5pt, arc=5pt,
  left=6pt, right=6pt, top=5pt, bottom=5pt, fontupper=\small,
  title={#1}, fonttitle=\small\bfseries, coltitle=black, colbacktitle=exedge,
  toptitle=1pt, bottomtitle=1pt}

\newcommand{\exnote}[1]{\textcolor{exmuted}{#1}}                 
\newcommand{\exright}[1]{\textcolor{exright}{#1\,\checkmark}}    
\newcommand{\exq}[2]{\par\smallskip\noindent\textbf{#1:} #2\par}
\newcommand{\exopts}[1]{{\noindent\color{exmuted}#1\par}}  
\newcommand{\exans}[1]{\noindent\exnote{Answer:} #1\par}

\newenvironment{exscoring}
  {\par\medskip\noindent\textcolor{exmuted}{\textbf{Scoring}}\par\color{exmuted}%
   \begin{itemize}[nosep, leftmargin=1.1em, label={\textbullet}, topsep=1pt]}
  {\end{itemize}}
\newcommand{\exmetric}[1]{\textbf{#1:}}

\newcommand{\miss}{\textcolor{qualbad}{$\times$}}

\newcommand{\semtimeline}[9]{%
  \begin{tikzpicture}[x=0.62\linewidth/#1, y=0.42cm, font=\scriptsize]
  \foreach \r/\lab in {0/Ground truth, 1/\molmo{}, 2/\molmo{} + ReGAIN (ours)} {
    \node[anchor=east] at (-0.02*#1,-\r) {\lab};
    \fill[black!7, rounded corners=1pt] (0,-\r-0.28) rectangle (#1,-\r+0.28);}
  \fill[black!55, rounded corners=1pt] (#2,-0.28) rectangle (#3,0.28);
  \fill[qualbad!70, rounded corners=1pt] (#4,-1.28) rectangle (#5,-0.72);
  \fill[qualgood, rounded corners=1pt] (#6,-2.28) rectangle (#7,-1.72);
  \node[anchor=west, text=black!60] at (1.02*#1,0) {[#2, #3]\,s};
  \node[anchor=west, text=black!60] at (1.02*#1,-1) {[#4, #5]\,s, IoU #8};
  \node[anchor=west, text=black!60] at (1.02*#1,-2) {[#6, #7]\,s, IoU #9};
  \draw[black!40] (0,-2.55) -- (#1,-2.55);
  \node[anchor=north, text=black!55] at (0,-2.55) {0\,s};
  \node[anchor=north, text=black!55] at (#1,-2.55) {#1\,s};
  \end{tikzpicture}}

\definecolor{catbase}{HTML}{EB6834}
\definecolor{catours}{HTML}{2A78D6}
\newsavebox{\markbasebox}
\newsavebox{\markoursbox}
\sbox{\markbasebox}{\tikz[baseline=-0.55ex]\draw[catbase, line width=0.9pt, fill=white] (0,0) circle (0.5ex);}
\sbox{\markoursbox}{\tikz[baseline=-0.55ex]\draw[catours, line width=0.9pt, fill=catours] (0,0) circle (0.5ex);}
\DeclareRobustCommand{\markbase}{\usebox{\markbasebox}}
\DeclareRobustCommand{\markours}{\usebox{\markoursbox}}

\makeatletter
\def\cvprsubsubsect#1{\cvprsubsubsection[#1]{\texorpdfstring{\hskip -1em.~}{}#1}}
\makeatother

\definecolor{cvprblue}{rgb}{0.21,0.49,0.74}
\usepackage[pagebackref,breaklinks,colorlinks,allcolors=cvprblue]{hyperref}

\def\confName{CVPR}
\def\confYear{2027}

\title{Seen, Forgotten, Regained: Label-Free Temporal Structure Recovery in MLLMs}

\author{
Xavier Thomas$^{1,*}$ \quad
Shraman Pramanick$^{2}$ \quad
Hoang Nguyen$^{1}$ \\
Subhashini Venugopalan$^{3}$ \quad
Makarand Tapaswi$^{4}$ \quad
Deepti Ghadiyaram$^{1}$ \\[0.6em]
{\normalsize $^{1}$Boston University \quad
$^{2}$Adobe Research \quad
$^{3}$Google Research \quad
$^{4}$CVIT, IIIT Hyderabad, India} \\[0.3em]
{\small $^{*}$Corresponding author: \texttt{xthomas@bu.edu}}
}

\begin{document}

\addtocontents{toc}{\protect\setcounter{tocdepth}{-1}}

\twocolumn[{%
\renewcommand\twocolumn[1][]{#1}%
\maketitle
\begin{center}
  \centering
  \vspace{-0.8em}
  \captionsetup{type=figure}
  \includegraphics[width=\textwidth]{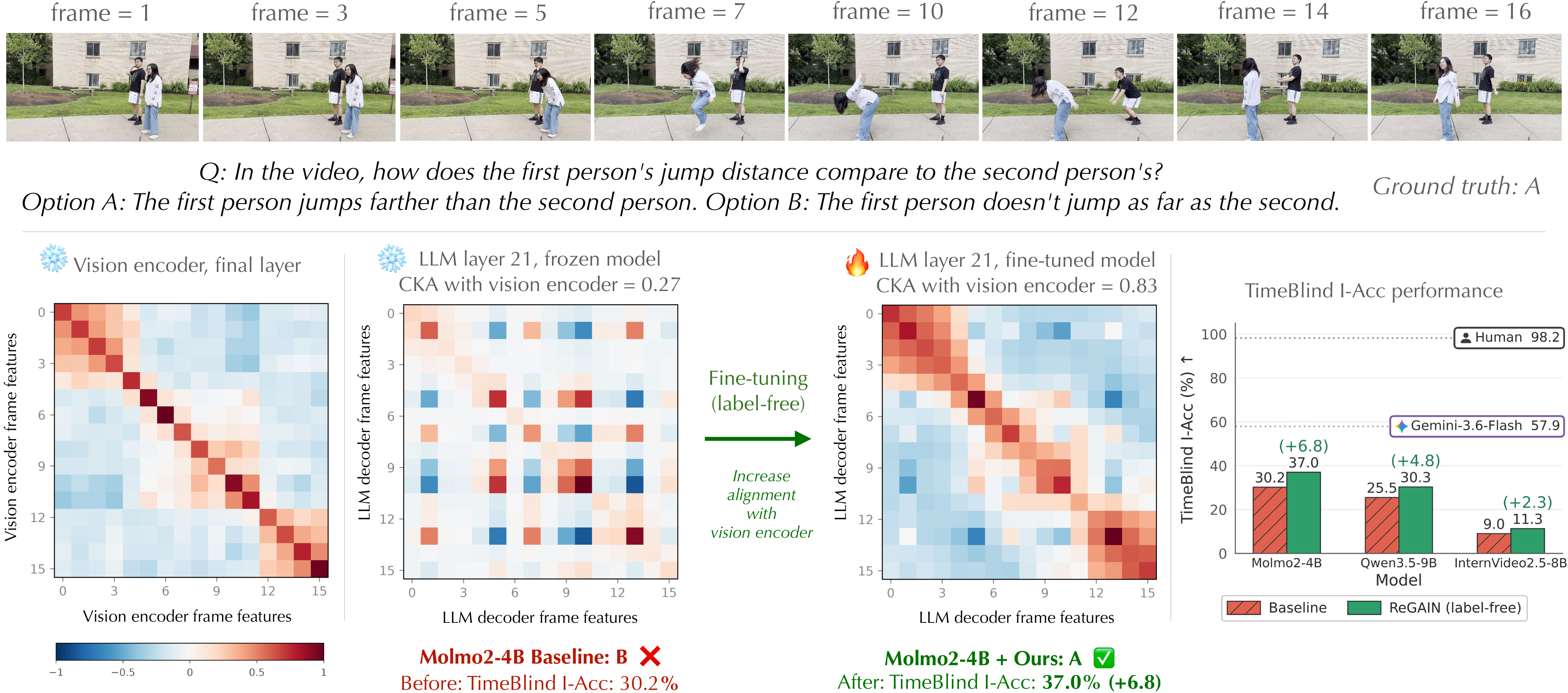}
      \caption{\textbf{Seen, Forgotten, Regained.} The temporal structure encoded by an MLLM's vision encoder fades inside its LLM; our method, \name, recovers it using the model's own vision encoder. Top: a TimeBlind~\cite{timeblind} video and its question. Bottom left: centered Gram matrices (frame-to-frame similarity, scaled to $[-1, 1]$ for visualization) in the vision encoder and at layer 21 of Molmo2-4B's~\cite{molmo2} LLM, before and after fine-tuning (one layer shown for illustration). The similarity between the vision encoder and this layer, measured by centered kernel alignment (CKA), rises from $0.27$ to $0.83$ for this video, and the fine-tuned model answers correctly. Bottom right: TimeBlind instance accuracy (I-Acc) improves across MLLMs, by $+6.8\%$ on Molmo2-4B.}
  \label{fig:teaser}
\end{center}%
}]

\begin{abstract}

Shown two videos with the same content but different temporal structure, Multimodal LLMs (MLLMs) struggle to tell them apart. Motivated by the Platonic Representation Hypothesis, we ask: is the temporal information captured by the vision encoder preserved throughout all layers of the language decoder? To this end, we 
measure the alignment  between the visual representations from the MLLM's vision encoder and its language decoder and find that alignment is weak, especially in the LLM decoder's middle layers. 
Building on this, we test if increasing this alignment improves temporal reasoning, and propose \textbf{\name}, a self-supervised fine-tuning method that requires no architectural changes.
Across six MLLMs, our method yields gains of up to \textbf{\gainup{7.2}} on the TimeBlind benchmark and an average gain of \textbf{\gainup{4.4}} across five benchmarks on Molmo2-4B.
Notably, without using any labels, our method nearly doubles the gains of supervised fine-tuning on the same videos, and further improves on post-trained models for temporal understanding. These results suggest that the Platonic Representation Hypothesis could be used as a practical lever for improving reasoning in MLLMs. Project page: \href{https://xthomasbu.github.io/ReGAIN/}{xthomasbu.github.io/ReGAIN}
\end{abstract}

\section{Introduction} \label{sec:intro}
Infants as young as four months distinguish forward from reversed physical events such as the pouring of liquids~\cite{friedman2002}. Yet today's Multimodal LLMs (MLLMs), which excel at complex image-based tasks~\cite{mmmu}, still struggle to reason about time, and often cannot tell whether a video plays forward or backward, or in which order its events happen~\cite{seeingaot, timeblind, tracingaot}. Most open-weight MLLMs~\cite{llava, qwen25, qwen3, qwen35, llavaonevision, internvideo, internvl, molmo2} connect a pre-trained vision encoder to a pre-trained LLM through a lightweight connector, and are then trained on multimodal instruction data in one or more stages. Crucially, standard visual instruction tuning supervises \textit{only} next-token text prediction~\cite{llava}, and thus gives the LLM no explicit signal to preserve what the vision encoder has seen. \citet{hiddenplainsight} find that MLLMs perform far worse than their own vision encoders on simple vision-centric questions, such as which of two objects is closer to the camera, suggesting that the bottleneck lies in the LLM rather than in the vision encoder. Likewise, on videos, notice in Fig.~\ref{fig:teaser} how Molmo2-4B~\cite{molmo2} cannot tell whether the first person jumps farther than the second, and most MLLMs fall well behind humans on such tasks~\cite{timeblind}. This raises the question: is temporal information \textit{seen} by the vision encoder, then \textit{forgotten} by the language decoder, and whether this contributes to their poor temporal reasoning?

We approach this question through the Platonic Representation Hypothesis~\cite{huh2024platonic, sharedgeometry}, which suggests that models trained on different modalities converge toward a shared representation geometry. This convergence emerges even in vision and language models trained separately, without paired image--text data~\cite{sharedgeometry, maniparambil2024, herbst2026does, huh2024platonic}. 
If this holds for MLLMs, frames of a video that are similar in the vision encoder should remain similar in the language decoder. 
To test this, we first compute how similar each frame is to every other frame in the vision encoder.
These feature similarities reveal which moments resemble each other and which do not, and thus how the video changes over time. We call this pattern the \emph{temporal structure} of the video (Fig.~\ref{fig:teaser}). Next, we ask whether each layer of the language decoder preserves this temporal structure. To measure this, we use centered kernel alignment (CKA)~\cite{ckadnn}, a similarity measure between two representations of the same inputs, in our case the frames of a video. 
CKA suits this purpose because it compares how the frames relate to each other within each representation, rather than comparing the features directly. Thus, we can compare the vision encoder and the LLM even though their features live in different spaces~\cite{maniparambil2024}.
Surprisingly, across different MLLMs, we find that the LLM only partially preserves the temporal structure of the vision encoder (Sec.~\ref{sec:analysis} and Fig.~\ref{fig:cka_llm}). This suggests that the temporal structure of a video, though \textit{seen} by the vision encoder, is partly \textit{forgotten} by the language decoder.

Building on this, we investigate whether increasing the CKA alignment between the vision encoder and the LLM could be a way to infuse the temporal structure into the language decoder. 
To this end, we propose \textbf{\name} (\textbf{RE}storing \textbf{G}ram \textbf{A}lignment \textbf{IN} MLLMs), a simple fine-tuning method with two objectives (Fig.~\ref{fig:method}).
The first, an \textit{alignment loss}, restores the temporal structure in the LLM layers where it is weakest by increasing their CKA with the model's own vision encoder (Sec.~\ref{sec:restore}).
However, alignment alone does not guarantee that the decoder will use the infused temporal structure, as next-token prediction does not require it~\cite{viral, shapeoftime}. To address this, we add a second objective, the \textit{\useloss} loss, which forces the LLM's final-token representation to change when the input frames are reordered, so that the model uses the aligned temporal structure.

Unlike most prior temporal post-training methods, which train on labeled answers or captions~\cite{videor1, seeingaot, shapeoftime}, \name is \emph{self-supervised}, as its training signal for both objectives comes entirely from the video itself and the model’s own vision encoder.  We show that \name 
improves temporal reasoning across six MLLMs from four model families, ranging from 4B to 9B parameters. The gains are largest on the Molmo2~\cite{molmo2} models, where the CKA alignment is lowest to begin with, reaching up to \gainup{7.2} on TimeBlind~\cite{timeblind}. Beyond question answering, \name also improves how well the model localizes events in time, and further improves MLLMs already post-trained for temporal reasoning. Crucially, these gains come \emph{without} degrading performance on general video, image, and captioning tasks. In summary, we make the following contributions:
\begin{itemize}
    \item We show that \textbf{MLLM language decoders only partially preserve their vision encoders’ temporal structure}, likely contributing to poor temporal reasoning (Sec.~\ref{sec:analysis}).
    \item We propose \name, \textbf{a self-supervised fine-tuning method} that requires no architectural changes and can be applied on top of existing MLLMs (Sec.~\ref{sec:approach}).
    \item \name \textbf{improves temporal reasoning across six MLLMs from four model families}, by up to \gainup{7.2} on TimeBlind I-Acc (on Molmo2-8B), while preserving general reasoning capabilities. Notably, on \molmo, it nearly doubles the gains obtained by supervised fine-tuning on the same training videos (Sec.~\ref{sec:main_results} and ~\ref{sec:5_analysis}).
    \item Our analysis shows that \name \textbf{improves how the visual tokens in the LLM represent temporal order} over the baseline. Linear probes on them distinguish actions differing only in their order, such as \textit{opening} vs.\ \textit{closing} a door~\cite{cia}, up to $8\%$ more accurately (Sec.~\ref{sec:5_analysis}).
\end{itemize}

\section{Related Work}
\label{sec:related}

\noindent \textbf{Temporal understanding in MLLMs.}
MLLMs have achieved strong results on video question answering~\cite{molmo2, qwen3, qwen35, internvideo, llavaonevision, videollava, Maaz2023VideoChatGPT, cheng2024videollama}, but often fail on questions about the order of events~\cite{tempcompass, tomato, TVBench, vinoground, timeblind, video-index}. \citet{pixeldynamics} argue that these failures arise because MLLMs answer from learned priors about how events usually unfold, rather than from the motion in the video. \citet{tracingaot} show that video encoders encode the arrow of time, i.e., whether a video plays forward or backward, but that the connector can lose this information before it reaches the LLM. We extend this analysis to the LLM, and measure how well each of its layers preserves the temporal structure of the vision encoder.

\noindent \textbf{Improving temporal understanding in MLLMs.}
Recent methods improve the temporal understanding of MLLMs by changing either their architecture or their training. \citet{tracingaot} replace the connector with one that preserves the order of frames. Video-R1~\cite{videor1} uses reinforcement learning to reward the model when it answers more accurately on ordered frames than on shuffled frames. 
Similarly, ArrowRL~\cite{seeingaot} rewards the model when its response to a video differs from that of the same video played in reverse. 
VT-Contrast~\cite{shapeoftime} adds a contrastive loss that pushes the video tokens in the late LLM layers away from those of the same video with its frames shuffled. However, these methods train on labeled answers or captions. 
Visual Jigsaw~\cite{visualjigsaw} avoids labels by shuffling the clips of a video and using reinforcement learning to reward the model for writing out their original order. This follows a long line of self-supervised video learning that uses temporal order as a training signal~\cite{misra2016shuffle, wei2018arrow, dorkenwald2022scvrl, testoftime, oddone, jennitransform}.
Like prior work~\cite{shapeoftime, testoftime}, we use a contrastive loss, but apply it to the final token in the last layer of the LLM~\cite{tara}, such that this token representation changes when the frames of a video are reordered.
Moreover, our training signal comes only from reordered copies of each video and the model's own vision encoder, rather than from labels or rewards on the model's response.

\noindent \textbf{Representation alignment in MLLMs.}
Since MLLMs are typically trained only to predict text, the LLM may lose or fail to use visual details encoded by the vision encoder~\cite{viral, hiddenplainsight, lostinembeddings}. Several works therefore add a loss on the visual tokens within the LLM. VIRAL~\cite{viral} aligns the visual tokens of an intermediate LLM layer with the features of a frozen DINOv2~\cite{dinov2} model, following representation alignment in diffusion models~\cite{repa}. ROSS~\cite{ross} trains the LLM to reconstruct frozen VAE latents of the input image from its visual tokens. However, both methods are designed for images rather than videos. In video generation, VideoREPA~\cite{videorepa} matches the similarities between tokens, within and across frames, to those of a frozen VideoMAEv2 encoder~\cite{videomae2}, improving the physical plausibility of the generated videos. Other works study how well the representations of separate vision and language models align on images~\cite{huh2024platonic, maniparambil2024, sharedgeometry, herbst2026does}. 
In contrast, we measure this alignment for videos, inside each MLLM (Sec.~\ref{sec:fades}), and align the frame-to-frame similarities in the LLM with those in the model's own vision encoder.
\section{Where Does Temporal Structure Go?}
\label{sec:analysis}
Motivated by the Platonic Representation Hypothesis~\cite{huh2024platonic}, we expect the representations of the vision encoder and the LLM to align, even though they live in different spaces. In this section, we test whether this alignment holds for videos and for MLLMs after instruction tuning~\cite{llava}, and whether a drop in alignment could offer an explanation for why MLLMs struggle with temporal tasks. We first introduce MLLMs and centered kernel alignment (CKA), used to measure the alignment between the vision encoder and the LLM (Sec.~\ref{sec:prelims}), and then present our findings (Sec.~\ref{sec:fades}).
\subsection{Preliminaries}
\label{sec:prelims}

\paragraph{Multimodal Large Language Models (MLLMs).}
MLLMs~\cite{qwen25, qwen35, internvideo, molmo2, llava, llavaonevision} consist of a vision encoder, a connector, and an LLM. Given a video of $T$ frames, the vision encoder extracts per-frame~\cite{molmo2, internvideo} or spatio-temporal~\cite{qwen3, qwen25, qwen35, llavaonevision} features of dimension $d_{\text{vis}}$ for the $P$ patches of each frame. 
Let $V_t \in \mathbb{R}^{P \times d_{\text{vis}}}$ denote the patch features of frame $t \in \{1, \dots, T\}$ that the vision encoder passes to the connector.\footnote{For MLLMs that merge consecutive frames~\cite{qwen3, qwen25, qwen35}, $t$ indexes the merged frames, e.g., $16$ sampled frames yield $8$ merged frames for Qwen3.5.}
The connector maps these features to $N$ visual tokens per frame of dimension $d_{\text{LLM}}$.
The LLM, with $L$ layers, then processes them together with the text prompt. Let $H^{(\ell)}_t \in \mathbb{R}^{N \times d_{\text{LLM}}}$ denote the visual tokens of frame $t$ at layer $\ell \in \{1, \dots, L\}$.

\noindent \textbf{Centered kernel alignment (CKA).}
CKA~\cite{ckadnn} measures the similarity between two representations of the same set of samples, such as the activations of two layers of a neural network, or the image and text embeddings of the same image--caption pairs~\cite{huh2024platonic, maniparambil2024}.
Consider $n$ samples with representations $X \in \mathbb{R}^{n \times d_X}$ and $Y \in \mathbb{R}^{n \times d_Y}$ of feature dimensions $d_X$ and $d_Y$.
We first compute the similarity between every pair of samples \textit{within} each representation, given by the Gram matrices $K_X = XX^\top$ and $K_Y = YY^\top$ of the centered representations, such that $K_X, K_Y \in \mathbb{R}^{n \times n}$. CKA then compares the two matrices,
\begin{equation}
    \mathrm{CKA}(X, Y) = \frac{\langle K_X, K_Y \rangle_F}{\|K_X\|_F \, \|K_Y\|_F},
    \label{eq:cka}
\end{equation}
where $\langle \cdot, \cdot \rangle_F$ and $\|\cdot\|_F$ denote the Frobenius inner product and norm. Following~\citet{nguyen2020wide}, we use the unbiased estimator~\cite{song2012feature} for Eq.~\eqref{eq:cka}, which is suited for few samples. CKA is at most $1$, where $1$ indicates that both representations have the same similarity structure.
Since both Gram matrices are $n \times n$ regardless of $d_X$ and $d_Y$, CKA can compare representations of different dimensions, such as those of the vision encoder and the LLM (Fig.~\ref{fig:teaser}).
To this end, we represent each frame $t$ by a single vector, the mean of the $P$ patch features in $V_t$ for the vision encoder, and the mean of the $N$ visual tokens in $H^{(\ell)}_t$ for layer $\ell$ of the LLM.
Stacking these vectors over all $T$ frames gives $X \in \mathbb{R}^{T \times d_{\text{vis}}}$ and $Y^{(\ell)} \in \mathbb{R}^{T \times d_{\text{LLM}}}$, whose Gram matrices $K_X$ and $K_Y^{(\ell)}$ contain the similarity between every pair of frames in their representation space. CKA then measures their similarity.

\subsection{Temporal structure inside the LLM}
\label{sec:fades}
\begin{figure}[t]
  \centering
  \includegraphics[width=\columnwidth]{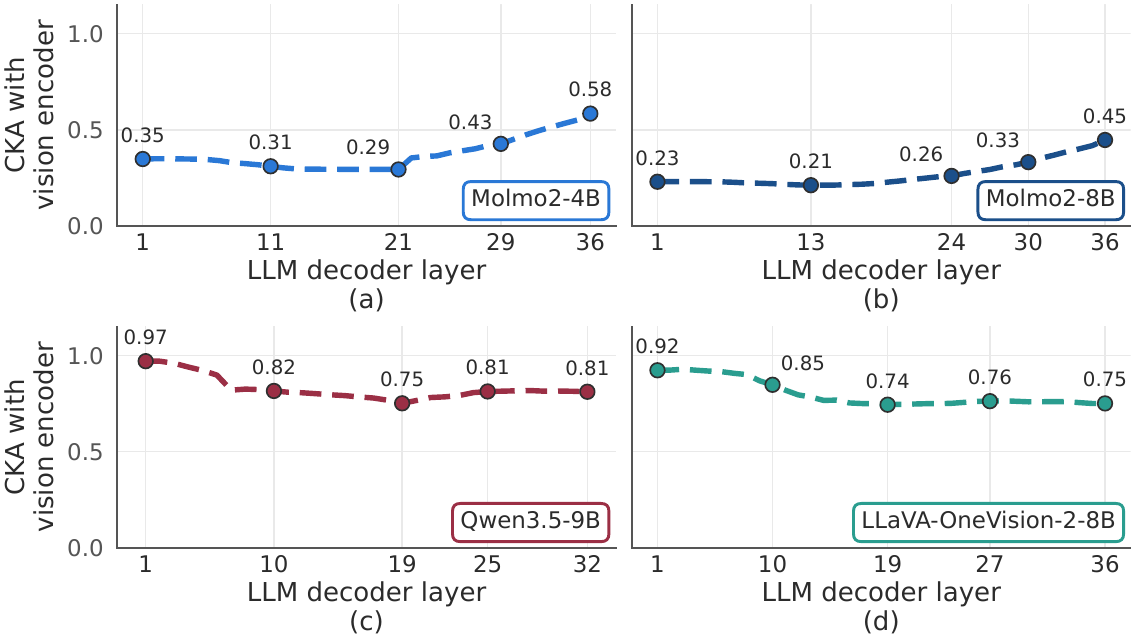}
  \vspace{-2.0em}
  \caption{\textbf{CKA between the vision encoder and each LLM layer,} averaged over $1{,}000$ held-out videos. Higher CKA means the LLM layer better preserves the temporal structure of the vision encoder. In all four models, alignment is low or weakest in the middle layers of the LLM.
}
\vspace{-1.2em}
  \label{fig:cka_llm}
\end{figure}

\noindent\textbf{Setup.} We present the CKA trends of four MLLMs from three model families, namely \molmo~\cite{molmo2}, Molmo2-8B~\cite{molmo2}, Qwen3.5-9B~\cite{qwen35}, and LLaVA-OneVision-2-8B~\cite{llavaonevision} (Fig.~\ref{fig:cka_llm}). 
For each video, we sample $T{=}16$ frames and compute $\mathrm{CKA}(X, Y^{(\ell)})$ at each LLM layer $\ell$ with the vision encoder (Sec.~\ref{sec:prelims}).
We report the average CKA over a validation split of 1,000 held-out videos (Sec.~\ref{sec:implementation}).

\noindent\textbf{Findings.}
As shown in Fig.~\ref{fig:cka_llm}a, the CKA of \molmo remains low throughout the LLM, decreasing slightly from $0.35$ at the first layer to a minimum of $\negresult{0.29}$ at layer 21 (of 36), and rising to only $0.58$ at the last layer. Molmo2-8B follows the same trend with an even lower CKA (Fig.~\ref{fig:cka_llm}b). 
In contrast, Qwen3.5-9B and LLaVA-OneVision-2-8B start with a much higher CKA ($0.97$ and $0.92$ at the first layer) and dip to $0.75$ and $0.74$ in their middle layers (Fig.~\ref{fig:cka_llm}c--d).
We report the same analysis for \qwenthreefivefour~\cite{qwen35}, \internvideo~\cite{internvideo}, and other post-trained MLLMs~\cite{shapeoftime, seeingaot, visualjigsaw} in the Appendix.

\begin{figure}[t]
  \centering
  \includegraphics[width=0.90\columnwidth]{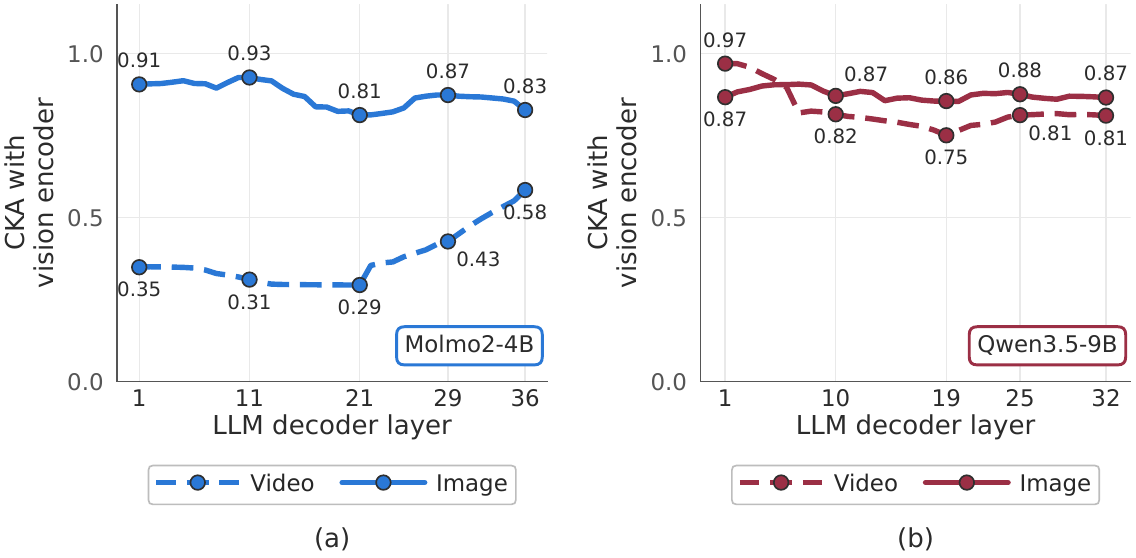}
  \vspace{-0.8em}
    \caption{\textbf{CKA between the vision encoder and each LLM layer for videos and images,} in (a) \molmo and (b) \qwenthreefivenine. For videos, CKA is computed across the $16$ frames of each video, averaged over $1{,}000$ held-out videos; for images, across $16$ random MMMU~\cite{mmmu} images, averaged over $1{,}000$ subsets. In both models, image CKA remains high, whereas video CKA is low or drops in the middle layers.}
  \label{fig:cka_image_video}
  \vspace{-1.2em}
\end{figure}

\noindent\textbf{Is this drop specific to videos?}
We repeat the analysis for \molmo and \qwenthreefivenine on $900$ images from MMMU~\cite{mmmu}, averaging the patch features of the vision encoder and the visual tokens of each LLM layer into one vector per image. To match the $16$ frames per video, we compute CKA on random subsets of $16$ images and average it over $1{,}000$ subsets. The Gram matrices thus capture the similarity between different images instead of between the frames of a video, and CKA measures if images that are similar in the vision encoder stay similar in the LLM.

For both \molmo and \qwenthreefivenine, CKA across images remains high throughout the LLM, between $0.81$ and $0.93$ for \molmo and between $0.86$ and $0.88$ for \qwenthreefivenine (Fig.~\ref{fig:cka_image_video}). Computing CKA over all $900$ images instead also gives similar values (Appendix). In contrast, the CKA across the frames of a video stays low for \molmo and drops from $0.97$ to $0.75$ in the middle layers of \qwenthreefivenine, falling below the CKA across images.


This suggests that the LLM preserves how different images relate to each other better than how the frames of a video relate to each other. 
Though not fully understood, the Molmo2 models have a much lower video CKA than \qwenthreefivenine and \llava.
Whether these differences in CKA stem from architectural differences or the training data remains an open question. Given this finding, we ask whether raising the CKA between the vision encoder and the LLM, especially where it is lowest, improves performance on temporal tasks.


\section{Approach}
\label{sec:approach}

\begin{figure}[t]
  \centering
  \includegraphics[width=\columnwidth]{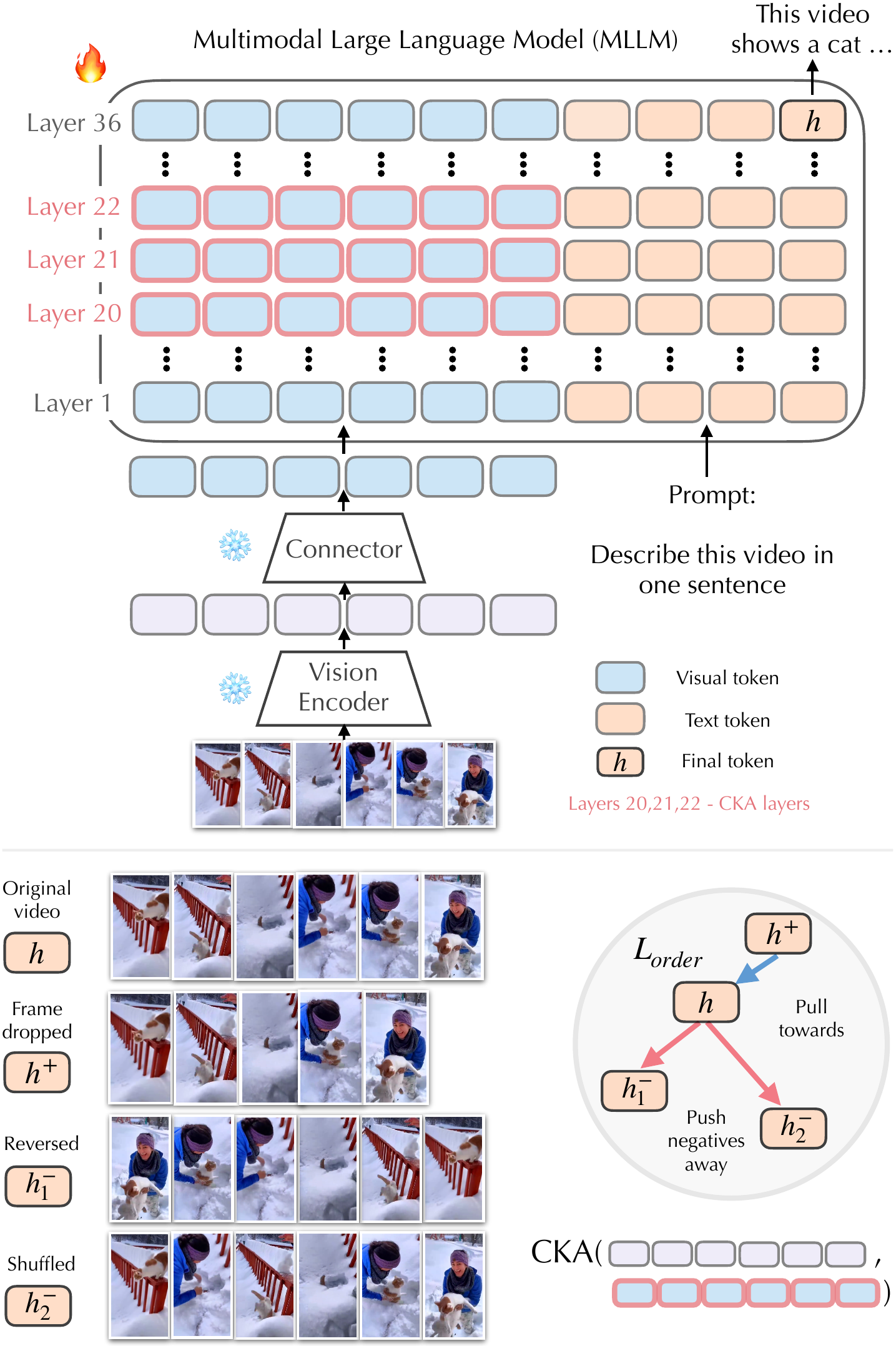}
  \vspace{-1.8em}
    \caption{\textbf{Overview of \name.} We fine-tune all LLM layers of an MLLM with LoRA~\cite{lora}, keeping the vision encoder and connector frozen. Top: $\mathcal{L}_{\text{align}}$ increases the CKA between the vision encoder and the visual tokens (outlined in pink) of the LLM layers where CKA is lowest in the baseline model (e.g., layers 20--22 of Molmo2-4B; Sec.~\ref{sec:restore}). Bottom left: the original video, its three views, and their final token representations. Bottom right: $\mathcal{L}_{\text{\useloss}}$ (Sec.~\ref{sec:use}) pulls $h$ (original video) toward $h^{+}$ (one frame dropped) and away from $h^{-}_1$ (reversed) and $h^{-}_2$ (shuffled).}
  \label{fig:method}
  \vspace{-1.4em}
\end{figure}

Next, we formulate our label-free objectives with the goal of restoring the temporal structure of the vision encoder within the LLM (Fig.~\ref{fig:method}). Our first objective increases the CKA alignment with the vision encoder in the LLM layers where it is weakest (Sec.~\ref{sec:restore}). Our second objective encourages the model to use this infused temporal structure (Sec.~\ref{sec:use}). Finally, a Kullback--Leibler (KL) divergence term helps retain the model's next-token generation capability (Sec.~\ref{sec:objective}).

\subsection{Restoring temporal structure}
\label{sec:restore}

In our first objective, the \emph{alignment} loss, we increase the CKA alignment between the representations of the vision encoder and the LLM layers (Sec.~\ref{sec:prelims}). This raises two design choices: which layers to align and by how much.

\noindent\textbf{Which layers?}
We refer to the original MLLM, before any fine-tuning, as the \emph{baseline} model. As shown in Sec.~\ref{sec:fades}, in most models, the temporal structure of the vision encoder is weakest in the middle layers of the LLM. 
Thus, for each model, we find the LLM layer with the lowest CKA in the baseline model. 
Since the dip in CKA spans several layers (Fig.~\ref{fig:cka_llm}), we compute our alignment loss on this layer and the layers directly before and after it, and denote these layers by $\mathcal{S}$. Note that while the alignment loss is computed only on $\mathcal{S}$, we fine-tune all layers of the LLM (Sec.~\ref{sec:objective}).

\noindent\textbf{How much to align?}
Rather than pushing the CKA at each layer $\ell \in \mathcal{S}$ to $1$, we increase it only until it reaches a target $\kappa_\ell$. Specifically, we set $\kappa_\ell$ to the average CKA of the baseline model at layer $\ell$ on a held-out set of videos (Fig.~\ref{fig:cka_llm}), increased by a margin $\delta$. This bounded target thus serves as a soft alignment, which raises the CKA of each layer by a controlled margin ($\delta$) above that of the baseline model.
For each video, the alignment loss then increases the CKA of each layer in $\mathcal{S}$ until it reaches its target $\kappa_\ell$:
\begin{equation}
    \mathcal{L}_{\text{align}} = \frac{1}{|\mathcal{S}|} \sum_{\ell \in \mathcal{S}} \max\!\big(0,\; \kappa_\ell - \mathrm{CKA}(X, Y^{(\ell)})\big).
    \label{eq:restore}
\end{equation}
$\max(0, \cdot)$ is zero whenever a layer is at or above its target.


\subsection{Putting temporal structure to use}
\label{sec:use}
Increasing the alignment 
alone does not ensure that the model uses the temporal structure when responding. Standard next-token prediction supervises only the generated text~\cite{viral, shapeoftime}, leaving the model free to answer temporal questions from its language priors~\cite{shapeoftime, pixeldynamics, cambrian1}. We therefore add a second objective on the representation of the \emph{final token} (Fig.~\ref{fig:method}). By training this token to change when the frames of a video are reordered, we encourage its representation to depend on the temporal order of events.

\noindent\textbf{Final token.}
We refer to the hidden state of the last prompt token at the last LLM layer $L$ as the \emph{final token}, denoted by $h \in \mathbb{R}^{d_{\text{LLM}}}$ (Fig.~\ref{fig:method}). As the \uline{last input token}, it attends to all preceding tokens, including the visual tokens of every frame, and is therefore expected to summarize the video~\cite{shapeoftime, tara}. We use the prompt \textit{``Describe this video in one sentence.''}, such that the final token is the representation from which the model starts to describe the video.

\noindent\textbf{How should the final token change?}
For each video, we construct one positive view (same order of events) and multiple negative views (different order of events). Following~\citet{shapeoftime}, the positive view drops one randomly chosen frame while keeping the remaining frames in order. The negative views reverse or randomly shuffle the frames (Fig.~\ref{fig:method}), and we denote this set of reorderings by $\mathcal{M}$. Let $h$, $h^{+}$, and $h^{-}_m$ denote the representations of the final tokens of the original video, the positive view, and the negative view obtained with reordering $m \in \mathcal{M}$, respectively.
We first measure how similar the original video is to each view by the cosine similarity of their final token representations:

\begin{equation}
    s^{+} = \cos(h, h^{+}), \qquad s^{-}_m = \cos(h, h^{-}_m).
    \label{eq:sim}
\end{equation}
We push $s^{+}$ to be high and every $s^{-}_m$ to be low using the InfoNCE contrastive objective~\cite{infonce, shapeoftime}. We refer to this as the \emph{\useloss loss}:
\begin{equation}
    \mathcal{L}_{\text{\useloss}} = -\log \frac{\exp(s^{+}/\tau)}{\exp(s^{+}/\tau) + \sum_{m \in \mathcal{M}} \exp(s^{-}_m/\tau)},
    \label{eq:use}
\end{equation}
where the temperature $\tau$ controls how sharply the loss separates the positive view from the negative views.  
Since each negative view contains the same frames and prompt as the original video, lowering $s^{-}_m$ trains the final token to depend on the order of the frames. 
The positive view keeps the final token similar when a single frame is dropped, so that it reacts to the frame order rather than to small changes.


\subsection{Preserving general understanding}
\label{sec:objective}
Our two objectives play complementary roles. The alignment loss (Sec.~\ref{sec:restore}) recovers the temporal structure of the video in the LLM, and the \useloss loss (Sec.~\ref{sec:use}) makes the final token sensitive to the order of the frames.
Since both change the representations of the LLM, we regularize the fine-tuned model toward the baseline model to preserve its general capabilities, following common practice in MLLM post-training~\cite{seeingaot, ouyang2022training}. For each video, the baseline model generates a caption for the prompt \textit{``Describe this video in one sentence.''}, and we compare the next-token predictions of both the fine-tuned and baseline models on this caption:
\begin{equation}
    \mathcal{L}_{\text{KL}} = \mathbb{D}_{\text{KL}}\big[\, p_\theta \,\|\, p_{\text{ref}} \,\big],
    \label{eq:kl}
\end{equation}
where $p_\theta$ and $p_{\text{ref}}$ are the next-token distributions of the fine-tuned and baseline (reference) models at each token of the caption, and the KL divergence is averaged over these tokens. This term encourages the fine-tuned model to keep the next-token predictions of the baseline model, and thus its captions. Without this term, the model could satisfy the alignment and \useloss losses by changing its representations in ways that disrupt the text it generates (Sec.~\ref{sec:5_analysis}).

\noindent The \textbf{overall objective} of \name is therefore,
\begin{equation}
    \mathcal{L} = \lambda_{\text{align}}\, \mathcal{L}_{\text{align}} + \lambda_{\text{\useloss}}\, \mathcal{L}_{\text{\useloss}} + \lambda_{\text{KL}}\, \mathcal{L}_{\text{KL}},
    \label{eq:total}
\end{equation}
where $\lambda_{\text{align}}$, $\lambda_{\text{\useloss}}$, and $\lambda_{\text{KL}}$ balance the contribution of each term. We fine-tune only the LLM, using LoRA~\cite{lora}, while the vision encoder and the connector remain frozen. 
We fine-tune all LLM layers, not just the alignment loss layers $\mathcal{S}$ (Sec.~\ref{sec:restore}), as their representations depend on all preceding layers, and the \useloss and KL losses act at the last layer.

\FloatBarrier 
\begin{table*}[t]
\centering
\footnotesize
\setlength{\tabcolsep}{4pt}
\renewcommand{\arraystretch}{1.08}
\tabsetup
\caption{\textbf{Results on temporal video benchmarks.} Top: six MLLMs before and after fine-tuning with \name (shaded). Middle: \name on top of the released checkpoints of three prior temporal post-training methods~\cite{seeingaot, visualjigsaw, shapeoftime}. \textcolor{labelred}{$^{\dagger}$}Trained with ground-truth question--answer pairs; Visual Jigsaw and \name use no labels. Bottom: other open- and closed-source MLLMs for reference. $\uparrow$: higher is better. Green: gain over the above row.}
\vspace{-1.0em}
\resizebox{\textwidth}{!}{%
\begin{tabular}{l?MMMM?MMM?W?W?W}
\toprule
 & \multicolumn{4}{c?}{\cellcolor{hdTB}TimeBlind~\cite{timeblind}}
 & \multicolumn{3}{c?}{\cellcolor{hdVG}Vinoground~\cite{vinoground}}
 & \cellcolor{hdTO}TOMATO~\cite{tomato} & \cellcolor{hdTC}TempCompass~\cite{tempcompass} & \cellcolor{hdVI}Video-Index~\cite{video-index} \\
Model & \cellcolor{hdTB}Acc\hb & \cellcolor{hdTB}Q-Acc\hb & \cellcolor{hdTB}V-Acc\hb & \cellcolor{hdTB}I-Acc\hb & \cellcolor{hdVG}Text\hb & \cellcolor{hdVG}Video\hb & \cellcolor{hdVG}Group\hb & \cellcolor{hdTO}Acc\hb & \cellcolor{hdTC}Overall\hb & \cellcolor{hdVI}Overall\hb \\
\midrule
\rowcolor{chancerow} \refrow{\textit{Random chance}} & \refrow{50.0}\gbox{} & \refrow{25.0}\gbox{} & \refrow{25.0}\gbox{} & \refrow{6.3}\gbox{} & \refrow{25.0}\gbox{} & \refrow{25.0}\gbox{} & \refrow{16.7}\gbox{} & \refrow{18.5}\gbox{} & \refrow{40.0}\gbox{} & \refrow{29.7}\gbox{} \\
\midrule
\multicolumn{11}{c}{\grp{Fine-tuned with our method}} \\
\midrule
Molmo2-4B~\cite{molmo2} & 70.0\gbox{} & 42.7\gbox{} & 53.4\gbox{} & 30.2\gbox{} & 51.2\gbox{} & 33.4\gbox{} & 19.2\gbox{} & 38.0\gbox{} & 72.6\gbox{} & 21.1\gbox{} \\
\rowcolor{oursrow} \quad + \name & \textbf{72.9}\gbox{\gain{2.9}} & \textbf{49.6}\gbox{\gain{6.9}} & \textbf{58.9}\gbox{\gain{5.5}} & \textbf{37.0}\gbox{\gain{6.8}} & \textbf{56.0}\gbox{\gain{4.8}} & \textbf{36.6}\gbox{\gain{3.2}} & \textbf{25.6}\gbox{\gain{6.4}} & \textbf{42.9}\gbox{\gain{4.9}} & 72.5\gbox{{\scriptsize\color{grouphead}-0.1}} & \textbf{25.0}\gbox{\gain{3.9}} \\
\arrayrulecolor{black!15}\hline\arrayrulecolor{black}
Molmo2-8B~\cite{molmo2} & 67.6\gbox{} & 39.2\gbox{} & 50.6\gbox{} & 29.5\gbox{} & 46.8\gbox{} & 26.8\gbox{} & 13.6\gbox{} & 39.0\gbox{} & 72.8\gbox{} & 20.0\gbox{} \\
\rowcolor{oursrow} \quad + \name & \textbf{71.9}\gbox{\gain{4.3}} & \textbf{47.5}\gbox{\gain{8.3}} & \textbf{57.2}\gbox{\gain{6.6}} & \textbf{36.7}\gbox{\gain{7.2}} & \textbf{52.2}\gbox{\gain{5.4}} & \textbf{28.0}\gbox{\gain{1.2}} & \textbf{16.8}\gbox{\gain{3.2}} & \textbf{44.7}\gbox{\gain{5.7}} & \textbf{74.3}\gbox{\gain{1.5}} & \textbf{23.5}\gbox{\gain{3.5}} \\
\arrayrulecolor{black!15}\hline\arrayrulecolor{black}
Qwen3.5-4B~\cite{qwen35} & 64.3\gbox{} & 33.3\gbox{} & 43.3\gbox{} & 21.2\gbox{} & 59.0\gbox{} & 34.4\gbox{} & 25.0\gbox{} & 34.8\gbox{} & 69.7\gbox{} & 21.0\gbox{} \\
\rowcolor{oursrow} \quad + \name & \textbf{65.2}\gbox{\gain{0.9}} & \textbf{35.7}\gbox{\gain{2.4}} & \textbf{45.1}\gbox{\gain{1.8}} & \textbf{23.3}\gbox{\gain{2.1}} & \textbf{60.2}\gbox{\gain{1.2}} & 32.4\gbox{{\scriptsize\color{grouphead}-2.0}} & 24.0\gbox{{\scriptsize\color{grouphead}-1.0}} & \textbf{36.0}\gbox{\gain{1.2}} & \textbf{71.5}\gbox{\gain{1.8}} & \textbf{21.9}\gbox{\gain{0.9}} \\
\arrayrulecolor{black!15}\hline\arrayrulecolor{black}
Qwen3.5-9B~\cite{qwen35} & 67.3\gbox{} & 37.5\gbox{} & 47.2\gbox{} & 25.5\gbox{} & 61.2\gbox{} & 36.6\gbox{} & 24.6\gbox{} & 33.8\gbox{} & 69.0\gbox{} & 26.4\gbox{} \\
\rowcolor{oursrow} \quad + \name & \textbf{69.6}\gbox{\gain{2.3}} & \textbf{42.8}\gbox{\gain{5.3}} & \textbf{51.5}\gbox{\gain{4.3}} & \textbf{30.3}\gbox{\gain{4.8}} & \textbf{65.4}\gbox{\gain{4.2}} & 34.4\gbox{{\scriptsize\color{grouphead}-2.2}} & \textbf{26.0}\gbox{\gain{1.4}} & \textbf{35.2}\gbox{\gain{1.4}} & \textbf{75.5}\gbox{\gain{6.5}} & \textbf{29.3}\gbox{\gain{2.9}} \\
\arrayrulecolor{black!15}\hline\arrayrulecolor{black}
\llava~\cite{llavaonevision} & 65.5\gbox{} & 34.4\gbox{} & 49.0\gbox{} & 22.2\gbox{} & 49.8\gbox{} & 29.4\gbox{} & 16.8\gbox{} & 32.3\gbox{} & 75.0\gbox{} & 14.2\gbox{} \\
\rowcolor{oursrow} \quad + \name & \textbf{67.8}\gbox{\gain{2.3}} & \textbf{40.2}\gbox{\gain{5.8}} & \textbf{51.7}\gbox{\gain{2.7}} & \textbf{27.5}\gbox{\gain{5.3}} & \textbf{52.0}\gbox{\gain{2.2}} & 26.6\gbox{{\scriptsize\color{grouphead}-2.8}} & 15.8\gbox{{\scriptsize\color{grouphead}-1.0}} & \textbf{35.8}\gbox{\gain{3.5}} & \textbf{75.8}\gbox{\gain{0.8}} & \textbf{17.5}\gbox{\gain{3.3}} \\
\arrayrulecolor{black!15}\hline\arrayrulecolor{black}
InternVideo2.5-8B~\cite{internvideo} & 57.4\gbox{} & 18.0\gbox{} & 35.5\gbox{} & 9.0\gbox{} & 53.2\gbox{} & 32.0\gbox{} & 19.8\gbox{} & 31.8\gbox{} & 67.5\gbox{} & 14.1\gbox{} \\
\rowcolor{oursrow} \quad + \name & \textbf{58.8}\gbox{\gain{1.4}} & \textbf{21.2}\gbox{\gain{3.2}} & \textbf{36.5}\gbox{\gain{1.0}} & \textbf{11.3}\gbox{\gain{2.3}} & \textbf{53.8}\gbox{\gain{0.6}} & 32.0\gbox{{\scriptsize\color{grouphead}0.0}} & 19.4\gbox{{\scriptsize\color{grouphead}-0.4}} & \textbf{33.2}\gbox{\gain{1.4}} & \textbf{67.8}\gbox{\gain{0.3}} & \textbf{15.6}\gbox{\gain{1.5}} \\
\midrule
\multicolumn{11}{c}{\grp{Combined with prior temporal post-training}} \\
\midrule
Qwen2.5-VL-7B~\cite{qwen25} & 58.1\gbox{} & 20.8\gbox{} & 37.0\gbox{} & 10.9\gbox{} & 40.2\gbox{} & 32.6\gbox{} & 16.0\gbox{} & 23.6\gbox{} & 69.5\gbox{} & 8.0\gbox{} \\
\quad + ArrowRL\textcolor{labelred}{$^{\dagger}$}~\cite{seeingaot} & 60.6\gbox{} & 24.8\gbox{} & 33.8\gbox{} & 12.3\gbox{} & 43.6\gbox{} & 40.6\gbox{} & 24.4\gbox{} & 26.0\gbox{} & 71.0\gbox{} & 13.4\gbox{} \\
\rowcolor{oursrow} \quad\quad + \name & \textbf{61.7}\gbox{\gain{1.1}} & \textbf{26.8}\gbox{\gain{2.0}} & \textbf{38.7}\gbox{\gain{4.9}} & \textbf{15.3}\gbox{\gain{3.0}} & \textbf{45.4}\gbox{\gain{1.8}} & \textbf{41.4}\gbox{\gain{0.8}} & \textbf{26.2}\gbox{\gain{1.8}} & 26.0\gbox{{\scriptsize\color{grouphead}0.0}} & \textbf{72.0}\gbox{\gain{1.0}} & \textbf{13.6}\gbox{\gain{0.2}} \\
\arrayrulecolor{black!15}\hline\arrayrulecolor{black}
\quad + Visual Jigsaw~\cite{visualjigsaw} & 60.3\gbox{} & 25.3\gbox{} & 41.3\gbox{} & 15.5\gbox{} & 46.2\gbox{} & 31.6\gbox{} & 18.0\gbox{} & 26.6\gbox{} & 70.3\gbox{} & 10.9\gbox{} \\
\rowcolor{oursrow} \quad\quad + \name & \textbf{60.5}\gbox{\gain{0.2}} & \textbf{26.8}\gbox{\gain{1.5}} & 41.1\gbox{{\scriptsize\color{grouphead}-0.2}} & \textbf{17.2}\gbox{\gain{1.7}} & \textbf{49.4}\gbox{\gain{3.2}} & \textbf{33.6}\gbox{\gain{2.0}} & \textbf{20.6}\gbox{\gain{2.6}} & \textbf{28.0}\gbox{\gain{1.4}} & \textbf{71.0}\gbox{\gain{0.7}} & \textbf{11.1}\gbox{\gain{0.2}} \\
\arrayrulecolor{black!15}\hline\arrayrulecolor{black}
Qwen3.5-4B~\cite{qwen35} & 64.3\gbox{} & 33.3\gbox{} & 43.3\gbox{} & 21.2\gbox{} & 59.0\gbox{} & 34.4\gbox{} & 25.0\gbox{} & 34.8\gbox{} & 69.7\gbox{} & 21.0\gbox{} \\
\quad + VT-Contrast\textcolor{labelred}{$^{\dagger}$}~\cite{shapeoftime} & 67.7\gbox{} & 39.8\gbox{} & 49.2\gbox{} & 28.7\gbox{} & 62.6\gbox{} & 34.2\gbox{} & 24.4\gbox{} & 38.0\gbox{} & 65.0\gbox{} & 26.4\gbox{} \\
\rowcolor{oursrow} \quad\quad + \name & \textbf{68.4}\gbox{\gain{0.7}} & \textbf{41.0}\gbox{\gain{1.2}} & \textbf{50.3}\gbox{\gain{1.1}} & \textbf{29.8}\gbox{\gain{1.1}} & \textbf{63.2}\gbox{\gain{0.6}} & 32.0\gbox{{\scriptsize\color{grouphead}-2.2}} & 24.4\gbox{{\scriptsize\color{grouphead}0.0}} & 37.4\gbox{{\scriptsize\color{grouphead}-0.6}} & \textbf{66.0}\gbox{\gain{1.0}} & \textbf{26.9}\gbox{\gain{0.5}} \\
\midrule
\multicolumn{11}{c}{\grp{Other MLLMs}} \\
\midrule
Qwen3-VL-8B~\cite{qwen3} & 64.8\gbox{} & 34.5\gbox{} & 43.6\gbox{} & 19.7\gbox{} & 45.4\gbox{} & 32.4\gbox{} & 16.0\gbox{} & 35.7\gbox{} & 73.5\gbox{} & 9.5\gbox{} \\
Qwen3.5-27B~\cite{qwen35} & 66.6\gbox{} & 37.0\gbox{} & 49.4\gbox{} & 27.7\gbox{} & 64.8\gbox{} & 44.0\gbox{} & 33.2\gbox{} & 45.3\gbox{} & 79.2 \gbox{} & 29.0\gbox{} \\
Qwen3.6-27B~\cite{qwen3.6-27b} & 69.4\gbox{} & 42.5\gbox{} & 52.6\gbox{} & 30.7\gbox{} & 56.2\gbox{} & 35.6\gbox{} & 22.4\gbox{} & 43.3\gbox{} & 79.2 \gbox{} & 33.1\gbox{} \\
\arrayrulecolor{black!15}\hline\arrayrulecolor{black}
GPT-6 Astra~\cite{openai2026gpt6astra} & 83.8\gbox{} & 74.2\gbox{} & 78.8\gbox{} & 68.5\gbox{} & 90.8\gbox{} & 95.2\gbox{} & 88.0\gbox{} & 88.0\gbox{} & 93.5\gbox{} & 75.6\gbox{} \\
Gemini-3.6-Flash~\cite{google_gemini36_flash_2026} & 81.9\gbox{} & 68.2\gbox{} & 72.8\gbox{} & 57.9\gbox{} & 82.3\gbox{} & 75.0\gbox{} & 67.6\gbox{} & 71.4\gbox{} &90.3\gbox{} & 58.8\gbox{} \\
\bottomrule
\end{tabular}%
}
\label{tab:main}
\vspace{-1.2em}
\end{table*} 

\section{Experiments}
\label{sec:experiments}

We describe the implementation details in Sec.~\ref{sec:implementation}, evaluate our method on benchmarks for temporal reasoning and general understanding in Sec.~\ref{sec:main_results}, and analyze how it changes the model and ablate our design choices in Sec.~\ref{sec:5_analysis}.

\subsection{Implementation details}
\label{sec:implementation}

\noindent\textbf{Setup.}
We fine-tune the MLLMs in Table~\ref{tab:main} with LoRA~\cite{lora} of rank $16$ on all LLM layers, keeping the vision encoder and connector frozen. We sample $T{=}16$ frames per video and use the prompt \textit{``Describe this video in one sentence.''}, which is the same prompt used to obtain the captions for the KL term (Sec.~\ref{sec:objective}).
We train for $2$ epochs using AdamW~\cite{adamw} with a learning rate of $1{\times}10^{-5}$ and an effective batch size of $512$, on eight NVIDIA A100 GPUs, and evaluate each model after the last training step.

\noindent\textbf{Objectives.}
For the alignment loss $\mathcal{L}_{\text{align}}$, recall that $\mathcal{S}$ contains the LLM layer with the lowest CKA in the baseline model and the layers directly before and after it (Sec.~\ref{sec:restore}). This would be layers 20--22 for \molmo~\cite{molmo2} and layers 18--20 for \qwenthreefivenine~\cite{qwen35} (Fig.~\ref{fig:cka_llm}).
We choose the margin $\delta$ of the alignment targets (Sec.~\ref{sec:restore}) based on how far the minimum CKA of the baseline model lies below that of the other LLM layers, and use a larger margin for a larger gap. We therefore use $\delta{=}0.20$ for the Molmo2 models, whose minimum CKA lies far below that of the later layers ($0.29$ vs.\ $0.58$ at the last layer for \molmo), and $\delta{=}0.05$ for the other models, whose dip is smaller (Fig.~\ref{fig:cka_llm}). For the \useloss loss (Eq.~\eqref{eq:use}), we use the frame reorderings $\mathcal{M}{=}\{\text{reverse}, \text{shuffle}\}$ (Fig.~\ref{fig:method}) and a temperature of $\tau{=}0.1$. The loss weights are $\lambda_{\text{align}}{=}3.0$, $\lambda_{\text{\useloss}}{=}1.0$, and $\lambda_{\text{KL}}{=}1.0$.

\noindent\textbf{Training data.}
We train on $51{,}984$ videos: $26{,}984$ from the SSv2~\cite{something} and Charades~\cite{charades} train splits of Chirality in Action (CiA)~\cite{cia}, which contains human actions such as \textit{opening} vs.\ \textit{closing} a door, and $25{,}000$ randomly sampled videos from LLaVA-Video~\cite{llavavideo} for more general content, and hold out $1{,}000$ videos for our validation split. 
We stress that \uline{we use only the videos, not their labels or captions, keeping our approach fully self-supervised}. 

\noindent\textbf{Benchmarks.}
We evaluate on TimeBlind~\cite{timeblind}, Vinoground~\cite{vinoground}, TOMATO~\cite{tomato}, TempCompass~\cite{tempcompass}, and Video-Index~\cite{video-index}. Further details are in the Appendix.

\subsection{Main results}
\label{sec:main_results}

\noindent\textbf{Six MLLMs, four model families, multiple scales, consistent gains.}
As shown in Table~\ref{tab:main}, \name yields gains on all six MLLMs, despite substantial differences in their vision encoders, connectors, and language backbones. The gains are largest on the Molmo2~\cite{molmo2} models, which had the lowest CKA in the baseline model (Fig.~\ref{fig:cka_llm}), with up to \gainup{7.2} on TimeBlind I-Acc, \gainup{5.7} on TOMATO, and \gainup{3.9} on Video-Index. 
These include gains on the strictest temporal metrics, TimeBlind I-Acc and Vinoground Group, which pair two videos that differ mainly in how they unfold over time, and count a pair as correct only if the model answers every question about both videos correctly.
On \molmo, TimeBlind I-Acc improves from $30.2$ to $37.0$ (\gainup{6.8}) and Vinoground Group from $19.2$ to $25.6$ (\gainup{6.4}).

\noindent \textbf{Improvement over temporally post-trained models.} To show that \name improves MLLMs already post-trained for temporal reasoning, we study ArrowRL~\cite{seeingaot} and Visual Jigsaw~\cite{visualjigsaw} (both fine-tuned from Qwen2.5-VL-7B) and VT-Contrast~\cite{shapeoftime} (fine-tuned from Qwen3.5-4B). 
We apply \name on top of their released checkpoints. From Table~\ref{tab:main}, \name applied on ArrowRL~\cite{seeingaot} further improves TimeBlind I-Acc by \gainup{3.0} and Vinoground Group by \gainup{1.8}, and yields modest gains over other methods. 

\noindent \textbf{Performance on Vinoground.} 
For other models, such as \qwenthreefivefour~\cite{qwen35}, the Group score drops slightly (Table~\ref{tab:main}). For the Video score, Vinoground joins two videos with a 2-second black screen and asks which segment matches a given caption~\cite{vinoground}. Since \name trains only on single videos, we hypothesize that this format mismatch lowers the Video score, and thus the Group score. In contrast, the Text score, which pairs a single video with two captions to choose from (Fig.~\ref{fig:qual}), improves on every model.

\noindent\textbf{Gains on temporal grounding.}
We evaluate if \name also improves temporal grounding, i.e., locating \textit{when} the evidence for an answer appears in the video. On S-EMBER~\cite{sember}, the model answers a question about a video, such as \textit{``What color was the mug?''}, and localizes the moment that supports its answer. On the percentage of answers whose predicted window overlaps the ground truth with an IoU of at least $0.5$ (R1@0.5), \name improves \molmo from $19.7$ to $23.0$ (\gainup{3.3}).
Details in the Appendix.

\noindent\textbf{Is General Reasoning Preserved? Yes!}
On \molmo, accuracy changes from $70.0$ to $69.9$ on the general video understanding benchmark Video-MME~\cite{videomme} and from $51.1$ to $51.0$ on the image understanding benchmark MMMU~\cite{mmmu}. Since \name fine-tunes the LLM, we also evaluate video captioning on DREAM-1K~\cite{dream1k}, where the event-level F1 score, i.e., the overlap between the events in the model's caption and in the reference, rises from $26.2$ to $26.5$. 
\name thus preserves the general capabilities of the MLLM.

\begin{figure}[t]
  \centering
  \includegraphics[width=0.95\columnwidth]{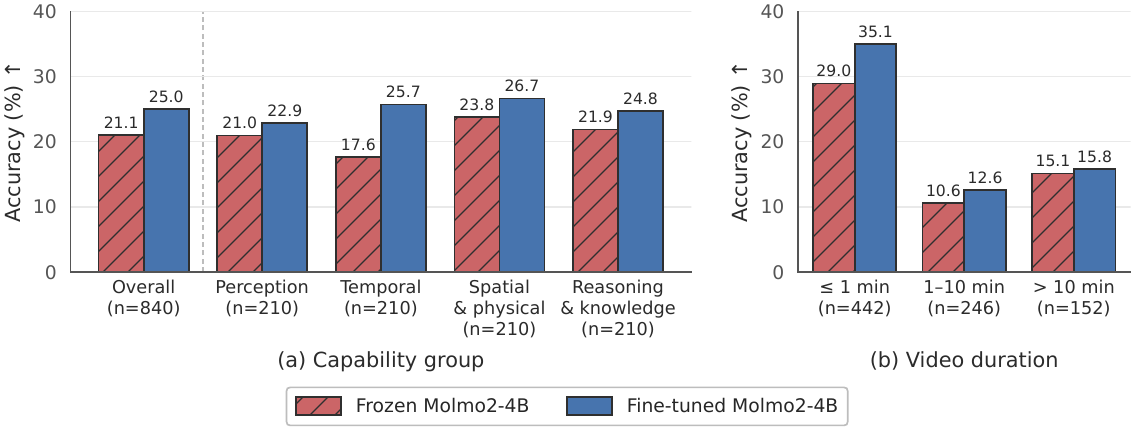}
  \vspace{-0.9em}
  \caption{\textbf{Gains are largest on temporal questions ($+8.1\%$) and short videos.} Accuracy of Molmo2-4B on Video-Index~\cite{video-index} before and after \name, by (a) question category and (b) video length.}
  \label{fig:videoindex}
  \vspace{-1.0em}
\end{figure}
\noindent\textbf{Which questions and videos benefit the most?}
On Video-Index~\cite{video-index}, the largest gain of \molmo is on temporal questions, which improve from $17.6$ to $25.7$ (\gainup{8.1}), compared to the other categories (Fig.~\ref{fig:videoindex}). Across durations, the gains are largest on videos under one minute, which improve from $29.0$ to $35.1$ (\gainup{6.1}), and smallest on videos longer than ten minutes (\gainup{0.7}). Full breakdown of benchmarks in Appendix.


\subsection{Analysis}
\label{sec:5_analysis}

\begin{figure}[t]
  \centering
  \includegraphics[width=0.95\columnwidth]{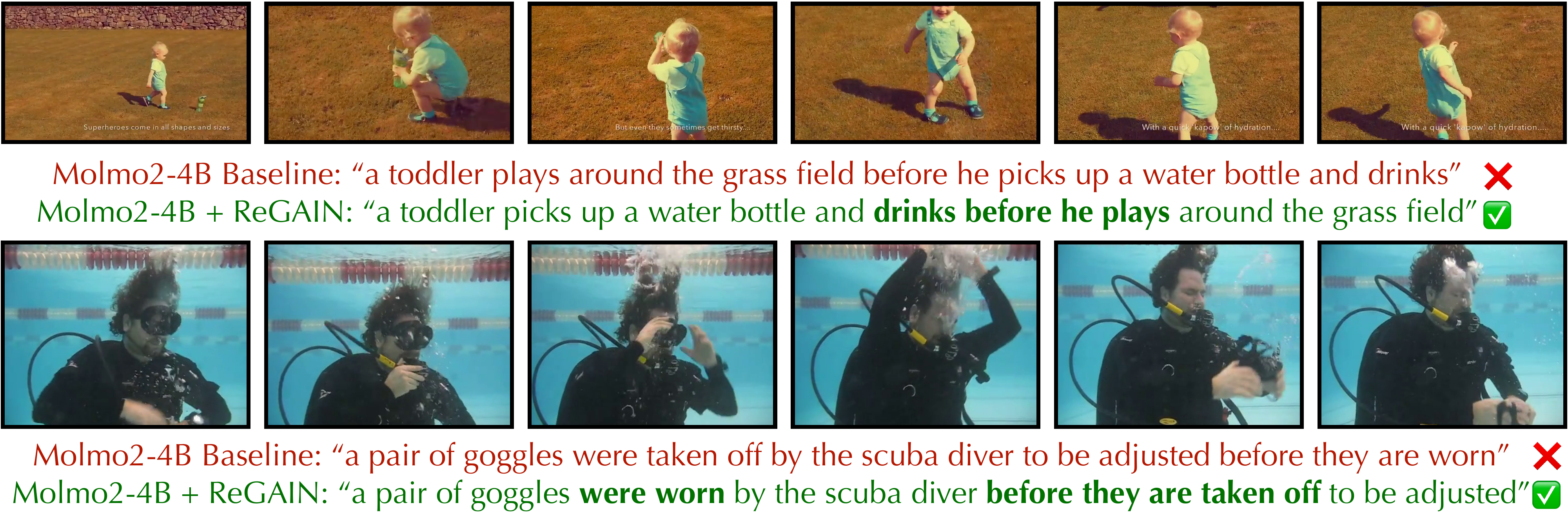}
  \vspace{-0.7em}
  \caption{\textbf{Qualitative results on Vinoground~\cite{vinoground}.} Given a video, the model selects the matching caption from two captions that describe the same events in a different order. The baseline Molmo2-4B selects the caption with the wrong order, while our fine-tuned model selects the correct one. Bold text marks the order of events.}
  \label{fig:qual}
  \vspace{-1.0em}
\end{figure}

\noindent\textbf{Qualitative results.}
Fig.~\ref{fig:qual} shows two randomly selected examples from Vinoground~\cite{vinoground}, where the model must choose between two captions that describe the same events in a different order, so choosing correctly requires following the order of events in the video. In both examples, the baseline \molmo selects the caption with the wrong order, but fine-tuning with our method corrects this.

\noindent\textbf{Are the gains due to data exposure alone?} 
To understand if the gains are just from exposure to the additional training videos or our objectives, we fine-tune \molmo on the same videos with a supervised cross-entropy loss. For the LLaVA-Video dataset~\cite{llavavideo}, we use its question--answer pairs. For the CiA dataset~\cite{cia}, we ask a multiple-choice question between the action and its temporal reverse, e.g., \textit{``What is the person in the video doing? A: opening a closet. B: closing a closet.''}, with the correct option as the answer. 
This supervised baseline improves TimeBlind I-Acc by only \gainup{3.5} and Vinoground Group by \gainup{1.6}, compared to \gainup{6.8} and \gainup{6.4} with our \emph{self-supervised} method, showing that our gains are not just from more data.

\noindent\textbf{Does the choice of reference matter?}
We replace the reference of the alignment loss, the model's own vision encoder (Sec.~\ref{sec:restore}), with an external encoder for \molmo: the image encoder DINOv2~\cite{dinov2}, or the video encoders V-JEPA~2~\cite{vjepa2} and VideoMAE~\cite{videomae}. Because both video encoders embed each pair of consecutive frames into one tubelet~\cite{videomae, vjepa2}, we duplicate each frame, so that each tubelet covers a single frame, matching the frames in the LLM. For all encoders, we obtain each frame representation by averaging its patch features (Sec.~\ref{sec:prelims}). Since CKA compares the similarity between frames rather than the features themselves, the alignment loss applies without changes.
With DINOv2 as the reference, \name improves TimeBlind I-Acc by \gainup{7.3} and Vinoground Group by \gainup{4.8}, comparable to \gainup{6.8} and \gainup{6.4} with the model's own vision encoder. 
The video encoders, however, yield smaller gains, \gainup{5.6} and \gainup{3.8} for V-JEPA~2, and only \gainup{0.6} and \gainup{1.4} for VideoMAE. Moreover, using external reference models adds to training memory and compute costs. \name avoids both by using the MLLM’s own vision encoder and still yields strong gains. More analysis in Appendix.

\begin{table}[t]
\centering
\scriptsize
\setlength{\tabcolsep}{5pt}
\tabsetup
\caption{\textbf{Choice of layers to align.} $\Delta$\,CKA is the increase in the average CKA of the aligned layers of \molmo on held-out videos after fine-tuning, for the same margin $\delta{=}0.20$. Aligning the middle layers raises their CKA the most and yields the largest gains.}
\vspace{-1.0em}
\begin{tabular}{l?c?cc}
\toprule
Aligned layers & \makecell{$\Delta$ CKA\\(held-out)} & \makecell{TimeBlind\\I-Acc} & \makecell{Vinoground\\Group} \\
\midrule
\rowcolor{frozenrow} \textit{Baseline} & -- & 30.2 & 19.2 \\
Early (1--3) & $+0.00$ & 33.3 \gain{3.1} & 21.4 \gain{2.2} \\
Late (34--36) & $+0.14$ & 36.5 \gain{6.3} & 24.6 \gain{5.4} \\
All (1--36) & $+0.06$ & 35.3 \gain{5.1} & 20.4 \gain{1.2} \\
\rowcolor{oursrow} Middle (20--22, ours) & $\mathbf{+0.19}$ & \textbf{37.0} \gain{6.8} & \textbf{25.6} \gain{6.4} \\
\bottomrule
\end{tabular}
\vspace{-1.0em}
\label{tab:abl_layers}
\end{table}
\noindent\textbf{Which LLM decoder layers to align?}
The CKA of \molmo is lowest in its middle layers (layers 20--22; Sec.~\ref{sec:fades}). We compare this to applying the alignment loss $\mathcal{L}_{\text{align}}$ instead 
to the early (1--3), late (34--36), or all LLM layers. In all settings, we apply LoRA~\cite{lora} to all LLM layers, so that only the layers where the alignment loss is computed differ between settings, and keep $\delta{=}0.20$. 
From Table~\ref{tab:abl_layers}, we note that aligning the middle layers yields the largest gains on TimeBlind I-Acc (\gainup{6.8}) and Vinoground Group (\gainup{6.4}), closely followed by the late layers (\gainup{6.3} and \gainup{5.4}). These two settings also raise the CKA of the aligned layers the most, by $0.19$ and $0.14$ on held-out videos. Aligning the early layers does not increase their CKA noticeably.
Aligning all layers raises the average CKA by only $0.06$, and improves TimeBlind I-Acc by \gainup{5.1} but Vinoground Group by only \gainup{1.2}, likely because averaging the loss over all layers dilutes the training signal for individual layers. These results suggest that applying the loss where the alignment is lowest yields the largest gains.

\begin{figure}[t]
  \centering
  \includegraphics[width=0.9\columnwidth]{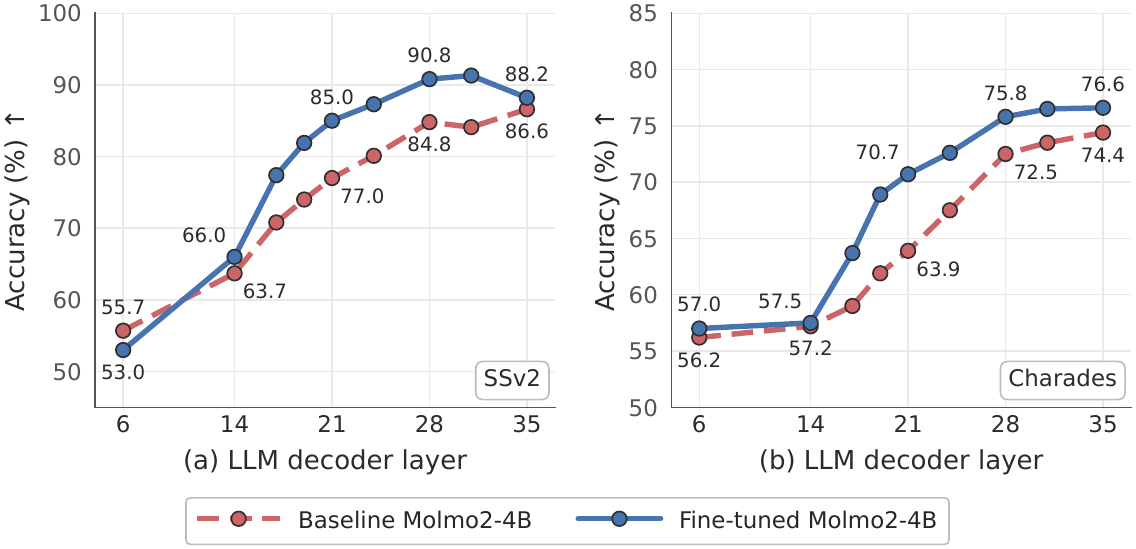}
  \vspace{-0.7em}
  \caption{\textbf{Linear probing on the visual tokens.} We train a linear classifier on the visual tokens of each LLM layer of Molmo2-4B to distinguish actions from their temporal reverses in CiA~\cite{cia} (e.g., \textit{opening} vs.\ \textit{closing} a door), and report its accuracy on the test videos of (a) SSv2 and (b) Charades. \name makes the order of events more linearly decodable.}
  \label{fig:probe}
  \vspace{-1.0em}
\end{figure}
\noindent\textbf{Are the LLM's internal representations improved?}
We test whether the visual representations inside the LLM encode the order of events. 
For each of the $44$ chiral pairs (e.g., \textit{opening} vs.\ \textit{closing} a door) in Chirality in Action (CiA)~\cite{cia} and each LLM layer, we average the visual tokens of each video into a single vector and train a linear classifier~\cite{alain2016understanding} on these vectors to distinguish the two actions.
From Fig.~\ref{fig:probe}, we note that \name improves average accuracy on the CiA test split
across layers, with the largest gains around layers 20–22, where the alignment loss is computed.
For instance, at layer 21, accuracy improves from $77.0$ to $85.0$ (\gainup{8.0}) on SSv2 and from $63.9$ to $70.7$ (\gainup{6.8}) on Charades. Thus, our method improves not only benchmark accuracy (Sec.~\ref{sec:main_results}), but also how well the order of events is represented within the LLM.



\begin{table}[t]
\centering
\scriptsize
\setlength{\tabcolsep}{3pt}
\tabsetup
\caption{\textbf{Effect of each loss term.} On \molmo, both objectives improve temporal reasoning individually; all together yields the largest gains.}
\vspace{-1.0em}
\begin{tabular}{ccc?cc}
\toprule
$\mathcal{L}_{\text{align}}$ & $\mathcal{L}_{\text{\useloss}}$ & $\mathcal{L}_{\text{KL}}$
 & \makecell{TimeBlind\\I-Acc} & \makecell{Vinoground\\Group} \\
\midrule
\rowcolor{frozenrow} \multicolumn{3}{c?}{\textit{Baseline}} & 30.2 & 19.2 \\
\cmark & \xmark & \cmark & 33.7 \gain{3.5} & 22.4 \gain{3.2} \\
\xmark & \cmark & \cmark & 33.0 \gain{2.8} & 20.4 \gain{1.2} \\
\cmark & \cmark & \xmark & 24.2 {\scriptsize\color{grouphead}-6.0} & 7.8 {\scriptsize\color{grouphead}-11.4} \\
\rowcolor{oursrow} \cmark & \cmark & \cmark & \textbf{37.0} \gain{6.8} & \textbf{25.6} \gain{6.4} \\
\bottomrule
\end{tabular}
\vspace{-1.5em}
\label{tab:ablation}
\end{table}

\noindent\textbf{Are both objectives needed?}
Table~\ref{tab:ablation} shows the effect of training with each objective alone, keeping the KL term ($\mathcal{L}_{\text{KL}}$) for all. With the alignment loss ($\mathcal{L}_{\text{align}}$) alone, TimeBlind I-Acc and Vinoground Group improve by \gainup{3.5} and \gainup{3.2}, and with the \useloss loss ($\mathcal{L}_{\text{\useloss}}$) alone, by \gainup{2.8} and \gainup{1.2}. Combining both yields the largest gains (\gainup{6.8} and \gainup{6.4}). 
Removing the KL term from our full objective drops performance below the baseline model (\gaindn{6.0} and \gaindn{11.4}). 
Thus all three terms contribute to the gains.


\noindent\textbf{Failure cases.} Our method does not improve counting questions, such as \textit{``How many times does the person turn their head?''}. On the counting category of TOMATO, \molmo drops by \gaindn{3.4} (Appendix), while its overall accuracy rises by \gainup{4.9}. Gains are also small on longer videos ($>$10\,min) of Video-Index (Fig.~\ref{fig:videoindex}), and the Video score of Vinoground drops for some MLLMs (Table~\ref{tab:main}).

\section{Conclusion and Future Work}
\label{sec:conclusion}
\name is a label-free fine-tuning method that improves the temporal reasoning of MLLMs by using their own vision encoder as the training signal. Motivated by the Platonic Representation Hypothesis~\cite{huh2024platonic}, \name increases the alignment between the representations of a vision encoder and its language decoder, and makes the model sensitive to the order of the frames. \name requires no labeled video data and trains only LoRA adapters on the LLM, so it extends to existing MLLMs. Both our analysis and \name are applied \textit{after} instruction tuning. A natural future question is whether the Platonic Representation Hypothesis holds \textit{before} instruction tuning in MLLMs, and whether adding our objectives \textit{during} instruction tuning would help.

\clearpage
\newpage

{
    \small
    \bibliographystyle{ieeenat_fullname}
    \bibliography{main}
}

\clearpage
\clearpage
\setcounter{page}{1}
\onecolumn
\raggedbottom
\ifdefined\supponly\ifcsname c@linenumber\endcsname\setcounter{linenumber}{920}\fi\fi

\begin{center}
  {\Large \textbf{\thetitle}}\\[0.5em]
  {\large Supplementary Material}\\[1.5em]
\end{center}

\setcounter{section}{0}
\renewcommand{\thesection}{\Alph{section}}

\counterwithin{figure}{section}
\counterwithin{table}{section}
\counterwithin{equation}{section}

\addtocontents{toc}{\protect\setcounter{tocdepth}{3}}
\tableofcontents
\vspace{1em}


\noindent\textbf{Overview.}
\begin{itemize}
\item \textbf{Sec.~\ref{sec:supp_experiments}, Additional experiments:} results on temporal grounding, ablations of the alignment loss, the \useloss loss, and the training setup, results across random seeds, and results per category of each benchmark.
\item \textbf{Sec.~\ref{sec:supp_analysis}, Additional analysis:} CKA in more MLLMs, on all images, with shuffled frames, and before instruction tuning, training dynamics, how the final token responds to reordering, and full linear probe results.
\item \textbf{Sec.~\ref{sec:supp_qual}, Qualitative examples:} examples on each benchmark before and after fine-tuning with our method.
\item \textbf{Sec.~\ref{sec:supp_qa}, Q\&A:} one-liner answers to questions.
\item \textbf{Sec.~\ref{sec:supp_impl}, Implementation details:} training settings, data, and hyperparameters.
\item \textbf{Sec.~\ref{sec:supp_benchmarks}, Benchmark details:} the temporal reasoning, temporal grounding, and general understanding benchmarks we evaluate on, and their metrics.
\end{itemize}

\clearpage
\section{Additional Experiments}
\label{sec:supp_experiments}

\subsection{Results on temporal grounding}

\begin{table}[H]
\centering
\scriptsize
\setlength{\tabcolsep}{4pt}
\tabsetup
\caption{\textbf{Temporal grounding on S-EMBER~\cite{sember}.} R1@0.5 per question type, and overall R1@0.5 and answer accuracy, before (Baseline) and after fine-tuning with our method \name (shaded). R1@0.5 is the percentage of questions for which the predicted time window overlaps the ground-truth window with an IoU of at least $0.5$. Our method improves R1@0.5 on all question types for \molmo and on all but one for \qwenthreefivenine, while answer accuracy remains nearly unchanged.}
\begin{tabular}{l?c>{\columncolor{oursrow}}c?c>{\columncolor{oursrow}}c}
\toprule
 & \multicolumn{2}{c?}{\molmo} & \multicolumn{2}{c}{\qwenthreefivenine} \\
\cmidrule(lr){2-3}\cmidrule(lr){4-5}
R1@0.5 by question type & Baseline & Ours & Baseline & Ours \\
\midrule
Time duration           & 37.8 & \textbf{43.9} \gain{6.1} & 36.5 & \textbf{39.6} \gain{3.1} \\
Temporal ordering       &  8.5 & \textbf{12.8} \gain{4.3} & 41.5 & \textbf{42.6} \gain{1.1} \\
Visual detail recall    & 24.2 & \textbf{28.3} \gain{4.1} & 29.4 & 29.4 {\scriptsize\color{grouphead}0.0} \\
Location trace          & 10.6 & \textbf{13.4} \gain{2.8} & 20.5 & \textbf{20.6} \gain{0.1} \\
Counting objects/events & 22.5 & \textbf{24.8} \gain{2.3} & 37.0 & \textbf{41.7} \gain{4.7} \\
Spatial-aware reasoning &  4.2 & \textbf{5.8} \gain{1.6}  &  2.6 & \textbf{3.2} \gain{0.6} \\
Sequential action       &  9.8 & \textbf{10.6} \gain{0.8} & 15.8 & \textbf{18.3} \gain{2.5} \\
Object comparison       &  5.0 & \textbf{5.7} \gain{0.7}  & 16.1 & \textbf{17.3} \gain{1.2} \\
\midrule
Overall R1@0.5          & 19.7 & \textbf{23.0} \gain{3.3} & 27.0 & \textbf{28.9} \gain{1.9} \\
Overall answer accuracy & 24.2 & 24.3 \gain{0.1}          & 21.8 & 22.0 \gain{0.2} \\
\bottomrule
\end{tabular}
\label{tab:sember}
\end{table}

\expheading{Does our method improve temporal grounding?}\label{supp:sember}
S-EMBER~\cite{sember} asks questions about long egocentric videos and scores both the answer and the predicted time window that supports it. Our method improves R1@0.5 by \gainup{3.3} on \molmo and by \gainup{1.9} on \qwenthreefivenine, while answer accuracy remains nearly unchanged on both, \gainup{0.1} and \gainup{0.2} (Table~\ref{tab:sember}). \molmo improves on all eight question types, and \qwenthreefivenine on seven. The largest gains on \molmo are on time duration (\gainup{6.1}), temporal ordering (\gainup{4.3}), and visual detail recall (\gainup{4.1}), and on \qwenthreefivenine on counting objects or events (\gainup{4.7}), time duration (\gainup{3.1}), and sequential action (\gainup{2.5}).
\subsection{Alignment loss}

\begin{table}[ht]
\centering
\scriptsize
\caption{\textbf{Similarity measure in the alignment loss.} We replace CKA with a pairwise loss, i.e., the mean absolute difference between the cosine similarities of every pair of centered frame features in the vision encoder and in the LLM. This lowers the gains of \molmo on both benchmarks.}
\setlength{\tabcolsep}{5pt}
\tabsetup
\begin{tabular}{l?cc}
\toprule
Similarity measure & \makecell{TimeBlind\\I-Acc} & \makecell{Vinoground\\Group} \\
\midrule
\rowcolor{frozenrow} \textit{Baseline} & 30.2 & 19.2 \\
Pairwise cosine similarity & 34.2 \gain{4.0} & 22.8 \gain{3.6} \\
\rowcolor{oursrow} CKA (ours) & \textbf{37.0} \gain{6.8} & \textbf{25.6} \gain{6.4} \\
\bottomrule
\end{tabular}
\label{tab:abl_similarity}
\end{table}
\expheading{Is CKA the right measure?}\label{supp:sim_measure}
We replace CKA in the alignment loss (Sec.~\ref{sec:restore}) with a pairwise loss, keeping the \useloss loss and the KL term unchanged. For every pair of frames, this loss computes the cosine similarity between their centered features in the vision encoder and in the LLM, and minimizes the absolute difference between these two similarities. Unlike CKA, which only requires the similarities across frames to follow the same overall pattern, the pairwise loss requires them to have the same exact values. On \molmo, the pairwise loss lowers the gain on TimeBlind I-Acc from \gainup{6.8} to \gainup{4.0}, and on Vinoground Group from \gainup{6.4} to \gainup{3.6} (Table~\ref{tab:abl_similarity}). 

\expsep

\begin{table}[H]
\centering
\scriptsize
\setlength{\tabcolsep}{5pt}
\tabsetup
\caption{\textbf{Target of the alignment loss.} Effect of the target $\kappa_\ell$ of the alignment loss (Sec.~\ref{sec:restore}), i.e., the baseline CKA plus a margin $\delta$. Shaded: the margin used in our experiments, $\delta{=}0.20$ for \molmo and $\delta{=}0.05$ for \qwenthreefivenine. Margins larger than ours reduce the gains for both models, and an exact match with the vision encoder ($\kappa_\ell{=}1$), evaluated on \molmo, drops performance below the baseline model.}
\begin{tabular}{l?cc?cc}
\toprule
 & \multicolumn{2}{c?}{\molmo} & \multicolumn{2}{c}{\qwenthreefivenine} \\
\cmidrule(lr){2-3}\cmidrule(lr){4-5}
Target $\kappa_\ell$ & \makecell{TimeBlind\\I-Acc} & \makecell{Vinoground\\Group} & \makecell{TimeBlind\\I-Acc} & \makecell{Vinoground\\Group} \\
\midrule
\rowcolor{frozenrow} \textit{Baseline} & 30.2 & 19.2 & 25.5 & 24.6 \\
Baseline CKA $+\,0.05$ & 34.5 \gain{4.3} & 22.0 \gain{2.8} & \cellcolor{oursrow}\textbf{30.3} \gain{4.8} & \cellcolor{oursrow}\textbf{26.0} \gain{1.4} \\
Baseline CKA $+\,0.10$ & 37.5 \gain{7.3} & 24.0 \gain{4.8}  & 29.0 \gain{3.5} & 25.6 \gain{1.0} \\
Baseline CKA $+\,0.20$ & \cellcolor{oursrow}\textbf{37.0} \gain{6.8} & \cellcolor{oursrow}\textbf{25.6} \gain{6.4} & 22.8 {\scriptsize\color{grouphead}-2.7} & 19.8 {\scriptsize\color{grouphead}-4.8} \\
Baseline CKA $+\,0.40$ & 30.2 {\scriptsize\color{grouphead}0.0} & 17.4 {\scriptsize\color{grouphead}-1.8} & -- & -- \\
$1$ (exact match) & 27.5 {\scriptsize\color{grouphead}-2.7} & 16.0 {\scriptsize\color{grouphead}-3.2} & -- & -- \\
\bottomrule
\end{tabular}
\label{tab:abl_target}
\end{table}

\expheading{How much to align?}\label{supp:align_target}
Table~\ref{tab:abl_target} compares different targets $\kappa_\ell$ for the alignment loss (Sec.~\ref{sec:restore}), obtained by adding a margin $\delta$ to the baseline model's CKA, or by setting $\kappa_\ell{=}1$ to exactly match the vision encoder. For \molmo, a margin of $0.20$ sets the target at layer 21 to $0.49$, up from a baseline CKA of $0.29$ (Fig.~\ref{fig:cka_llm}). Among the margins tested, this margin yields the largest average gain over both benchmarks, \gainup{6.8} on TimeBlind I-Acc and \gainup{6.4} on Vinoground Group, compared to \gainup{4.3} and \gainup{2.8} with a smaller margin of $0.05$. Larger targets reduce the gains: a margin of $0.40$ yields no gain on TimeBlind I-Acc and lowers Vinoground Group (\gaindn{1.8}), and an exact match drops performance below the baseline model on both.

For \qwenthreefivenine, the smallest margin of $0.05$ yields the largest gains, \gainup{4.8} on TimeBlind I-Acc and \gainup{1.4} on Vinoground Group. A margin of $0.10$ reduces the gains to \gainup{3.5} and \gainup{1.0}, and a margin of $0.20$ drops performance below the baseline model on both. The best margin thus differs between the two models, and matches the margins we choose based on how far the minimum CKA lies below that of the other LLM layers (Sec.~\ref{sec:implementation}). Overall, these results support the bounded target in Sec.~\ref{sec:restore}.

\expsep

\begin{table}[H]
\centering
\scriptsize
\setlength{\tabcolsep}{5pt}
\tabsetup
\caption{\textbf{Weight of the alignment loss.} $\Delta$CKA is the increase in the average CKA of the layers $\mathcal{S}$ of \molmo on held-out videos after fine-tuning. A weight of $3.0$ (ours) raises the CKA of these layers more and yields larger gains on both benchmarks.}
\begin{tabular}{l?c?cc}
\toprule
$\lambda_{\text{align}}$ & \makecell{$\Delta$CKA\\(held-out)} & \makecell{TimeBlind\\I-Acc} & \makecell{Vinoground\\Group} \\
\midrule
\rowcolor{frozenrow}\textit{Baseline} & -- & 30.2 & 19.2 \\
1.0 & $+0.03$ & 35.5 \gain{5.3} & 23.4 \gain{4.2} \\
\rowcolor{oursrow}3.0 (ours) & $\mathbf{+0.19}$ & \textbf{37.0} \gain{6.8} & \textbf{25.6} \gain{6.4} \\
\bottomrule
\end{tabular}
\label{tab:align_weight}
\end{table}

\expheading{How should the alignment loss be weighted?}\label{supp:align_weight}
We weight the alignment loss with $\lambda_{\text{align}}{=}3.0$ (Sec.~\ref{sec:implementation}). Table~\ref{tab:align_weight} compares this with $\lambda_{\text{align}}{=}1.0$ on \molmo, i.e., the same weight as the order loss and the KL term. As in Table~\ref{tab:abl_layers}, we report $\Delta$CKA, i.e., the increase in the average CKA of the layers $\mathcal{S}$ on held-out videos after fine-tuning. With $\lambda_{\text{align}}{=}1.0$, the CKA of these layers increases by only $+0.03$, compared to $+0.19$ with $\lambda_{\text{align}}{=}3.0$, and the gains decrease from \gainup{6.8} to \gainup{5.3} on TimeBlind I-Acc and from \gainup{6.4} to \gainup{4.2} on Vinoground Group. We therefore use $\lambda_{\text{align}}{=}3.0$ for all models.

\expsep

\begin{table}[H]
\centering
\scriptsize
\setlength{\tabcolsep}{5pt}
\tabsetup
\caption{\textbf{Number of aligned layers.} Gains of our method on \molmo when the alignment loss is computed on the lowest-CKA layer (21) alone, or on a window of $\pm1$ (ours), $\pm2$, or $\pm3$ layers around it, with $\delta{=}0.20$. All settings improve both benchmarks, and the $\pm1$ window yields the largest gains.}
\begin{tabular}{l?cc}
\toprule
Layers $\mathcal{S}$ & \makecell{TimeBlind\\I-Acc} & \makecell{Vinoground\\Group} \\
\midrule
\rowcolor{frozenrow} \textit{Baseline} & 30.2 & 19.2 \\
21 & 36.7 \gain{6.5} & 22.6 \gain{3.4} \\
\rowcolor{oursrow} 20--22 (ours) & \textbf{37.0} \gain{6.8} & \textbf{25.6} \gain{6.4} \\
19--23 & 36.5 \gain{6.3} & 23.8 \gain{4.6} \\
18--24 & 36.0 \gain{5.8} & 23.0 \gain{3.8} \\
\bottomrule
\end{tabular}
\label{tab:abl_window}
\end{table}

\expheading{How many layers around the CKA minimum should be aligned?}\label{supp:align_layers}
We compute the alignment loss on the lowest-CKA layer and the layers directly before and after it, i.e., layers 20--22 for \molmo (Sec.~\ref{sec:restore}). Table~\ref{tab:abl_window} compares this with aligning only layer 21, or a wider window of $\pm2$ or $\pm3$ layers, keeping $\delta{=}0.20$. All settings improve both benchmarks, by \gainup{5.8} to \gainup{6.8} on TimeBlind I-Acc and \gainup{3.4} to \gainup{6.4} on Vinoground Group. Aligning layers 20--22 yields the largest gains on both. Aligning only layer 21 yields a similar gain on TimeBlind I-Acc (\gainup{6.5}), but a smaller gain on Vinoground Group (\gainup{3.4}). Wider windows slightly reduce the gain on TimeBlind I-Acc (\gainup{6.3} and \gainup{5.8}) and reduce the gain on Vinoground Group (\gainup{4.6} and \gainup{3.8}).

\expsep

\begin{table}[H]
\centering
\scriptsize
\setlength{\tabcolsep}{5pt}
\tabsetup
\caption{\textbf{Reference encoder.} Gains of our method on \molmo when the alignment loss uses its own vision encoder (ours) or an external encoder as the reference. The model's own vision encoder yields gains similar to DINOv2, and larger gains than the video encoders.}
\begin{tabular}{l?cc}
\toprule
Reference encoder & \makecell{TimeBlind\\I-Acc} & \makecell{Vinoground\\Group} \\
\midrule
\rowcolor{frozenrow}\textit{Baseline} & 30.2 & 19.2 \\
\rowcolor{oursrow}Own vision encoder, SigLIP 2 (ours) & 37.0 \gain{6.8} & \textbf{25.6} \gain{6.4} \\
DINOv2 (ViT-L/14)~\cite{dinov2} & \textbf{37.5} \gain{7.3} & 24.0 \gain{4.8} \\
V-JEPA 2 (ViT-L/16)~\cite{vjepa2} & 35.8 \gain{5.6} & 23.0 \gain{3.8} \\
VideoMAE (ViT-L/16)~\cite{videomae} & 30.8 \gain{0.6} & 20.6 \gain{1.4} \\
\bottomrule
\end{tabular}
\label{tab:reference}
\end{table}
\expheading{Which encoder should serve as the reference?}\label{supp:reference}
In Sec.~\ref{sec:5_analysis}, we replace the model's own vision encoder as the reference of the alignment loss with an external image encoder, DINOv2~\cite{dinov2}, or video encoder, V-JEPA 2~\cite{vjepa2} or VideoMAE~\cite{videomae}. Table~\ref{tab:reference} reports these results on \molmo, whose own vision encoder is SigLIP 2. With DINOv2, our method improves TimeBlind I-Acc by \gainup{7.3} and Vinoground Group by \gainup{4.8}, compared to \gainup{6.8} and \gainup{6.4} with the model's own vision encoder. The video encoders yield smaller gains, \gainup{5.6} and \gainup{3.8} with V-JEPA 2, and \gainup{0.6} and \gainup{1.4} with VideoMAE. As the model's own vision encoder yields gains similar to DINOv2 without the additional memory and compute of an external encoder, we use it for all models.

\expsep

\begin{table}[H]
\centering
\scriptsize
\setlength{\tabcolsep}{5pt}
\tabsetup
\caption{\textbf{Video encoders with consecutive frames.} Gains of our method on \molmo with a video encoder as the reference. Each tubelet of the video encoder contains either one frame, duplicated (Sec.~\ref{sec:5_analysis}), or two consecutive frames. The two settings yield gains within $0.8$ of each other.}
\begin{tabular}{ll?cc}
\toprule
Reference & Each tubelet contains & \makecell{TimeBlind\\I-Acc} & \makecell{Vinoground\\Group} \\
\midrule
\rowcolor{frozenrow} \textit{Baseline} & -- & 30.2 & 19.2 \\
\rowcolor{oursrow} Own vision encoder (ours) & -- & \textbf{37.0} \gain{6.8} & \textbf{25.6} \gain{6.4} \\
\midrule
\multirow{2}{*}{VideoMAE~\cite{videomae}} & One frame, duplicated & 30.8 \gain{0.6} & 20.6 \gain{1.4} \\
 & Two consecutive frames & 31.2 \gain{1.0} & 21.4 \gain{2.2} \\
\midrule
\multirow{2}{*}{V-JEPA 2~\cite{vjepa2}} & One frame, duplicated & 35.8 \gain{5.6} & 23.0 \gain{3.8} \\
 & Two consecutive frames & 35.7 \gain{5.5} & 23.0 \gain{3.8} \\
\bottomrule
\end{tabular}
\label{tab:abl_tubelets}
\end{table}

\expheading{Does duplicating frames limit the external video encoder gains?}\label{supp:tubelets}
In Sec.~\ref{sec:5_analysis}, we duplicate each frame for the video encoders V-JEPA 2~\cite{vjepa2} and VideoMAE~\cite{videomae}, so that each tubelet contains one frame, matching the frames in the LLM. To test whether this affects the gains, we instead sample $32$ frames per video and form each tubelet from two consecutive frames, while the LLM still receives $16$ frames, one from each tubelet. The gains remain nearly unchanged (Table~\ref{tab:abl_tubelets}): \gainup{5.5} and \gainup{3.8} for V-JEPA 2, compared to \gainup{5.6} and \gainup{3.8} with duplicated frames, and \gainup{1.0} and \gainup{2.2} for VideoMAE, compared to \gainup{0.6} and \gainup{1.4}. 
This suggests that duplicating frames does not limit the gains of the video encoders in Sec.~\ref{sec:5_analysis}.

\expsep

\begin{figure}[H]
\centering
\includegraphics[width=0.9\linewidth]{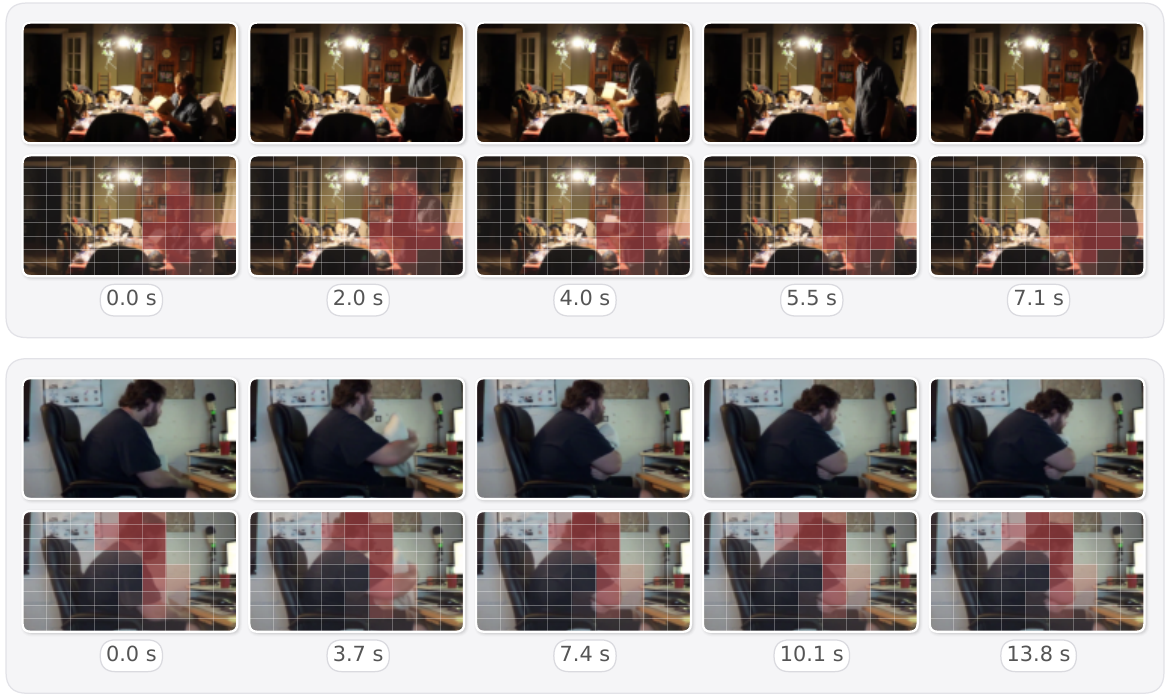}
\caption{\textbf{Motion-weighted pooling.} Frames of two held-out videos (top rows) and the weight of each patch position (bottom rows, darker red for a higher weight). Each position has one weight per video, based on how much its pixels change over time. The highest weights fall on the moving person, while the static background receives a small weight.}
\label{fig:motion_weights}
\end{figure}

\begin{table}[H]
\centering
\scriptsize
\setlength{\tabcolsep}{5pt}
\tabsetup
\caption{\textbf{Pooling patches per frame.} Gains of our method on \molmo when each frame representation in the alignment loss is obtained by averaging its patch features (ours), by a motion-weighted average, or by a learned pooler. Averaging yields the largest gains on both benchmarks.}
\begin{tabular}{l?cc}
\toprule
Pooling & \makecell{TimeBlind\\I-Acc} & \makecell{Vinoground\\Group} \\
\midrule
\rowcolor{frozenrow} \textit{Baseline} & 30.2 & 19.2 \\
\rowcolor{oursrow} Average (ours) & \textbf{37.0} \gain{6.8} & \textbf{25.6} \gain{6.4} \\
Motion-weighted average & 36.9 \gain{6.7} & 23.8 \gain{4.6} \\
Learned pooler & 33.2 \gain{3.0} & 21.2 \gain{2.0} \\
\bottomrule
\end{tabular}
\label{tab:abl_pooling}
\end{table}

\expheading{How should patches be pooled per frame?}\label{supp:pooling}
In the alignment loss, we represent each frame by the average of its $81$ patch features (Sec.~\ref{sec:prelims}) for \molmo. We compare uniform averaging with two weighted averages, which weight some patches more than others. In both, the same weights are used to pool the features of the vision encoder and of the LLM.

The \emph{motion-weighted average} assigns one weight to each patch position per video, based on how much its pixels change over time (Fig.~\ref{fig:motion_weights}). For each position, we compute the average absolute pixel difference between consecutive frames. We then divide these scores by their $95$th percentile in the video and cap them at $1$. Finally, we map them to $[0.05, 1]$, so that static patches keep a small weight, and normalize them to a mean of $1$.

The \emph{learned pooler} predicts a weight for each patch of each frame from its vision encoder feature. It uses a small MLP ($1152 \rightarrow 256 \rightarrow 1$ with GELU, ${\sim}0.3$M parameters), followed by a softmax over the $81$ patches of the frame. We initialize its last layer to zero, so that pooling starts as an average, and train it jointly with the alignment loss, with its own AdamW optimizer, with a learning rate of $1{\times}10^{-3}$. The rest of our training setting remains identical to Sec.~\ref{sec:implementation}.
On \molmo, the motion-weighted average yields a similar gain on TimeBlind I-Acc (\gainup{6.7} vs.\ \gainup{6.8}), but a smaller gain on Vinoground Group (\gainup{4.6} vs.\ \gainup{6.4}). The learned pooler yields smaller gains on both, \gainup{3.0} and \gainup{2.0} (Table~\ref{tab:abl_pooling}). 
As averaging yields the largest gains on both benchmarks, we use it for all models.

\expsep

\subsection{Order loss}

\begin{table}[H]
\centering
\scriptsize
\setlength{\tabcolsep}{2pt}
\tabsetup
\caption{\textbf{Number of negative views.} Gains of our method on \molmo and \qwenthreefivenine with two (ours) or four negative views in the \useloss loss, and the relative training time. Four negative views yield smaller gains on \molmo and similar gains on \qwenthreefivenine, while increasing the training time by $1.46\times$.}
\begin{tabular}{l?cc?cc?c}
\toprule
 & \multicolumn{2}{c?}{\molmo} & \multicolumn{2}{c?}{\qwenthreefivenine} & \\
\cmidrule(lr){2-3}\cmidrule(lr){4-5}
Negatives & \makecell{TimeBlind\\I-Acc} & \makecell{Vinoground\\Group} & \makecell{TimeBlind\\I-Acc} & \makecell{Vinoground\\Group} & \makecell{Training\\time} \\
\midrule
\rowcolor{frozenrow} \textit{Baseline} & 30.2 & 19.2 & 25.5 & 24.6 & -- \\
4 (reverse + 3 shuffles) & 36.5 \gain{6.3} & 22.4 \gain{3.2} & 30.3 \gain{4.8} & 26.2 \gain{1.6} & $1.46\times$ \\
\rowcolor{oursrow} 2 (reverse + shuffle, ours) & \textbf{37.0} \gain{6.8} & \textbf{25.6} \gain{6.4} & 30.3 \gain{4.8} & 26.0 \gain{1.4} & $1.00\times$ \\
\bottomrule
\end{tabular}
\label{tab:abl_negatives}
\end{table}
\expheading{Do more negatives help?}\label{supp:negatives}
Our \useloss loss (Sec.~\ref{sec:use}) contrasts each video with two negative views, a reversed and a randomly shuffled copy. Table~\ref{tab:abl_negatives} compares this with four negative views, a reversed copy and three different random shuffles, on \molmo and \qwenthreefivenine. With four negative views, the gains on \molmo are smaller, \gainup{6.3} instead of \gainup{6.8} on TimeBlind I-Acc and \gainup{3.2} instead of \gainup{6.4} on Vinoground Group, and the gains on \qwenthreefivenine are similar, \gainup{4.8} on TimeBlind I-Acc for both and \gainup{1.6} vs.\ \gainup{1.4} on Vinoground Group. Since each negative view requires an additional forward pass, four negative views also increase the training time by $1.46\times$. We therefore use two negative views in all experiments.

\expsep

\begin{table}[H]
\centering
\scriptsize
\setlength{\tabcolsep}{5pt}
\tabsetup
\caption{\textbf{Positive view of the \useloss loss.} Gains of our method on \molmo when the positive view drops $1$ (ours), $3$, or $5$ randomly chosen frames, keeping the negative views unchanged.}
\begin{tabular}{l?cc}
\toprule
Dropped frames & \makecell{TimeBlind\\I-Acc} & \makecell{Vinoground\\Group} \\
\midrule
\rowcolor{frozenrow} \textit{Baseline} & 30.2 & 19.2 \\
\rowcolor{oursrow} 1 (ours) & \textbf{37.0} \gain{6.8} & \textbf{25.6} \gain{6.4} \\
3 & 36.7 \gain{6.5} & 21.8 \gain{2.6} \\
5 & 35.7 \gain{5.5} & 21.6 \gain{2.4} \\
\bottomrule
\end{tabular}
\label{tab:abl_positive}
\end{table}

\expheading{How many frames should the positive view drop?}\label{supp:positive}
Following \citet{shapeoftime}, the positive view of the \useloss loss drops one randomly chosen frame (Sec.~\ref{sec:use}). Table~\ref{tab:abl_positive} compares this with dropping $3$ or $5$ randomly chosen frames on \molmo, keeping the negative views unchanged. Dropping one frame yields the largest gains on both benchmarks, \gainup{6.8} on TimeBlind I-Acc and \gainup{6.4} on Vinoground Group. On TimeBlind I-Acc, dropping $3$ frames yields a slightly smaller gain (\gainup{6.5}) and dropping $5$ frames a smaller gain (\gainup{5.5}). On Vinoground Group, both yield smaller gains, \gainup{2.6} and \gainup{2.4}.

\expsep

\begin{table}[H]
\centering
\scriptsize
\setlength{\tabcolsep}{5pt}
\tabsetup
\caption{\textbf{Self-supervised question answering vs.\ the \useloss loss.} We replace the \useloss loss with a cross-entropy loss on a question whose answer is derived from the video itself, either whether the video plays forward or in reverse, or where black frames were inserted into the video. On \molmo, both tasks yield smaller gains than the \useloss loss, and locating black frames lowers Vinoground Group.}
\begin{tabular}{l?cc}
\toprule
Objective & \makecell{TimeBlind\\I-Acc} & \makecell{Vinoground\\Group} \\
\midrule
\rowcolor{frozenrow} \textit{Baseline} & 30.2 & 19.2 \\
QA: forward or reverse & 32.5 \gain{2.3} & 20.8 \gain{1.6} \\
QA: locate black frames & 30.8 \gain{0.6} & 18.2 {\scriptsize\color{grouphead}-1.0} \\
\rowcolor{oursrow} \useloss loss (ours) & \textbf{37.0} \gain{6.8} & \textbf{25.6} \gain{6.4} \\
\bottomrule
\end{tabular}
\label{tab:abl_pretext}
\end{table}

\expheading{Can a self-supervised question-answering task replace the order loss?}\label{supp:pretext}
We replace the \useloss loss (Sec.~\ref{sec:use}) with a cross-entropy loss on one of two self-supervised question-answering tasks, i.e., questions whose answers are derived from the video itself, keeping the alignment loss and the KL term unchanged. One asks whether a video plays forward or in reverse (e.g., \textit{``Is this video playing forward?''}), and the other where black frames were inserted into a video. On \molmo, these tasks improve TimeBlind I-Acc by only \gainup{2.3} and \gainup{0.6}, respectively, compared to \gainup{6.8} with the \useloss loss. On Vinoground Group, they change the score by \gainup{1.6} and \gaindn{1.0}, respectively, compared to \gainup{6.4} (Table~\ref{tab:abl_pretext}).

\subsection{Training setup}

\begin{table}[H]
\centering
\scriptsize
\setlength{\tabcolsep}{5pt}
\tabsetup
\caption{\textbf{LoRA placement.} Gains of our method on \molmo with LoRA added to all LLM layers (ours), to layers 1--22, i.e., all layers up to and including $\mathcal{S}$, or only to the layers $\mathcal{S}$ (20--22) where we compute the alignment loss.}
\begin{tabular}{l?cc}
\toprule
LoRA layers & \makecell{TimeBlind\\I-Acc} & \makecell{Vinoground\\Group} \\
\midrule
\rowcolor{frozenrow} \textit{Baseline} & 30.2 & 19.2 \\
Only $\mathcal{S}$ (20--22) & 32.2 \gain{2.0} & 21.8 \gain{2.6} \\
1--22 & \textbf{38.5} \gain{8.3} & 22.2 \gain{3.0} \\
\rowcolor{oursrow} All (ours) & 37.0 \gain{6.8} & \textbf{25.6} \gain{6.4} \\
\bottomrule
\end{tabular}
\label{tab:abl_lora}
\end{table}

\expheading{Is LoRA on all layers needed?}\label{supp:lora}
We add LoRA to all LLM layers, although we compute the alignment loss only on the layers $\mathcal{S}$ (Sec.~\ref{sec:implementation}). Table~\ref{tab:abl_lora} compares this with adding LoRA only to the layers $\mathcal{S}$, i.e., layers 20--22 of \molmo, or to layers 1--22, i.e., all layers up to and including $\mathcal{S}$. In both settings, all three losses, including the \useloss loss and the KL term computed at the last layer, update only the weights of these layers. The weights of all other layers remain frozen, although the representations of the later layers can still change. Adding LoRA only to $\mathcal{S}$ yields the smallest gains, \gainup{2.0} on TimeBlind I-Acc and \gainup{2.6} on Vinoground Group. Adding LoRA to layers 1--22 yields a larger gain on TimeBlind I-Acc (\gainup{8.3} vs.\ \gainup{6.8}), but a smaller gain on Vinoground Group (\gainup{3.0} vs.\ \gainup{6.4}). Adding LoRA to all layers yields large gains on both benchmarks, so we use it for all models.

\expsep

\begin{table}[H]
\centering
\scriptsize
\setlength{\tabcolsep}{5pt}
\tabsetup
\caption{\textbf{Training the connector.} Additionally fine-tuning the connector, besides the LLM, changes the gains of our method by at most $0.6$, so we keep the connector frozen for all models.}
\begin{tabular}{ll?cc}
\toprule
Model & Trained modules & \makecell{TimeBlind\\I-Acc} & \makecell{Vinoground\\Group} \\
\midrule
\multirow{3}{*}{\molmo}
 & \cellcolor{frozenrow}\textit{Baseline} & \cellcolor{frozenrow}30.2 & \cellcolor{frozenrow}19.2 \\
 & \cellcolor{oursrow}LLM (ours) & \cellcolor{oursrow}\textbf{37.0} \gain{6.8} & \cellcolor{oursrow}\textbf{25.6} \gain{6.4} \\
 & LLM + connector & 36.8 \gain{6.6} & \textbf{25.6} \gain{6.4} \\
\midrule
\multirow{3}{*}{\qwenthreefivenine}
 & \cellcolor{frozenrow}\textit{Baseline} & \cellcolor{frozenrow}25.5 & \cellcolor{frozenrow}24.6 \\
 & \cellcolor{oursrow}LLM (ours) & \cellcolor{oursrow}30.3 \gain{4.8} & \cellcolor{oursrow}26.0 \gain{1.4} \\
 & LLM + connector & \textbf{30.5} \gain{5.0} & \textbf{26.6} \gain{2.0} \\
\bottomrule
\end{tabular}
\label{tab:abl_connector}
\end{table}

\expheading{Does fine-tuning the connector help?}\label{supp:connector}
We fine-tune only the LLM and keep the connector frozen (Sec.~\ref{sec:implementation}). Table~\ref{tab:abl_connector} compares this with additionally fine-tuning the connector. On \molmo, the gains remain nearly unchanged, \gainup{6.6} instead of \gainup{6.8} on TimeBlind I-Acc and \gainup{6.4} on Vinoground Group for both. On \qwenthreefivenine, the gains increase slightly, from \gainup{4.8} to \gainup{5.0} on TimeBlind I-Acc and from \gainup{1.4} to \gainup{2.0} on Vinoground Group. As fine-tuning the connector changes the gains by at most $0.6$, and since the connector architecture differs between models, we keep it frozen for all models.

\expsep

\begin{table}[H]
\centering
\scriptsize
\setlength{\tabcolsep}{5pt}
\tabsetup
\caption{\textbf{Supervised fine-tuning with the KL term.} Gains on \molmo of supervised fine-tuning (SFT) on the same videos, without and with the KL term of our method ($\lambda_{\text{KL}}{=}1$). Adding the KL term lowers the gains of SFT.}
\begin{tabular}{l?cc}
\toprule
Method & \makecell{TimeBlind\\I-Acc} & \makecell{Vinoground\\Group} \\
\midrule
\rowcolor{frozenrow} \textit{Baseline} & 30.2 & 19.2 \\
SFT & 33.7 \gain{3.5} & 20.8 \gain{1.6} \\
SFT + KL & 31.8 \gain{1.6} & 19.0 {\scriptsize\color{grouphead}-0.2} \\
\rowcolor{oursrow} Ours & \textbf{37.0} \gain{6.8} & \textbf{25.6} \gain{6.4} \\
\bottomrule
\end{tabular}
\label{tab:abl_sft_kl}
\end{table}

\expheading{Are the gains over supervised fine-tuning due to the KL term?}\label{supp:sft_kl}
In Sec.~\ref{sec:5_analysis}, we compare our method to supervised fine-tuning (SFT) on the same training videos, without the KL term. To test whether the KL term accounts for this difference, we add it to SFT with $\lambda_{\text{KL}}{=}1$, as in our method. This lowers the gains of SFT from \gainup{3.5} to \gainup{1.6} on TimeBlind I-Acc, and from \gainup{1.6} to \gaindn{0.2} on Vinoground Group (Table~\ref{tab:abl_sft_kl}), compared to \gainup{6.8} and \gainup{6.4} with our method. 
This suggests that the gains of our method over SFT are not due to the KL term alone.

\expsep

\begin{figure}[H]
\centering
\begin{tikzpicture}[
  font=\small,
  box/.style={draw, rounded corners=2pt, minimum height=0.75cm, minimum width=2.1cm, align=center, inner sep=3pt},
  frozen/.style={box, fill=gray!12},
  train/.style={box, fill=orange!18, draw=orange!70!black},
  arr/.style={-{Latex[length=2mm]}, thick},
  ref/.style={-{Latex[length=2mm]}, thick, dashed, draw=blue!60!black},
  lbl/.style={font=\footnotesize, text=blue!60!black},
  node distance=0.55cm and 0.55cm
]
\node[align=center] (fa) {Frames};
\node[frozen, right=of fa] (vea) {Vision encoder\\(frozen)};
\node[frozen, right=of vea] (cona) {Connector\\(frozen)};
\node[train, right=of cona] (llma) {LLM\\(LoRA)};
\draw[arr] (fa) -- (vea);
\draw[arr] (vea) -- (cona);
\draw[arr] (cona) -- (llma);
\draw[ref] (vea.south) -- ++(0,-0.55) -| node[lbl, pos=0.25, below] {alignment loss on layers $S$} (llma.south);
\node[anchor=east, font=\bfseries] at ([xshift=-0.3cm]fa.west) {(a)};

\node[align=center, below=2.1cm of fa] (fb) {Frames};
\node[train, right=of fb] (veb) {Vision encoder\\(LoRA)};
\node[frozen, right=of veb] (conb) {Connector\\(frozen)};
\node[train, right=of conb] (llmb) {LLM\\(LoRA)};
\node[frozen, below=0.55cm of veb] (vefz) {Vision encoder\\(frozen)};
\draw[arr] (fb) -- (veb);
\draw[arr] (veb) -- (conb);
\draw[arr] (conb) -- (llmb);
\draw[arr] (fb) |- (vefz);
\draw[ref] (vefz.east) -| node[lbl, pos=0.25, below] {alignment loss on layers $S$} (llmb.south);
\node[anchor=east, font=\bfseries] at ([xshift=-0.3cm]fb.west) {(b)};
\end{tikzpicture}
\caption{\textbf{Fine-tuning the vision encoder.} (a) Our setting: LoRA is added only to the LLM, and the frozen vision encoder is the reference of the alignment loss on the layers $S$. (b) LoRA is additionally added to all layers of the vision encoder, and a frozen copy of it serves as the reference. The results are in Table~\ref{tab:vit_lora}.}
\label{fig:vit_lora}
\end{figure}

\begin{table}[H]
\centering
\scriptsize
\setlength{\tabcolsep}{5pt}
\tabsetup
\caption{\textbf{Fine-tuning the vision encoder.} Gains of our method on \molmo when LoRA is added only to the LLM (ours), or additionally to all layers of the vision encoder. When the vision encoder is fine-tuned, a frozen copy of it serves as the reference of the alignment loss. Fine-tuning the vision encoder does not increase the gains, so we keep it frozen for all models.}
\begin{tabular}{l?cc}
\toprule
Trained modules & \makecell{TimeBlind\\I-Acc} & \makecell{Vinoground\\Group} \\
\midrule
\rowcolor{frozenrow}\textit{Baseline} & 30.2 & 19.2 \\
\rowcolor{oursrow}LLM (ours) & \textbf{37.0} \gain{6.8} & \textbf{25.6} \gain{6.4} \\
LLM + vision encoder & 36.5 \gain{6.3} & \textbf{25.6} \gain{6.4} \\
\bottomrule
\end{tabular}
\label{tab:vit_lora}
\end{table}

\expheading{Does fine-tuning the vision encoder help?}\label{supp:vit_lora}
We fine-tune only the LLM and keep the vision encoder frozen (Sec.~\ref{sec:implementation}). Table~\ref{tab:vit_lora} compares this with additionally adding LoRA to all layers of the vision encoder of \molmo. Since the vision encoder then changes during training, we keep a frozen copy of it as the reference of the alignment loss. The LLM receives the features of the fine-tuned vision encoder, while the alignment loss compares the LLM features at layers $S$ with the features of the frozen copy, as in our method. The KL term is also computed with respect to the baseline model, as in our method. With the fine-tuned vision encoder, our method improves TimeBlind I-Acc by \gainup{6.3} and Vinoground Group by \gainup{6.4}, compared to \gainup{6.8} and \gainup{6.4} with the frozen vision encoder. As fine-tuning the vision encoder does not increase the gains, we keep it frozen for all models.

\expsep

\begin{table}[H]
\centering
\scriptsize
\setlength{\tabcolsep}{5pt}
\tabsetup
\caption{\textbf{Mix of the training data.} Gains of our method on \molmo for different shares of CiA and LLaVA-Video videos, keeping the total of $51{,}984$ training samples fixed.}
\begin{tabular}{l?cc}
\toprule
CiA / LLaVA-Video (\%) & \makecell{TimeBlind\\I-Acc} & \makecell{Vinoground\\Group} \\
\midrule
\rowcolor{frozenrow} \textit{Baseline} & 30.2 & 19.2 \\
10 / 90 & 34.7 \gain{4.5} & 23.6 \gain{4.4} \\
30 / 70 & 36.8 \gain{6.6} & 25.0 \gain{5.8} \\
\rowcolor{oursrow} 52 / 48 (ours) & \textbf{37.0} \gain{6.8} & \textbf{25.6} \gain{6.4} \\
70 / 30 & 36.0 \gain{5.8} & 24.6 \gain{5.4} \\
90 / 10 & 36.0 \gain{5.8} & 24.0 \gain{4.8} \\
\bottomrule
\end{tabular}
\label{tab:abl_data}
\end{table}

\expheading{Does the mix of the two data sources matter?}\label{supp:data}
We train on $51{,}984$ videos, $26{,}984$ from CiA~\cite{cia} and $25{,}000$ randomly sampled from LLaVA-Video~\cite{llavavideo}, i.e., about $52\%$ and $48\%$, respectively (Sec.~\ref{sec:implementation}). Table~\ref{tab:abl_data} compares this with a CiA share of $10\%$, $30\%$, $70\%$, or $90\%$ on \molmo. Each mix keeps the total number of training samples at $51{,}984$, such that the number of training steps remains the same, and only changes the number of samples from each source. All samples come from our training videos. For example, a CiA share of $10\%$ requires about $5.2$K CiA samples and $46.8$K LLaVA-Video samples. We therefore randomly sample $5.2$K of the $26{,}984$ CiA videos. As our training set contains only $25{,}000$ LLaVA-Video videos, we use all of them once, and repeat about $21.8$K randomly chosen ones, such that no video appears more than twice. We build the $30\%$ mix in the same way, and the $70\%$ and $90\%$ mixes with the roles of the two sources swapped. All other settings remain unchanged. All mixes improve both benchmarks, by \gainup{4.5} to \gainup{6.8} on TimeBlind I-Acc and \gainup{4.4} to \gainup{6.4} on Vinoground Group. A CiA share of 30\% to 90\% yields gains of \gainup{5.8} to \gainup{6.8} on TimeBlind I-Acc, and a CiA share of 10\% yields the smallest.

\expsep

\begin{table}[H]
\centering
\small
\tabsetup
\caption{\textbf{Prompt during training.} Gains of our method on \molmo{} with different prompts given with each video when computing the alignment and order losses. All three prompts improve both benchmarks, and our prompt yields the largest gain on TimeBlind I-Acc.}
\begin{tabular}{lcc}
\toprule
 & TimeBlind & Vinoground \\
Prompt & I-Acc & Group \\
\midrule
Baseline & 30.2 & 19.2 \\
``Is this an indoor or an outdoor scene?'' & 34.5 \gain{4.3} & 26.0 \gain{6.8} \\
``List the objects present in this video.'' & 36.8 \gain{6.6} & 24.8 \gain{5.6} \\
\rowcolor{oursrow}
``Describe this video in one sentence.'' (ours) & 37.0 \gain{6.8} & 25.6 \gain{6.4} \\
\bottomrule
\end{tabular}
\label{tab:prompt}
\end{table}

\expheading{Does the choice of prompt matter?}\label{supp:prompt}
We give each training video together with the prompt ``Describe this video in one sentence.'' (Sec.~5.1). Table~\ref{tab:prompt} compares this with a less specific prompt, ``Is this an indoor or an outdoor scene?'', and a more specific prompt, ``List the objects present in this video.'', on \molmo{}, keeping all other settings unchanged. All three prompts improve both benchmarks. Our prompt yields the largest gain on TimeBlind I-Acc, \gainup{6.8}, compared to \gainup{4.3} with the less specific and \gainup{6.6} with the more specific prompt. On Vinoground Group, the less specific prompt yields a slightly larger gain than ours, \gainup{6.8} vs.\ \gainup{6.4}, and the more specific prompt a smaller gain, \gainup{5.6}.

\expsep

\subsection{Robustness}

\begin{table}[h]
\centering
\scriptsize
\setlength{\tabcolsep}{5pt}
\tabsetup
\caption{\textbf{Variation across seeds.} Results of \molmo fine-tuned with three random seeds. Our method improves both benchmarks with every seed.}
\begin{tabular}{l?cc}
\toprule
Run & \makecell{TimeBlind\\I-Acc} & \makecell{Vinoground\\Group} \\
\midrule
\rowcolor{frozenrow} \textit{Baseline} & 30.2 & 19.2 \\
Seed 42 & 37.0 \gain{6.8} & 25.6 \gain{6.4} \\
Seed 1  & 37.0 \gain{6.8} & 24.2 \gain{5.0} \\
Seed 2  & 36.8 \gain{6.6} & 23.8 \gain{4.6} \\
\midrule
\rowcolor{oursrow} Mean $\pm$ std & \textbf{36.9} $\pm$ 0.1 & \textbf{24.5} $\pm$ 0.9 \\
\bottomrule
\end{tabular}
\label{tab:seeds}
\end{table}
\expheading{Are the gains robust across random seeds?}\label{supp:seeds}
To measure the variation introduced by randomness, we train \molmo with three random seeds, which change the LoRA initialization, the order of the training videos, the frame dropped in the positive view, the shuffled negative view, and the dropout masks, while the training data and evaluation remain fixed. Seed 42 is our default seed, used for all other results. Across seeds, our method improves TimeBlind I-Acc by \gainup{6.7} and Vinoground Group by \gainup{5.3} on average, with standard deviations of $0.1$ and $0.9$ (Table~\ref{tab:seeds}). Seed $42$ was fixed before the other runs.

\expsep

\newpage

\subsection{Benchmark gains}

\begin{figure}[H]
\centering
\includegraphics[width=\linewidth]{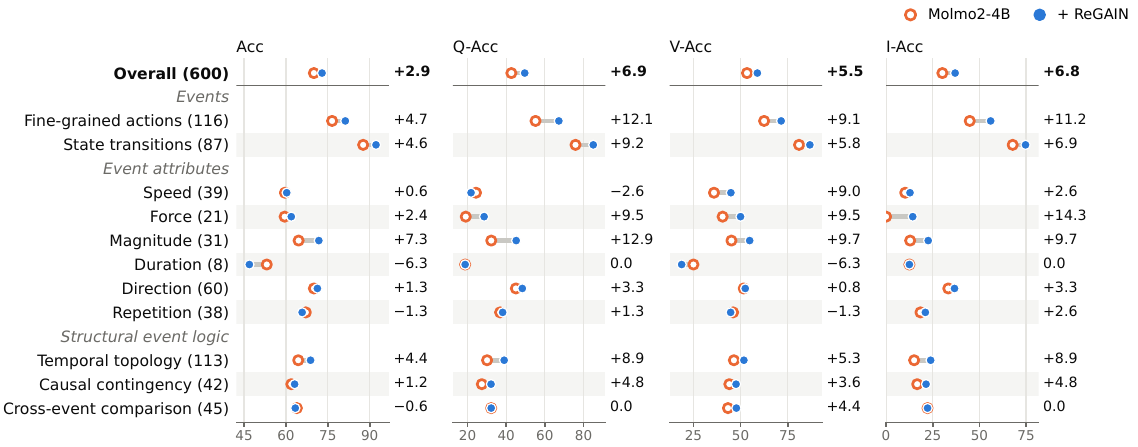}
\caption{\textbf{Results per category on TimeBlind.} Acc, Q-Acc, V-Acc, and I-Acc of \molmo{} (\markbase) and \molmo{} + ReGAIN (\markours) for each category, with the number of instances in parentheses and the gain on the right.}
\label{fig:cat_timeblind}
\end{figure}

\begin{figure}[H]
\centering
\includegraphics[width=\linewidth]{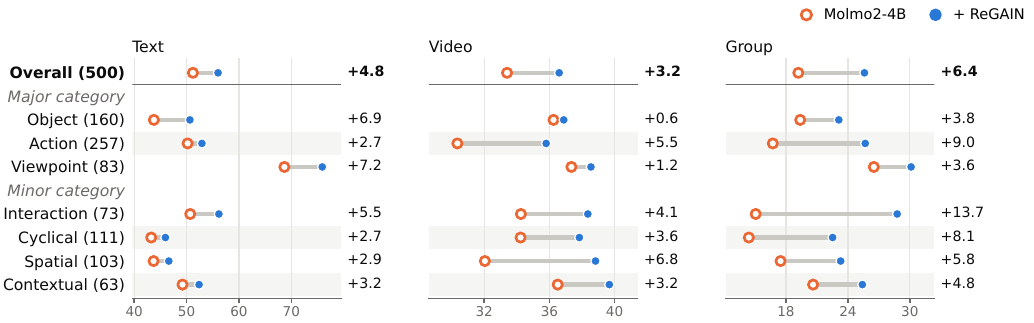}
\caption{\textbf{Results per category on Vinoground.} Text, video, and group scores of \molmo{} (\markbase) and \molmo{} + ReGAIN (\markours) for each category, with the number of pairs in parentheses and the gain on the right. The minor categories overlap with the major ones, and not every pair has a minor category.}
\label{fig:cat_vinoground}
\end{figure}

\begin{figure}[H]
\centering
\begin{minipage}[t]{0.485\linewidth}
  \centering
  \includegraphics[width=\linewidth]{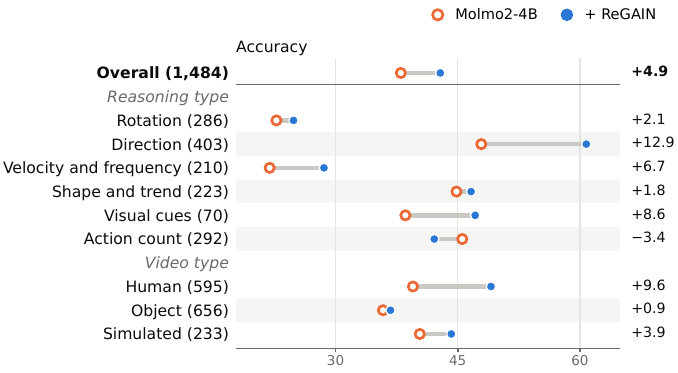}
  \caption{\textbf{Results per category on TOMATO.} Accuracy of \molmo{} (\markbase) and \molmo{} + ReGAIN (\markours) for each reasoning type and video type, with the number of questions in parentheses and the gain on the right. The video types overlap with the reasoning types.}
  \label{fig:cat_tomato}
\end{minipage}\hfill
\begin{minipage}[t]{0.485\linewidth}
  \centering
  \includegraphics[width=\linewidth]{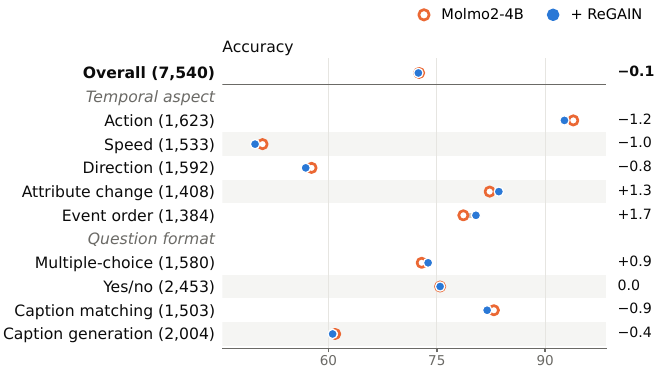}
  \caption{\textbf{Results per category on TempCompass.} Accuracy of \molmo{} (\markbase) and \molmo{} + ReGAIN (\markours) for each temporal aspect and question format, with the number of questions in parentheses and the gain on the right. The question formats overlap with the temporal aspects.}
  \label{fig:cat_tempcompass}
\end{minipage}
\end{figure}

\begin{figure}[H]
\centering
\includegraphics[width=0.5\linewidth]{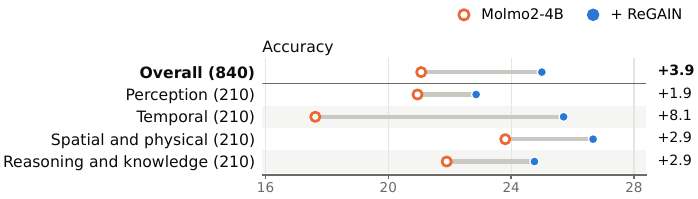}
\caption{\textbf{Results per capability group on Video-Index.} Accuracy of \molmo{} (\markbase) and \molmo{} + ReGAIN (\markours) for each capability group, with the number of questions in parentheses and the gain on the right.}
\label{fig:cat_videoindex}
\end{figure}

\begin{figure}[H]
\centering
\includegraphics[width=\linewidth]{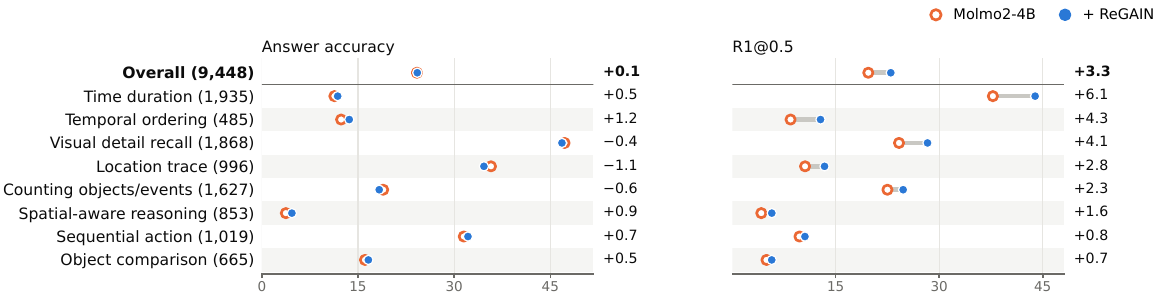}
\caption{\textbf{Results per question type on S-EMBER.} Answer accuracy and R1@0.5 (Table~\ref{tab:sember}) of \molmo{} (\markbase) and \molmo{} + ReGAIN (\markours) for each question type, with the number of questions in parentheses and the gain on the right.}
\label{fig:cat_sember}
\end{figure}

\expheading{How do the gains vary across the categories of each benchmark?}\label{supp:categories}
Figs.~\ref{fig:cat_timeblind}--\ref{fig:cat_sember} break down the results of \molmo{} by the categories that each benchmark defines (Sec.~\ref{sec:supp_benchmarks}). Our method improves the I-Acc on 9 of the 11 TimeBlind categories (Fig.~\ref{fig:cat_timeblind}), the group score on all three major and all four minor categories of Vinoground (Fig.~\ref{fig:cat_vinoground}), and the accuracy on five of the six reasoning types and all three video types of TOMATO (Fig.~\ref{fig:cat_tomato}). On Video-Index, the largest gain is on the temporal capability group, +8.1\% (Fig.~\ref{fig:cat_videoindex}), and on S-EMBER, R1@0.5 improves on all eight question types (Fig.~\ref{fig:cat_sember}).

\noindent\textbf{Failures.} The accuracy on action count in TOMATO drops by 3.4\% (Fig.~\ref{fig:cat_tomato}, Sec.~\ref{sec:5_analysis}), and the I-Acc on duration and cross-event comparison in TimeBlind is unchanged (Fig.~\ref{fig:cat_timeblind}). On TempCompass, the accuracy drops by up to 1.2\% on action, speed, and direction, and by up to 0.9\% on caption matching and caption generation (Fig.~\ref{fig:cat_tempcompass}). On S-EMBER, the answer accuracy drops by up to 1.1\% on location trace, counting objects/events, and visual detail recall (Fig.~\ref{fig:cat_sember}). Note that some categories are small: 7 of the 11 TimeBlind categories have fewer than 50 instances, e.g., force (21) and duration (8), where a single instance changes the I-Acc by 4.8\% and 12.5\%, respectively. 

\newpage
\section{Additional Analysis}
\label{sec:supp_analysis}

\subsection{CKA between the vision encoder and the LLM}

\begin{figure}[H]
\centering
\includegraphics[width=0.8\linewidth]{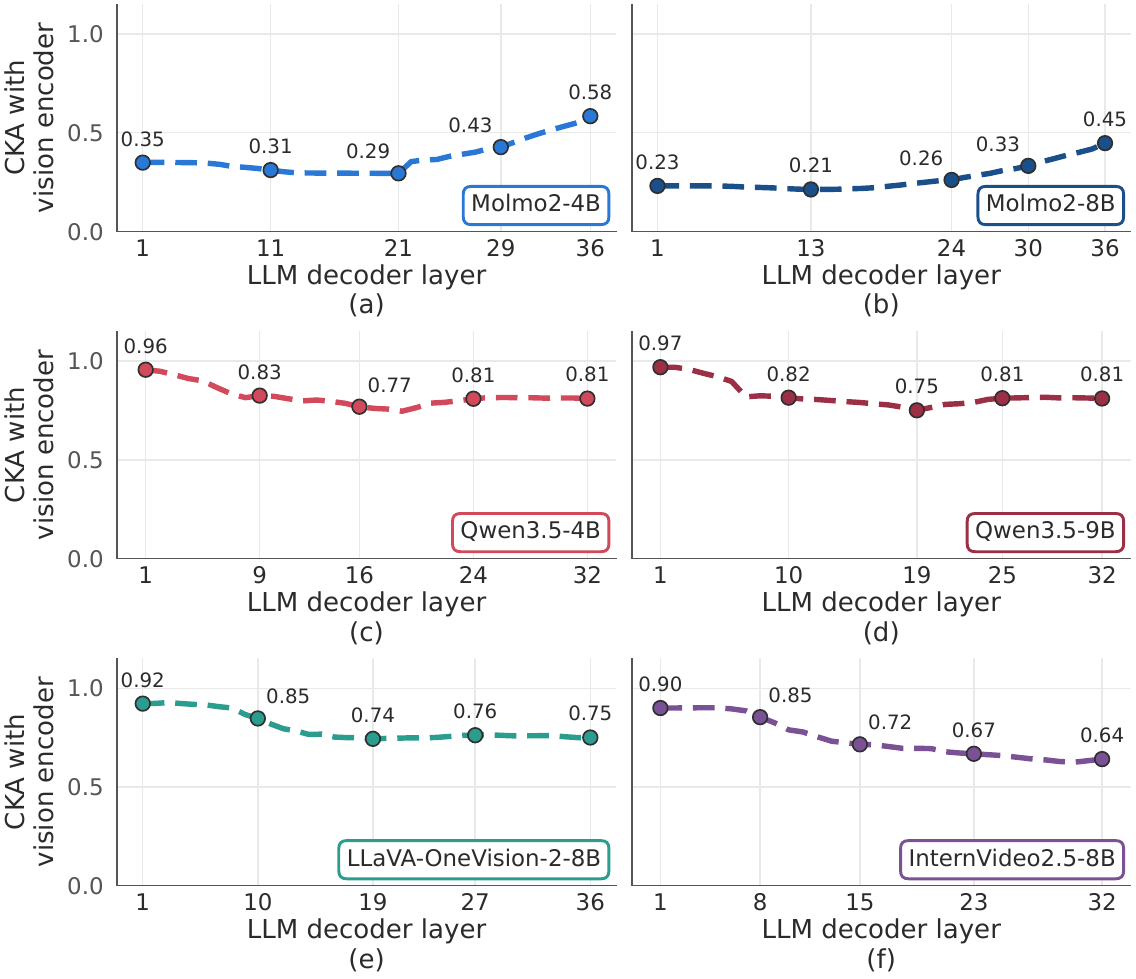}
\caption{\textbf{CKA in further MLLMs.} CKA between the vision encoder and each LLM layer, averaged over 1{,}000 held-out videos, for (a) \molmo, (b) Molmo2-8B, (c) Qwen3.5-4B, (d) \qwenthreefivenine, (e) LLaVA-OneVision-2-8B, and (f) InternVideo2.5-8B.}
\label{fig:cka_models}
\end{figure}

\expheading{Does the dip appear in other MLLMs?}\label{supp:cka_models}
We repeat the analysis of Sec.~\ref{sec:analysis} for Qwen3.5-4B~\cite{qwen35} and InternVideo2.5-8B~\cite{internvideo}, and show them alongside the four MLLMs of Fig.~\ref{fig:cka_llm} (Fig.~\ref{fig:cka_models}). Like \qwenthreefivenine, Qwen3.5-4B starts with a high CKA of $0.96$ at the first layer, dips to $0.77$ at layer $16$ in the middle layers, and rises again to $0.81$ at the last layer. The CKA of InternVideo2.5-8B drops from $0.90$ at the first layer to $0.72$ at layer 15, and continues to decrease to $0.64$ at the last layer.

\begin{figure}[H]
\centering
\includegraphics[width=0.8\linewidth]{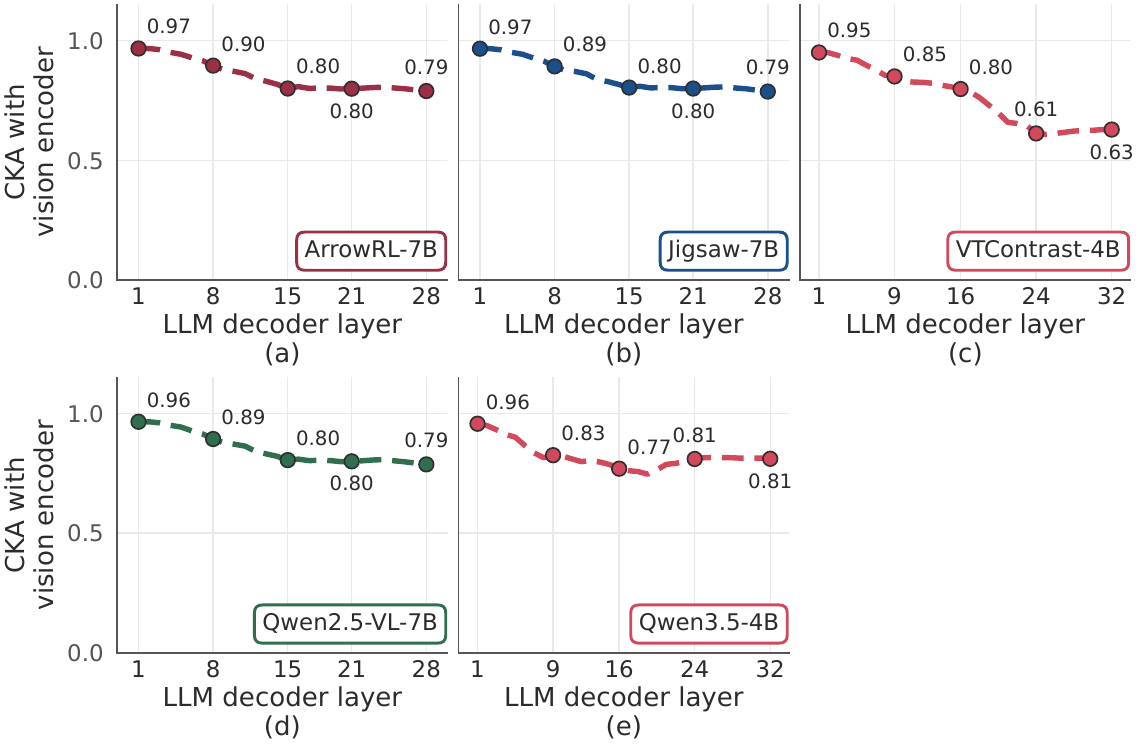}
\caption{\textbf{CKA after temporal post-training.} CKA between the vision encoder and each LLM layer, averaged over 1,000 held-out videos, for Qwen2.5-VL-7B post-trained with (a) ArrowRL~\cite{seeingaot} and (b) Visual Jigsaw~\cite{visualjigsaw}, (c) Qwen3.5-4B post-trained with VT-Contrast~\cite{shapeoftime}, and (d, e) the two models before post-training. ArrowRL-7B, Jigsaw-7B, and VTContrast-4B denote the post-trained models.}
\label{fig:cka_posttrained}
\end{figure}

We also repeat the analysis for MLLMs post-trained for temporal understanding, i.e., Qwen2.5-VL-7B~\cite{qwen25} with ArrowRL~\cite{seeingaot} and Visual Jigsaw~\cite{visualjigsaw}, and Qwen3.5-4B with VT-Contrast~\cite{shapeoftime} (Fig.~\ref{fig:cka_posttrained}). The CKA of Qwen2.5-VL-7B drops from $0.96$ at the first layer to $0.80$ at layer 15, and remains around $0.80$ up to the last layer. Post-training with ArrowRL or Visual Jigsaw leaves it nearly unchanged at every LLM layer, e.g., $0.80$ at layer 21 for all three models. Post-training Qwen3.5-4B with VT-Contrast leaves its CKA nearly unchanged up to layer 16, but lowers it in the later layers, e.g., from $0.81$ to $0.61$ at layer 24.

\expsep

\begin{figure}[H]
  \centering
  \includegraphics[width=0.8\linewidth]{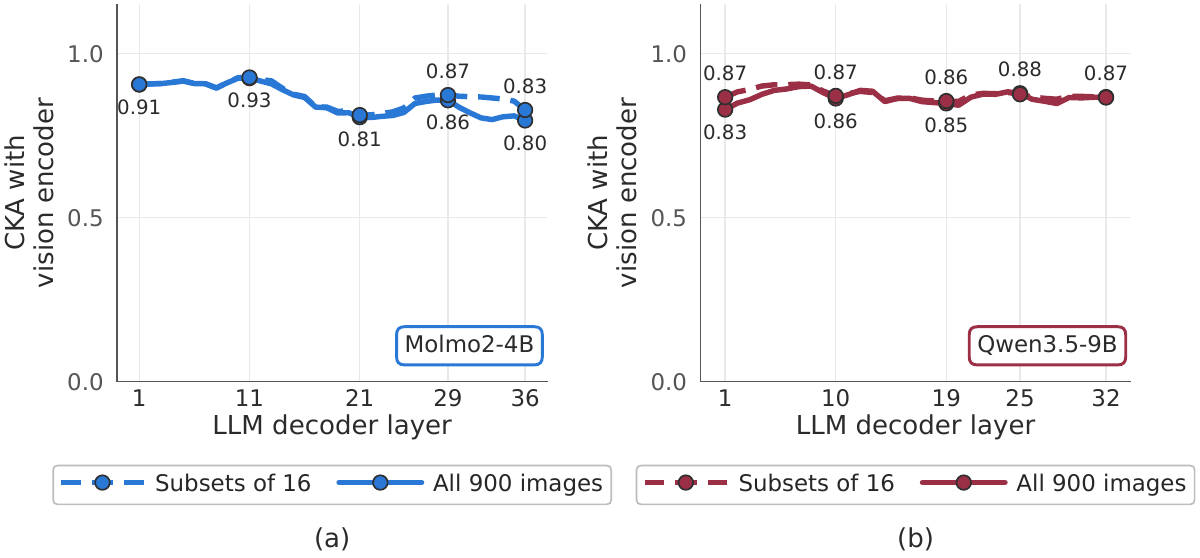}
  \caption{\textbf{Image CKA over all images.} CKA between the vision encoder and each LLM layer across images, for (a) \molmo and (b) \qwenthreefivenine, computed on all $900$ MMMU images (solid) and averaged over $1{,}000$ random subsets of $16$ images (dashed). In both models, the two curves remain close throughout the LLM.}
  \label{fig:cka_image_subsets}
\end{figure}

\expheading{Does the image result hold over all 900 images?}\label{supp:cka_900}
In Sec.~\ref{sec:fades}, we compute the image CKA on subsets of $16$ MMMU images, to match the $16$ frames per video. To test whether this small number of samples affects the result, we also compute the CKA on all $900$ images at once (Fig.~\ref{fig:cka_image_subsets}). For both \molmo and \qwenthreefivenine, the two curves remain close throughout the LLM. At layer 21, where the video CKA of \molmo reaches its minimum of $0.29$, the image CKA is $0.81$ in both settings. This suggests that the gap between images and videos is not due to the number of samples.

\expsep

\begin{figure}[H]
\centering
\includegraphics[width=0.90\linewidth]{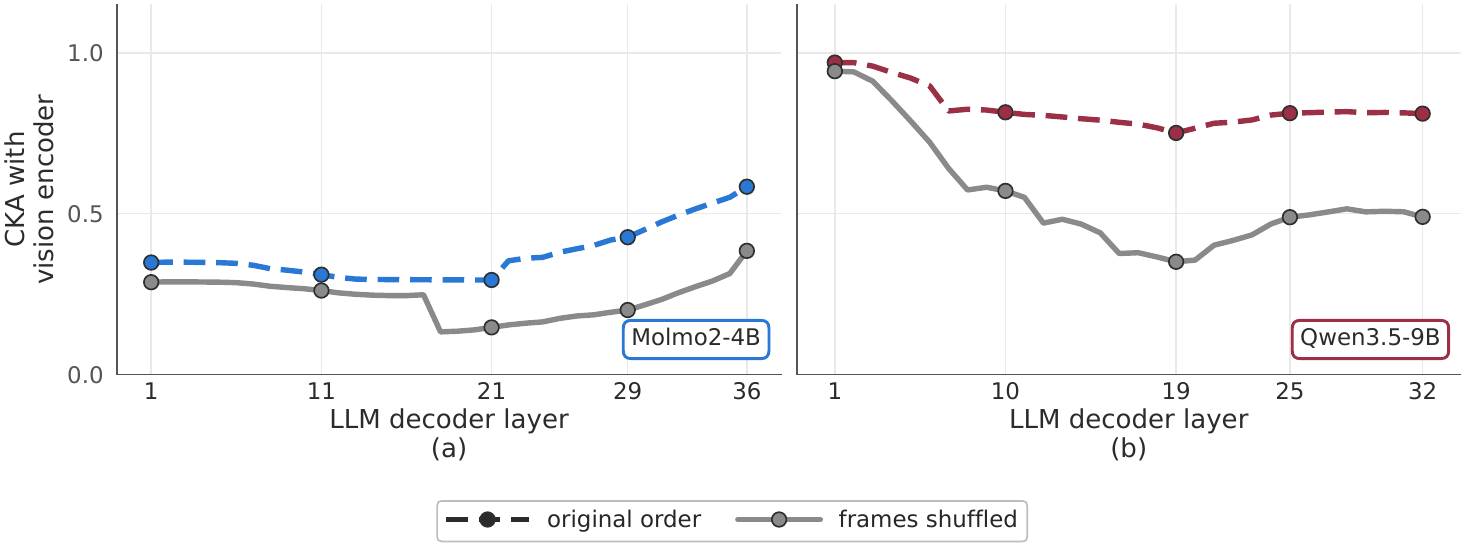}
\caption{\textbf{CKA with shuffled frames.} CKA between the vision encoder and each LLM layer for (a) \molmo and (b) \qwenthreefivenine, averaged over 1{,}000 held-out videos, with the frames in their original order (dashed) or shuffled (solid gray).}
\label{fig:cka_shuffle}
\end{figure}

\expheading{Is the CKA lower when the frames are shuffled?}\label{supp:cka_shuffle}
We repeat the analysis of Sec.~\ref{sec:analysis} on held-out videos with their frames shuffled, using the same shuffled video for the vision encoder and the LLM (Fig.~\ref{fig:cka_shuffle}). At the first LLM layer, shuffling only slightly lowers the CKA, from $0.35$ to $0.29$ for \molmo and from $0.97$ to $0.94$ for \qwenthreefivenine. In the middle layers, however, it roughly halves the CKA, e.g., from $0.29$ to $0.15$ at layer 21 of \molmo and from $0.75$ to $0.35$ at layer 19 of \qwenthreefivenine. Thus, the CKA, especially in the middle layers, depends not only on the content of the frames, but also on their order.

\expsep

\begin{figure}[H]
\centering
\includegraphics[width=0.5\linewidth]{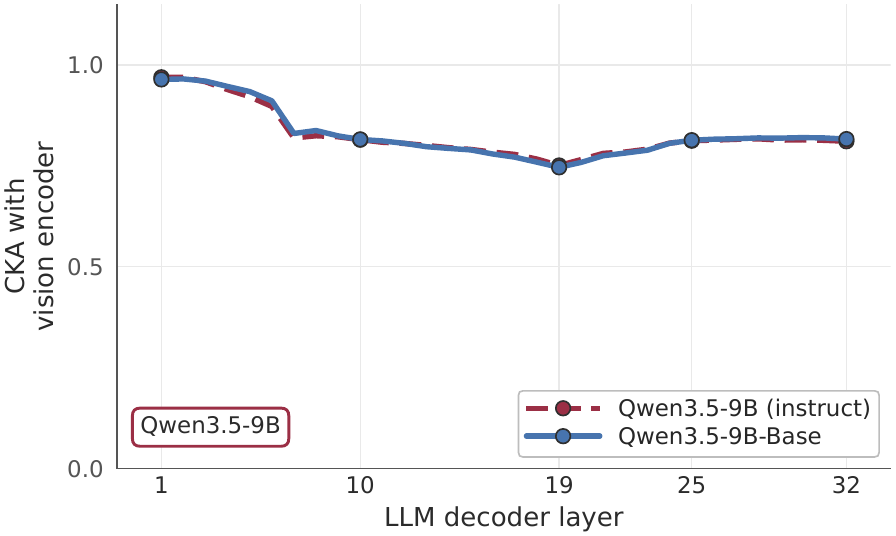}
\caption{\textbf{CKA before instruction tuning.} CKA between the vision encoder and each LLM layer for \qwenthreefivenine-Base (solid) and \qwenthreefivenine (dashed), averaged over 1{,}000 held-out videos.}
\label{fig:cka_base}
\end{figure}

\expheading{Does the dip come from instruction tuning?}\label{supp:cka_base}
In Sec.~\ref{sec:conclusion}, we raise the question of whether our findings hold before instruction tuning. As a first step, we repeat the analysis of Sec.~\ref{sec:analysis} for Qwen3.5-9B-Base, i.e., the model before instruction tuning (Fig.~\ref{fig:cka_base}). Its CKA closely follows that of \qwenthreefivenine at every LLM layer, and also drops from $0.97$ at the first layer to $0.75$ at layer 19. Thus, for \qwenthreefivenine, the dip is already present before instruction tuning.

\expsep

\subsection{Training dynamics}

\begin{figure}[ht]
  \centering
  \includegraphics[width=0.8\columnwidth]{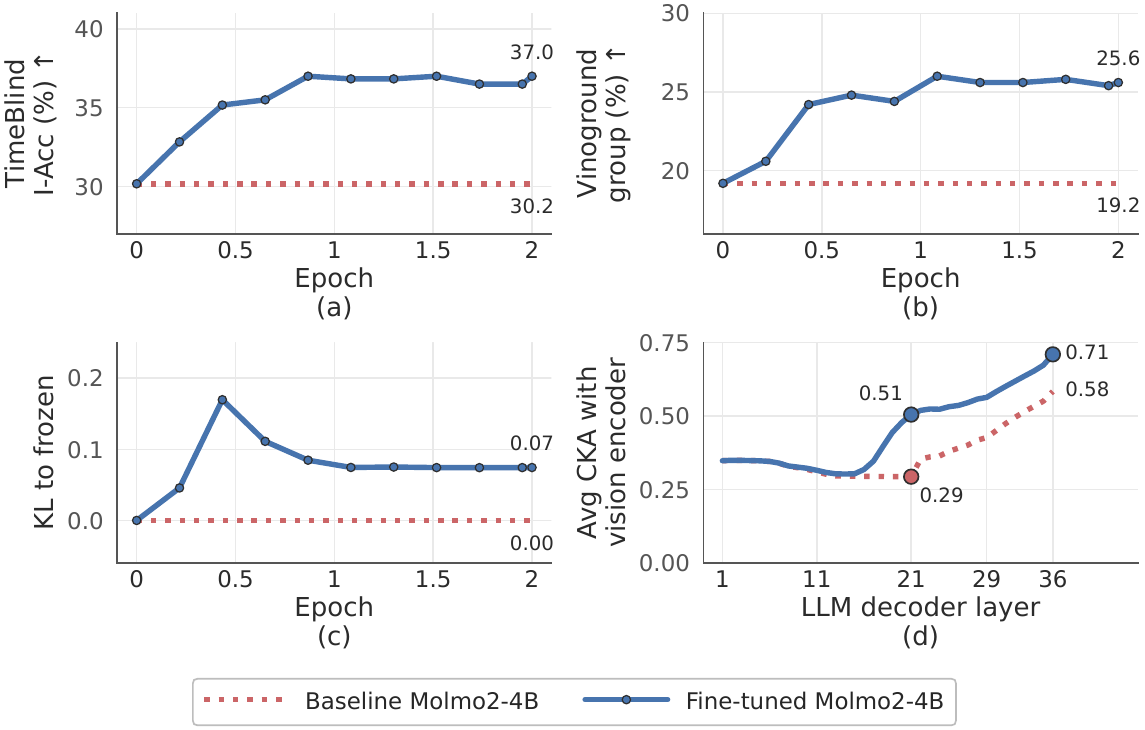}
  \caption{\textbf{\molmo during fine-tuning.} (a) TimeBlind I-Acc and (b) Vinoground Group improve mostly within the first epoch and then stay stable. (c) The KL divergence from the baseline model peaks early and settles at $0.07$. (d) CKA with the vision encoder increases in the layers where the alignment loss is applied, e.g., from $0.29$ to $0.51$ at layer 21, and also at the last layer ($0.58$ to $0.71$). (c, d) use held-out videos.}
  \label{fig:training}
\end{figure}
\expheading{How does the model change during fine-tuning?}\label{supp:dynamics}
We repeat the CKA analysis of Sec.~\ref{sec:fades} on held-out videos for the fine-tuned \molmo (Fig.~\ref{fig:training}d). Recall that we fine-tune all LLM layers, but compute the alignment loss only on layers 20--22 (Sec.~\ref{sec:restore}), where the CKA of the baseline model is lowest. The CKA increases in these layers, e.g., from $0.29$ to $0.51$ at layer 21, as well as in the following layers. Meanwhile, the KL divergence to the baseline model settles at $0.07$ (Fig.~\ref{fig:training}c), indicating that the fine-tuned model deviates slightly from the baseline while improving on temporal benchmarks (Fig.~\ref{fig:training}a--b).

\expsep


\subsection{Final token}

\begin{table}[H]
\centering
\footnotesize
\setlength{\tabcolsep}{6pt}
\tabsetup
\begin{tabular}{l?Fc}
\toprule
 & \multicolumn{2}{c}{{\color{grouphead}Cosine similarity}} \\
\cmidrule(lr){2-3}
View & \multicolumn{1}{c}{Baseline} & Ours \\
\midrule
Drop one frame (positive) & 0.999 & 0.826 \\
\midrule
Reverse (negative)        & 0.997 & 0.344 \\
Shuffle (negative)        & 0.997 & 0.284 \\
\bottomrule
\end{tabular}
\caption{\textbf{Final token representation under different views.} Cosine similarity between the final token representation of a video and that of each of its views (Eq.~\eqref{eq:sim}) for \molmo, averaged over held-out videos, before (Baseline) and after fine-tuning with our method. The \useloss loss requires the final token representation to be more similar to the positive view than to the negative views (Eq.~\eqref{eq:use}).}
\label{tab:use}
\end{table}

\expheading{Does the final token respond to reordering?}\label{supp:final_token}
Our method trains the final token to change when a video is reordered, but not when a single frame is dropped (Sec.~\ref{sec:use}). To test this, we compute the cosine similarity between the final token representation of each of the held-out videos and that of each of its views (Eq.~\eqref{eq:sim}) for \molmo, and average it over the videos (Table~\ref{tab:use}). In the baseline model, the final token representation remains nearly identical to the negative views, with a cosine similarity of $0.997$. After fine-tuning, the cosine similarity drops to $0.344$ for reversed and $0.284$ for shuffled videos, while it drops only to $0.826$ for videos with one frame dropped. Note that the \useloss loss only requires the final token representation to be more similar to the positive view than to the negative views (Eq.~\eqref{eq:use}).

\subsection{Linear probes}

\expheading{Full linear probe results}\label{supp:probes}
In Sec.~\ref{sec:5_analysis}, we test whether the order of events is linearly decodable from the visual tokens of each LLM layer. We use the chiral pairs of CiA~\cite{cia}, i.e., pairs of actions that are reverses of each other in time, such as opening vs.\ closing a door. For each chiral pair and each LLM layer, we train a linear classifier~\cite{alain2016understanding} on the CiA training videos to distinguish the two actions, and evaluate it on the CiA test split. We report its accuracy averaged over the $16$ pairs from SSv2~\cite{something} and, separately, over the $28$ pairs from Charades~\cite{charades}. To obtain the input of the classifier, we first average the visual tokens of each frame into a single vector. The \emph{mean-pooled features probe} then averages these vectors over all frames, as in Sec.~\ref{sec:5_analysis}. The \emph{concatenated features probe} instead concatenates these vectors in their temporal order. We report both probes for \molmo and \qwenthreefivenine.

\begin{figure}[H]
\centering
\includegraphics[width=0.75\linewidth]{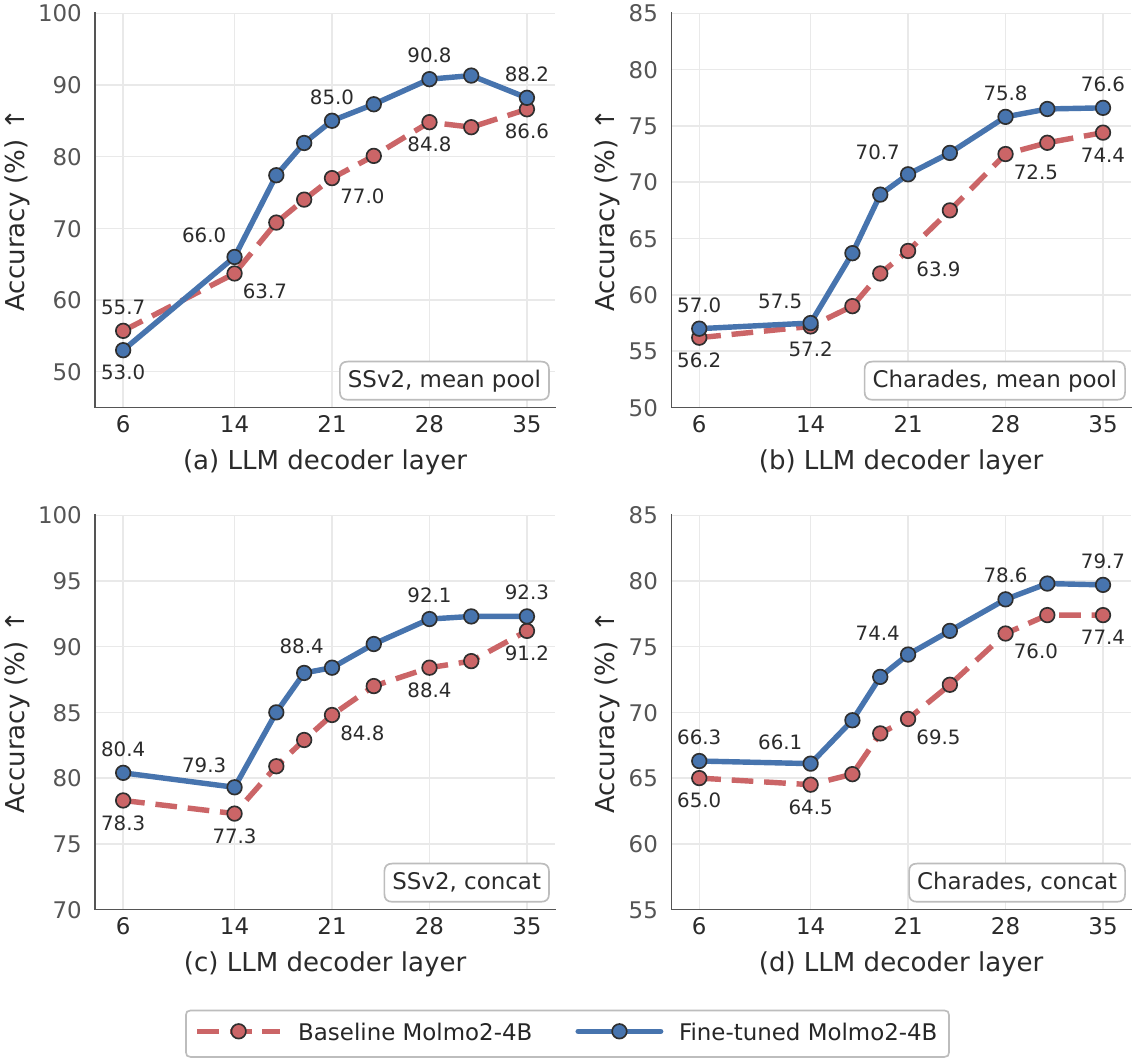}
\caption{\textbf{Linear probes on \molmo.} Accuracy of linear classifiers that distinguish the chiral actions of CiA~\cite{cia} on SSv2 (a, c) and Charades (b, d), using the mean-pooled features probe (a, b) and the concatenated features probe (c, d) at each LLM layer, before and after fine-tuning with our method.}
\label{fig:probe_molmo}
\end{figure}

\begin{figure}[H]
\centering
\includegraphics[width=0.75\linewidth]{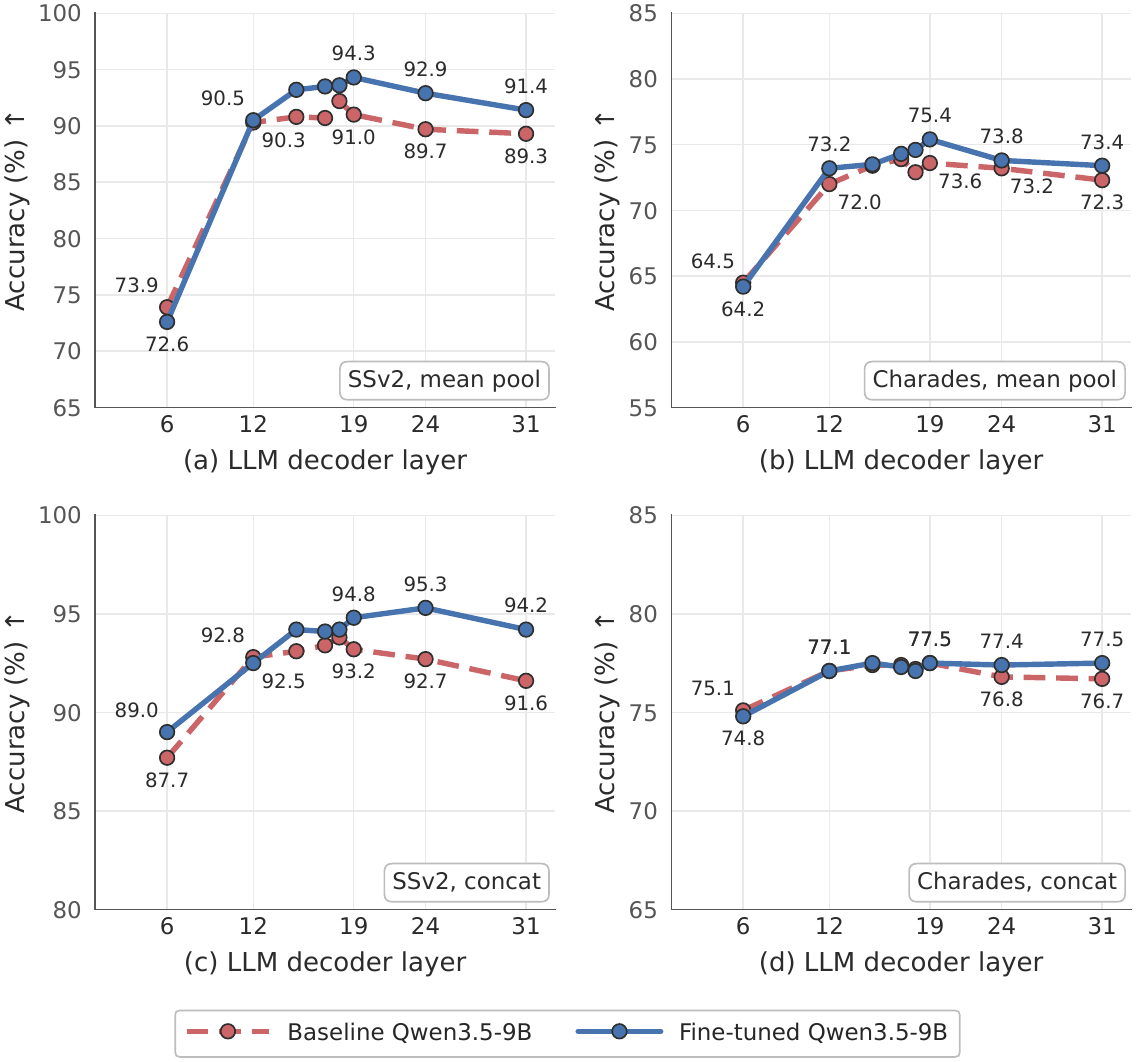}
\caption{\textbf{Linear probes on \qwenthreefivenine.} Accuracy of linear classifiers that distinguish the chiral actions of CiA~\cite{cia} on SSv2 (a, c) and Charades (b, d), using the mean-pooled features probe (a, b) and the concatenated features probe (c, d) at each LLM layer, before and after fine-tuning with our method.}
\label{fig:probe_qwen}
\end{figure}

For \molmo (Fig.~\ref{fig:probe_molmo}), our method improves both probes in the layers where we compute the alignment loss and in the layers after them. At layer 21, the mean-pooled features probe improves from $77.0$ to $85.0$ on SSv2 and from $63.9$ to $70.7$ on Charades, and the concatenated features probe from $84.8$ to $88.4$ on SSv2 and from $69.5$ to $74.4$ on Charades.

For \qwenthreefivenine (Fig.~\ref{fig:probe_qwen}), at layer 19, where we compute the alignment loss, the mean-pooled features probe improves from $91.0$ to $94.3$ on SSv2 and from $73.6$ to $75.4$ on Charades, and the concatenated features probe from $93.2$ to $94.8$ on SSv2, while it remains at $77.5$ on Charades. In the layers after $\mathcal{S}$, both probes improve on both datasets, e.g., at layer 24, the mean-pooled features probe from $89.7$ to $92.9$ on SSv2 and from $73.2$ to $73.8$ on Charades, and the concatenated features probe from $92.7$ to $95.3$ on SSv2 and from $76.8$ to $77.4$ on Charades.

\newpage
\section{Qualitative examples}
\label{sec:supp_qual}
We show qualitative examples of \molmo{} before and after fine-tuning with our method on the video description benchmark DREAM-1K (Sec.~\ref{supp:qual_dream}), the temporal reasoning benchmarks TempCompass (Sec.~\ref{supp:qual_tempcompass}), TOMATO (Sec.~\ref{supp:qual_tomato}), Video-Index (Sec.~\ref{supp:qual_videoindex}), TimeBlind (Sec.~\ref{supp:qual_timeblind}), and Vinoground (Sec.~\ref{supp:qual_vinoground}), and the temporal grounding benchmark S-EMBER (Sec.~\ref{supp:qual_sember}). We select examples on which \molmo{} + ReGAIN improves over \molmo{}, and show for each the ground truth, the answers of both models, and how each answer is scored, following the evaluation protocol of each benchmark. In all examples, the frames shown are sampled from the video for visualization.

\subsection{DREAM-1K}
\label{supp:qual_dream}
Figs.~\ref{fig:qual_dream_1}--\ref{fig:qual_dream_3} compare the descriptions generated by \molmo{} before and after fine-tuning with our method on three DREAM-1K videos (Sec.~\ref{supp:dream1k}). We show the decisions of the LLM judge of DREAM-1K, with the settings in Table~\ref{tab:dream_judge} and the prompts in Fig.~\ref{fig:dream_prompts}. For recall, we mark each reference event that the generated description entails. For precision, we list the events that the judge extracts from the generated description, colored by whether the reference description entails, does not mention, or contradicts them. 

\begin{table}[H]
\centering
\small
\setlength{\tabcolsep}{8pt}
\renewcommand{\arraystretch}{1.15}
\caption{\textbf{Evaluation on DREAM-1K.} Settings of the LLM judge, whose decisions are shown in Figs.~\ref{fig:qual_dream_1}--\ref{fig:qual_dream_3}. The prompts of the judge are in Fig.~\ref{fig:dream_prompts}.}
\begin{tabular}{@{}l p{0.70\linewidth}@{}}
\toprule
Setting & Value \\
\midrule
Judge & \texttt{gpt-4o-mini}~\cite{gpt4omini} in place of the original \texttt{gpt-3.5-turbo-0125}, with the official script of DREAM-1K~\cite{dream1k} \\
Event extraction & Prompt~1 extracts at most 10 events from each generated description. The reference events are provided by DREAM-1K. If no event is extracted, the whole description is used as a single event. \\
Event classification & Prompt~2 compares each event with a description and labels it as entailment if the description states the event, neutral if the description does not mention it, and contradiction if a detail in the description conflicts with it. \\
\midrule
Recall ($R$) & fraction of the reference events that Prompt~2 classifies as entailment, with the generated description as \texttt{\{description\}} and the reference events as \texttt{\{events\}} \\
Precision ($P$) & fraction of the extracted events that Prompt~2 classifies as entailment, with the reference description as \texttt{\{description\}} and the extracted events as \texttt{\{events\}} \\
Averaging & $R$ and $P$ are averaged over the 200 videos of each of the five video sources, and then over the five sources \\
F1 & $2RP/(R+P)$ \\
\bottomrule
\end{tabular}
\label{tab:dream_judge}
\end{table}

\begin{figure}[H]
\begin{qualbox}{Prompts of the DREAM-1K judge}
\qualsec{Prompt 1: event extraction}
\begin{tcblisting}{listing only, colback=qualbase, colframe=qualbase, boxrule=0pt, arc=2pt, left=4pt, right=4pt, top=2pt, bottom=2pt,
  listing options={basicstyle=\ttfamily\scriptsize, breaklines=true, breakindent=0pt, columns=fullflexible, keepspaces=true}}
Bellow is a description of a video clip:
Video Description: {caption}

Extract at most 10 key events from the above video description paragraph. Requirements
:- An event must include an action, motion or movement (NOT STATIC INFORMATION). DON'T repeat same events.
- Every event is represented by a brief sentence within 10 words, with a subject, a predicate and optionally an object, avoid unnecessary appearance descriptions.
- Every event must be atomic, meaning that it cannot be further split into multiple events.
- Scene cuts and camera motions are NOT events.
- Substitute pronouns by the nouns they refer to.

Please generate the response in the form of a Python dictionary string with keys "events". The value of "events" is a List(str), of which each item is an event. DO NOT PROVIDE ANY OTHER OUTPUT TEXT OR EXPLANATION. Only provide the Python dictionary string. For example, your response should look like this: {"events": [event1, event2, ...]}
\end{tcblisting}
\qualsec{Prompt 2: event classification}
\begin{tcblisting}{listing only, colback=qualbase, colframe=qualbase, boxrule=0pt, arc=2pt, left=4pt, right=4pt, top=2pt, bottom=2pt,
  listing options={basicstyle=\ttfamily\scriptsize, breaklines=true, breakindent=0pt, columns=fullflexible, keepspaces=true}}
Given a video description and a list of events. For each event, classify the relationship between the video description and the event into three classes: entailment, neutral, contradiction.
- "entailment" means that the video description entails the event.
- "contradiction" means that some detail in the video description contradicts with the event.
- "neutral" means that the relationship is neither "entailment" or "contradiction".

Video Description:
{description}

Events: {events}
Output a JSON formed as:
{
  "events": [
    {"event": "copy an event here", "relationship": "put class name here",  "reason": "give your reason here"},
    ...
  ]
}

DO NOT PROVIDE ANY OTHER OUTPUT TEXT OR EXPLANATION. Only output the JSON. Output:
\end{tcblisting}
\end{qualbox}
\caption{\textbf{Prompts of the DREAM-1K judge.} Prompt~1 extracts the events of a generated description, inserted as \texttt{\{caption\}}. Prompt~2 classifies each event in \texttt{\{events\}}, inserted as a Python list, against \texttt{\{description\}}. Both prompts are reproduced verbatim from the official script~\cite{dream1k}.}
\label{fig:dream_prompts}
\end{figure}

\begin{figure}[H]
\begin{qualbox}{DREAM-1K, example 1}
\includegraphics[width=\linewidth]{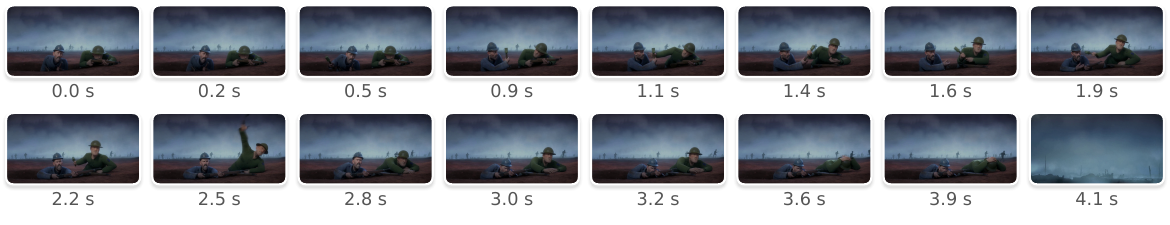}
\qualsec{Reference events (recall)}
\renewcommand{\arraystretch}{1.05}
\begin{tabular}{@{}r@{\hspace{5pt}}p{0.62\linewidth}cc@{}}
 & & \molmo{} & + ReGAIN (ours) \\
1. & Soldier in a bomb crater takes out a hand grenade. & & \\
2. & Soldier with blue helmet hands grenade to soldier in green uniform. & & \hit \\
3. & Soldier in green uniform tosses hand grenade ahead. & \hit & \hit \\
4. & Soldier with blue helmet lies down, takes aim with gun. & \hit & \hit \\
5. & Soldier in green uniform covers head, ducks down. & & \hit \\
6. & Many soldiers charge forward. & & \\
\cmidrule(l){3-4}
 & & 2/6 & \textbf{4/6} \\
\end{tabular}
\qualsec{Generated descriptions and their extracted events (precision)}
\begin{tcbraster}[raster columns=2, raster equal height=rows, raster valign=top, raster column skip=6pt]
\begin{qualpanel}{\molmo{}\par\qualscore{precision 3/10}}{qualbase}
In a dark, smoky, foggy, and cloudy war-torn setting, two soldiers lie prone in a trench, both wearing helmets and holding rifles. The soldier on the left, in a blue uniform, has a mustache and a goatee and looks toward the camera; the soldier on the right, in a green uniform, looks down at his rifle. The ground is a mix of brown and gray, and the sky is a dark gray with a lighter gray band in the middle. In the background, silhouettes of other soldiers move in various directions, some running and others walking, with a few holding rifles. The soldier on the left raises his rifle and fires, and the soldier on the right, who had been looking down, turns to look at him. The left soldier then raises his hand and points toward the right soldier, who looks back at him. The right soldier picks up a grenade and throws it, and the left soldier fires his rifle again. The right soldier then raises his hand and looks down at it, appearing to be in pain. The scene remains tense and chaotic, with the trench and the distant figures continuing to move through the foggy, smoky atmosphere.
\par\smallskip\textcolor{black!55}{\scriptsize Extracted events}
\begin{judgelist}
\item \bad{Soldier in blue uniform lies prone in a trench.}
\item \good{Soldier in green uniform holds his rifle down.}
\item \neu{Soldier in blue uniform raises his rifle and fires.}
\item \neu{Soldier in green uniform looks at soldier in blue uniform.}
\item \bad{Soldier in green uniform picks up a grenade.}
\item \good{Soldier in green uniform throws the grenade.}
\item \neu{Soldier in blue uniform fires his rifle again.}
\item \bad{Soldier in green uniform raises his hand.}
\item \neu{Soldier in green uniform looks down at his hand.}
\item \good{Soldiers move in the background through the fog.}
\end{judgelist}
\end{qualpanel}
\begin{qualpanel}{\molmo{} + ReGAIN (ours)\par\qualscore{precision 6/8}}{qualours}
In a dark, war-torn trench under a gray, cloudy sky, two soldiers lie prone in a muddy, brown pit. The soldier on the left wears a blue helmet and a blue jacket, his mustache visible as he grips a rifle with both hands. Beside him, the soldier on the right wears a green helmet and a green jacket, holding a rifle in his left hand and a grenade in his right. The trench is surrounded by a muddy, brown landscape, and soldiers in the background move in various directions, some running and others walking, their figures small against the somber scene. The soldier on the left passes the grenade to the soldier on the right, who then throws it behind him. The soldier on the left takes aim and fires his rifle, while the soldier on the right covers his head with his hands. The background remains filled with soldiers in motion, and the overall atmosphere is dark and foreboding.
\par\smallskip\textcolor{black!55}{\scriptsize Extracted events}
\begin{judgelist}
\item \good{Soldier on the left grips a rifle.}
\item \good{Soldier on the right holds a grenade.}
\item \good{Soldier on the left passes the grenade.}
\item \good{Soldier on the right throws the grenade.}
\item \good{Soldier on the left takes aim.}
\item \neu{Soldier on the left fires his rifle.}
\item \good{Soldier on the right covers his head.}
\item \neu{Background soldiers move in various directions.}
\end{judgelist}
\end{qualpanel}
\end{tcbraster}
\end{qualbox}
\caption{\textbf{Qualitative example on DREAM-1K.} The description of \molmo{} + ReGAIN entails 4 of the 6 reference events, i.e., the hand-off of the grenade, the throw, the aim, and the soldier covering his head, compared to 2 of 6 for \molmo{}, i.e., the throw and the aim. All marks and colors are decisions of the judge (Table~\ref{tab:dream_judge}). \hit: the generated description entails the reference event. Extracted events: the reference description entails (\good{green}), does not mention (gray), or contradicts (\bad{red}) them.}
\label{fig:qual_dream_1}
\end{figure}

\begin{figure}[H]
\begin{qualbox}{DREAM-1K, example 2}
\includegraphics[width=\linewidth]{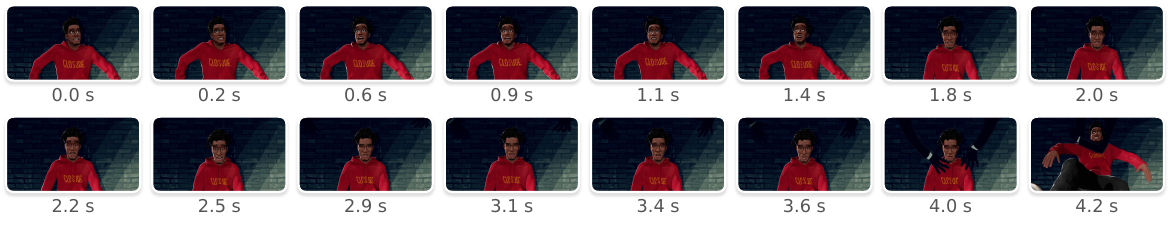}
\qualsec{Reference events (recall)}
\renewcommand{\arraystretch}{1.05}
\begin{tabular}{@{}r@{\hspace{5pt}}p{0.62\linewidth}cc@{}}
 & & \molmo{} & + ReGAIN (ours) \\
1. & The man leaned against the wall. & \hit & \hit \\
2. & The man observed his surroundings. &  &  \\
3. & The man took deep breaths. &  &  \\
4. & The man relaxed. &  &  \\
5. & The man looked down. &  & \hit \\
6. & A pair of hands grabbed the man. &  & \hit \\
7. & The hands choked the man. &  &  \\
8. & The hands pulled the man up. &  & \hit \\
\cmidrule(l){3-4}
 & & 1/8 & \textbf{4/8} \\
\end{tabular}
\qualsec{Generated descriptions and their extracted events (precision)}
\begin{tcbraster}[raster columns=2, raster equal height=rows, raster valign=top, raster column skip=6pt]
\begin{qualpanel}{\molmo{}\par\qualscore{precision 0/5}}{qualbase}
In a dark, computer-generated scene, a black man with short black hair, thick eyebrows, and a small goatee stands against a dark blue brick wall that is lit from the right, casting a shadow to the left. He wears a red hoodie with the word ``closure'' printed in yellow across the chest and black pants. His mouth is open, showing his teeth, and his eyes are wide with a shocked, surprised expression. As he looks upward, two hands in black sleeves with white cuffs reach down from above; the hands are positioned on either side of his head, and he appears to be about to be grabbed. The image is slightly blurry, heightening the sense of urgency and tension.
\par\smallskip\textcolor{black!55}{\scriptsize Extracted events}
\begin{judgelist}
\item \neu{Man stands against a dark blue brick wall}
\item \neu{Man shows a shocked expression}
\item \bad{Man looks upward}
\item \neu{Hands reach down from above}
\item \bad{Hands position on either side of Man's head}
\end{judgelist}
\end{qualpanel}
\begin{qualpanel}{\molmo{} + ReGAIN (ours)\par\qualscore{precision 3/10}}{qualours}
A computer-generated, 3D-rendered African-American man stands against a dark blue brick wall, his dreadlocks framing a face with a goatee and mustache. He wears a red hoodie with yellow lettering that reads ``closure,'' and his mouth is open as he looks upward, eyes wide with a shocked expression. He begins to speak, then lowers his gaze to the ground, still talking, while his arms remain at his sides. As he continues, two black-suited hands descend from above, one on each side, gripping his shoulders. He is then lifted off the ground and thrown backward, his body twisting as he is propelled upward. The motion carries him out of view, and the scene ends abruptly.
\par\smallskip\textcolor{black!55}{\scriptsize Extracted events}
\begin{judgelist}
\item \good{African-American man stands against a dark blue wall.}
\item \neu{African-American man opens his mouth.}
\item \neu{African-American man looks upward with a shocked expression.}
\item \good{African-American man lowers his gaze to the ground.}
\item \bad{African-American man continues to talk.}
\item \neu{Two black-suited hands descend from above.}
\item \bad{Two black-suited hands grip his shoulders.}
\item \good{African-American man is lifted off the ground.}
\item \neu{African-American man is thrown backward.}
\item \neu{African-American man's body twists as he is propelled upward.}
\end{judgelist}
\end{qualpanel}
\end{tcbraster}
\end{qualbox}
\caption{\textbf{Qualitative example on DREAM-1K.} The description of \molmo{} + ReGAIN entails 4 of the 8 reference events, i.e., the man leaning against the wall, looking down, being grabbed, and being pulled up, compared to 1 of 8 for \molmo{}, i.e., the man leaning against the wall. All marks and colors are decisions of the judge (Table~\ref{tab:dream_judge}). \hit: the generated description entails the reference event. Extracted events: the reference description entails (\good{green}), does not mention (gray), or contradicts (\bad{red}) them.}
\label{fig:qual_dream_2}
\end{figure}

\begin{figure}[H]
\begin{qualbox}{DREAM-1K, example 3}
\includegraphics[width=\linewidth]{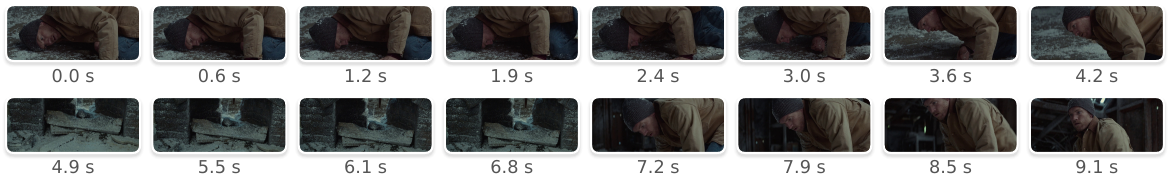}
\qualsec{Reference events (recall)}
\renewcommand{\arraystretch}{1.05}
\begin{tabular}{@{}r@{\hspace{5pt}}p{0.62\linewidth}cc@{}}
 & & \molmo{} & + ReGAIN (ours) \\
1. & The man lies on the ground. & \hit & \hit \\
2. & The man props himself up with one hand. &  & \hit \\
3. & The man turns his head. &  & \hit \\
4. & The man kneels on both legs. &  &  \\
5. & The man lifts his upper body. &  & \hit \\
6. & The man slowly stands up. & \hit & \hit \\
\cmidrule(l){3-4}
 & & 2/6 & \textbf{5/6} \\
\end{tabular}
\qualsec{Generated descriptions and their extracted events (precision)}
\begin{tcbraster}[raster columns=2, raster equal height=rows, raster valign=top, raster column skip=6pt]
\begin{qualpanel}{\molmo{}\par\qualscore{precision 2/9}}{qualbase}
In a snowy, wintry setting, a man lies on the ground with his head resting on the snow, wearing a black beanie, a brown jacket, and blue jeans. He is Caucasian, with a light beard and mustache, and his eyes are closed as he appears to be sleeping or resting. The ground is covered in snow, and the background is dark and indistinct, with a faint outline of a tree. The scene is dimly lit, with a palette of black, white, gray, brown, and blue. He then wakes up, sits up, and looks around, revealing a stone fireplace with a fire burning inside. The view shifts to him standing in a dark, industrial-looking area that resembles a warehouse or basement, with a wooden ceiling and walls, metal beams, and a metal door in the background. He is now wearing a black beanie, a brown jacket, and a brown shirt, and his face shows a mix of surprise and concern as he looks to his left. The image is somewhat blurry, and the color scheme includes black, white, gray, brown, and tan.
\par\smallskip\textcolor{black!55}{\scriptsize Extracted events}
\begin{judgelist}
\item \neu{The man lies on the snowy ground.}
\item \bad{The man closes his eyes.}
\item \bad{The man wakes up.}
\item \good{The man sits up.}
\item \neu{The man looks around.}
\item \bad{The fireplace reveals a fire burning inside.}
\item \neu{The man stands in a dark area.}
\item \neu{The man shows surprise and concern.}
\item \good{The man looks to his left.}
\end{judgelist}
\end{qualpanel}
\begin{qualpanel}{\molmo{} + ReGAIN (ours)\par\qualscore{precision 3/10}}{qualours}
A man lies on his side on a snowy, grayish-brown ground, his head resting on the ground and his body angled to the right. He wears a black beanie, a tan jacket, and blue jeans, with a red shirt visible beneath the jacket. Snowflakes fall around him, and the scene is dimly lit, with a dark gray sky overhead. His eyes are closed and his mouth slightly open, his posture suggesting he is asleep or unconscious. He is positioned on his left side, his left arm bent with his hand resting on the ground, while his right arm is tucked under his body. As he stirs, he lifts his head and looks around, then pushes himself up on his left arm, revealing a black watch on his left wrist. He looks toward the camera, then turns his head to the left, and the view shifts to a fireplace. The fireplace is constructed of dark gray bricks, with a small opening at the top that lets in a faint light. Inside, a few pieces of wood are stacked, and the floor around it is covered in a thick layer of snow. The scene is quiet and still, with the falling snow continuing. The man then stands up and walks away from the fireplace.
\par\smallskip\textcolor{black!55}{\scriptsize Extracted events}
\begin{judgelist}
\item \neu{The man lies on the snowy ground.}
\item \neu{Snowflakes fall around the man.}
\item \good{The man stirs and lifts his head.}
\item \neu{The man looks around.}
\item \good{The man pushes himself up on his left arm.}
\item \neu{The man reveals a black watch on his wrist.}
\item \neu{The man looks toward the camera.}
\item \bad{The view shifts to the fireplace.}
\item \good{The man stands up.}
\item \bad{The man walks away from the fireplace.}
\end{judgelist}
\end{qualpanel}
\end{tcbraster}
\end{qualbox}
\caption{\textbf{Qualitative example on DREAM-1K.} The description of \molmo{} + ReGAIN entails 5 of the 6 reference events, i.e., all except the man kneeling, compared to 2 of 6 for \molmo{}, i.e., the man lying on the ground and standing up. All marks and colors are decisions of the judge (Table~\ref{tab:dream_judge}). \hit: the generated description entails the reference event. Extracted events: the reference description entails (\good{green}), does not mention (gray), or contradicts (\bad{red}) them.}
\label{fig:qual_dream_3}
\end{figure}

\newpage

\subsection{TempCompass}
\label{supp:qual_tempcompass}
\begin{figure}[H]
\begin{qualbox}{TempCompass, example 1}
\centering\includegraphics[width=\linewidth, height=0.3\textheight, keepaspectratio]{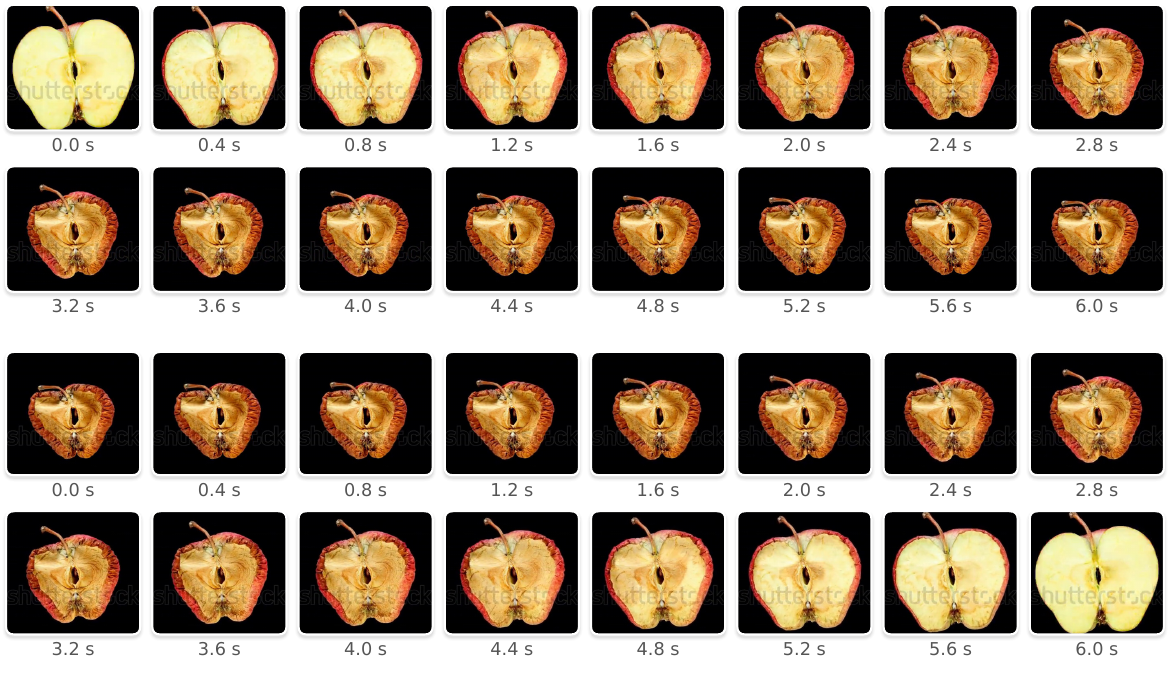}\par\raggedright
\par\smallskip
\textcolor{black!55}{\scriptsize Top: original video. Bottom: its time-reversed copy. Temporal aspect: attribute change.}
\qualsec{Multiple-choice question, asked on both videos}
What is happening to the apple?\par
\begin{tabular}{@{}l@{}}A. being cut \\ B. shrinking and drying out \\ C. growing bigger\end{tabular}
\qualsec{Answers}
\renewcommand{\arraystretch}{1.15}
\begin{tabular}{@{}p{0.17\linewidth}p{0.23\linewidth}p{0.25\linewidth}p{0.25\linewidth}@{}}
 & Ground truth & \cellcolor{qualbase}\molmo{} & \cellcolor{qualours}\molmo{} + ReGAIN (ours) \\
\midrule
Original video & B. shrinking and drying out & \cellcolor{qualbase}B. shrinking and drying out \hit & \cellcolor{qualours}B. shrinking and drying out \hit \\
Reversed video & C. growing bigger & \cellcolor{qualbase}B. shrinking and drying out \miss & \cellcolor{qualours}C. growing bigger \hit \\
\end{tabular}
\par\smallskip
\textcolor{black!60}{\scriptsize Over all 12 multiple-choice and caption-matching questions on these two videos, \molmo{} answers 7/12 correctly and \molmo{} + ReGAIN 12/12.}
\end{qualbox}
\caption{\textbf{Qualitative example on TempCompass.} Both models answer correctly on the original video. On its time-reversed copy, \molmo{} gives the same answer, ``shrinking and drying out'', whereas \molmo{} + ReGAIN answers ``growing bigger''. \hit: correct. \miss: wrong.}
\label{fig:qual_tempcompass_1}
\end{figure}

\begin{figure}[H]
\begin{qualbox}{TempCompass, example 2}
\centering\includegraphics[width=\linewidth, height=0.3\textheight, keepaspectratio]{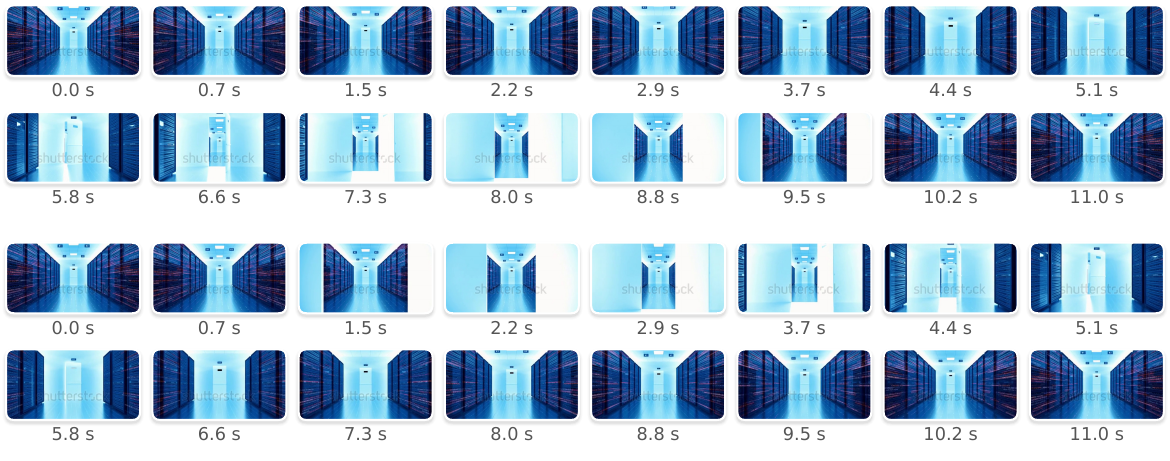}\par\raggedright
\par\smallskip
\textcolor{black!55}{\scriptsize Top: original video. Bottom: its time-reversed copy. Temporal aspect: attribute change.}
\qualsec{Multiple-choice question, asked on both videos}
What is happening to the door?\par
\begin{tabular}{@{}l@{}}A. remaining closed \\ B. closing \\ C. gradually opening\end{tabular}
\qualsec{Answers}
\renewcommand{\arraystretch}{1.15}
\begin{tabular}{@{}p{0.17\linewidth}p{0.23\linewidth}p{0.25\linewidth}p{0.25\linewidth}@{}}
 & Ground truth & \cellcolor{qualbase}\molmo{} & \cellcolor{qualours}\molmo{} + ReGAIN (ours) \\
\midrule
Original video & C. gradually opening & \cellcolor{qualbase}C. gradually opening \hit & \cellcolor{qualours}C. gradually opening \hit \\
Reversed video & B. closing & \cellcolor{qualbase}C. gradually opening \miss & \cellcolor{qualours}B. closing \hit \\
\end{tabular}
\par\smallskip
\textcolor{black!60}{\scriptsize Over all 12 multiple-choice and caption-matching questions on these two videos, \molmo{} answers 9/12 correctly and \molmo{} + ReGAIN 12/12.}
\end{qualbox}
\caption{\textbf{Qualitative example on TempCompass.} Both models answer correctly on the original video. On its time-reversed copy, \molmo{} gives the same answer, ``gradually opening'', whereas \molmo{} + ReGAIN answers ``closing''. \hit: correct. \miss: wrong.}
\label{fig:qual_tempcompass_2}
\end{figure}

\begin{figure}[H]
\begin{qualbox}{TempCompass, example 3}
\centering\includegraphics[width=\linewidth, height=0.3\textheight, keepaspectratio]{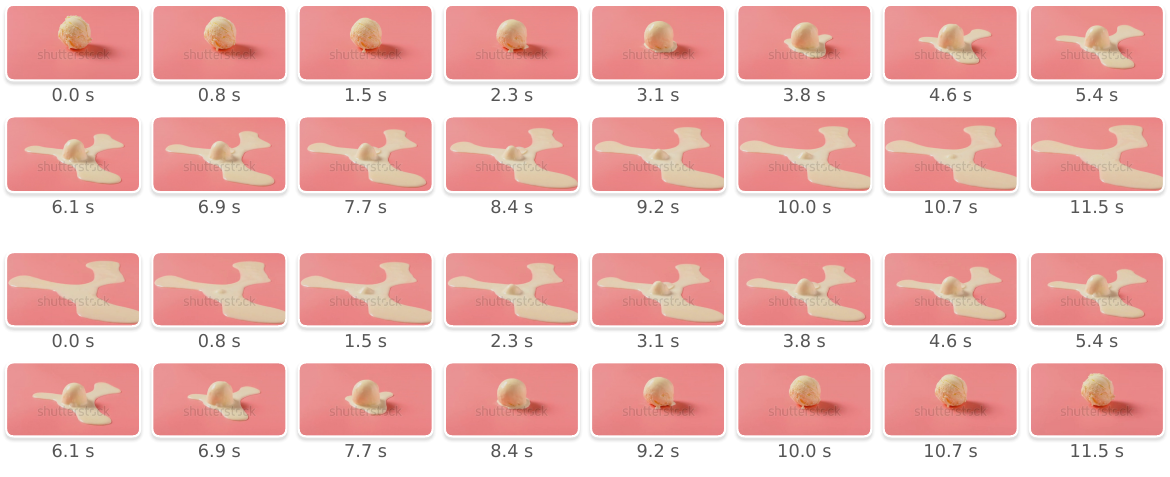}\par\raggedright
\par\smallskip
\textcolor{black!55}{\scriptsize Top: original video. Bottom: its time-reversed copy. Temporal aspect: attribute change.}
\qualsec{Multiple-choice question, asked on both videos}
What is happening to the ice cream?\par
\begin{tabular}{@{}l@{}}A. melting \\ B. freezing \\ C. evaporating \\ D. solidifying\end{tabular}
\qualsec{Answers}
\renewcommand{\arraystretch}{1.15}
\begin{tabular}{@{}p{0.17\linewidth}p{0.23\linewidth}p{0.25\linewidth}p{0.25\linewidth}@{}}
 & Ground truth & \cellcolor{qualbase}\molmo{} & \cellcolor{qualours}\molmo{} + ReGAIN (ours) \\
\midrule
Original video & A. melting & \cellcolor{qualbase}A. melting \hit & \cellcolor{qualours}A. melting \hit \\
Reversed video & D. solidifying & \cellcolor{qualbase}A. melting \miss & \cellcolor{qualours}D. solidifying \hit \\
\end{tabular}
\par\smallskip
\textcolor{black!60}{\scriptsize Over all 12 multiple-choice and caption-matching questions on these two videos, \molmo{} answers 10/12 correctly and \molmo{} + ReGAIN 12/12.}
\end{qualbox}
\caption{\textbf{Qualitative example on TempCompass.} Both models answer correctly on the original video. On its time-reversed copy, \molmo{} gives the same answer, ``melting'', whereas \molmo{} + ReGAIN answers ``solidifying''. \hit: correct. \miss: wrong.}
\label{fig:qual_tempcompass_3}
\end{figure}

For the temporal aspects of direction and attribute change, TempCompass pairs each video with its time-reversed copy, such that the same question has different correct answers on the two videos (Sec.~\ref{supp:tempcompass}). Figs.~\ref{fig:qual_tempcompass_1}--\ref{fig:qual_tempcompass_3} show three such pairs, each with a multiple-choice question about how an attribute changes over time. Each answer is matched to an option by rule, or otherwise by the LLM judge (Sec.~\ref{supp:tempcompass}).

\newpage

\subsection{TOMATO}
\label{supp:qual_tomato}
\begin{figure}[H]
\begin{qualbox}{TOMATO, example 1}
\centering\includegraphics[width=\linewidth, height=0.3\textheight, keepaspectratio]{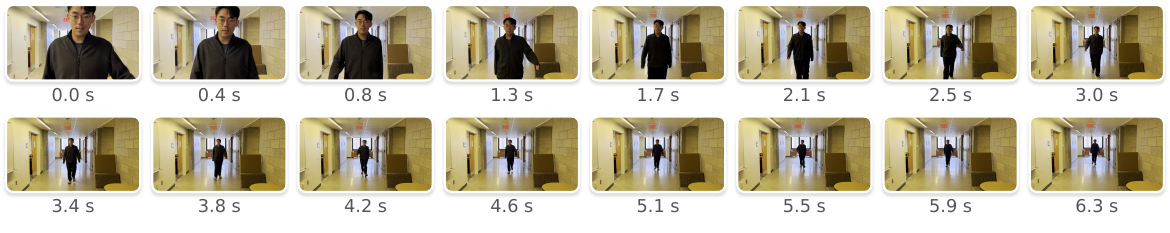}\par\raggedright
\par\smallskip
\textcolor{black!55}{\scriptsize Reasoning type: direction.}
\qualsec{Multiple-choice question}
Which direction did the person follow?\par
\begin{tabular}{@{}l@{}}A. Away from the camera. \\ B. No movement. \\ C. Towards the camera.\end{tabular}
\qualsec{Answers}
\renewcommand{\arraystretch}{1.15}
\begin{tabular}{@{}p{0.28\linewidth}p{0.32\linewidth}p{0.32\linewidth}@{}}
Ground truth & \cellcolor{qualbase}\molmo{} & \cellcolor{qualours}\molmo{} + ReGAIN (ours) \\
\midrule
A. Away from the camera. & \cellcolor{qualbase}C. Towards the camera. \miss & \cellcolor{qualours}A. Away from the camera. \hit \\
\end{tabular}
\end{qualbox}
\caption{\textbf{Qualitative example on TOMATO.} The person walks away from the camera. \molmo{} answers the opposite direction (C), whereas \molmo{} + ReGAIN answers correctly (A). \hit: correct. \miss: wrong.}
\label{fig:qual_tomato_1}
\end{figure}

\begin{figure}[H]
\begin{qualbox}{TOMATO, example 2}
\centering\includegraphics[width=\linewidth, height=0.3\textheight, keepaspectratio]{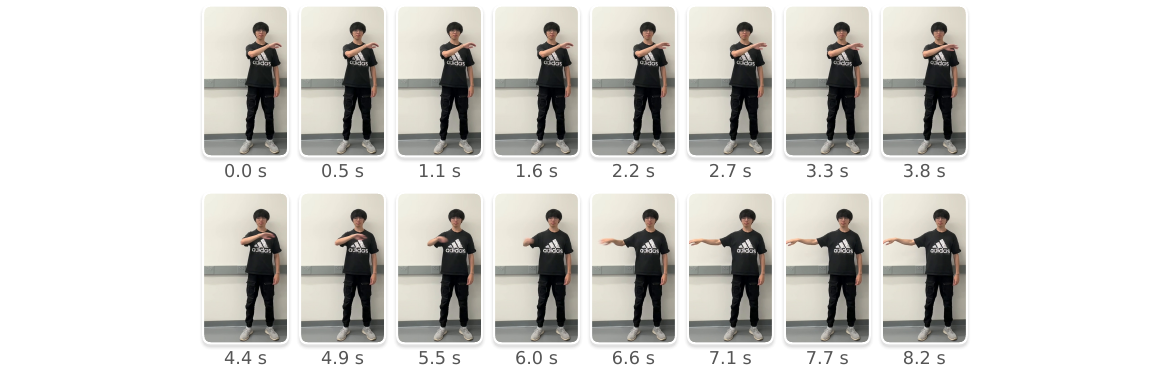}\par\raggedright
\par\smallskip
\textcolor{black!55}{\scriptsize Reasoning type: direction.}
\qualsec{Multiple-choice question}
What was the direction of the person's hand movement?\par
\begin{tabular}{@{}l@{}}A. First to the left then to the right. \\ B. Not moving at all \\ C. Left. \\ D. Right. \\ E. First to the right then to the left.\end{tabular}
\qualsec{Answers}
\renewcommand{\arraystretch}{1.15}
\begin{tabular}{@{}p{0.28\linewidth}p{0.32\linewidth}p{0.32\linewidth}@{}}
Ground truth & \cellcolor{qualbase}\molmo{} & \cellcolor{qualours}\molmo{} + ReGAIN (ours) \\
\midrule
C. Left. & \cellcolor{qualbase}E. First to the right then to the left. \miss & \cellcolor{qualours}C. Left. \hit \\
\end{tabular}
\end{qualbox}
\caption{\textbf{Qualitative example on TOMATO.} The person moves the hand to the left. \molmo{} answers that the hand first moves to the right and then to the left (E), whereas \molmo{} + ReGAIN answers correctly (C). \hit: correct. \miss: wrong.}
\label{fig:qual_tomato_2}
\end{figure}

\begin{figure}[H]
\begin{qualbox}{TOMATO, example 3}
\centering\includegraphics[width=\linewidth, height=0.3\textheight, keepaspectratio]{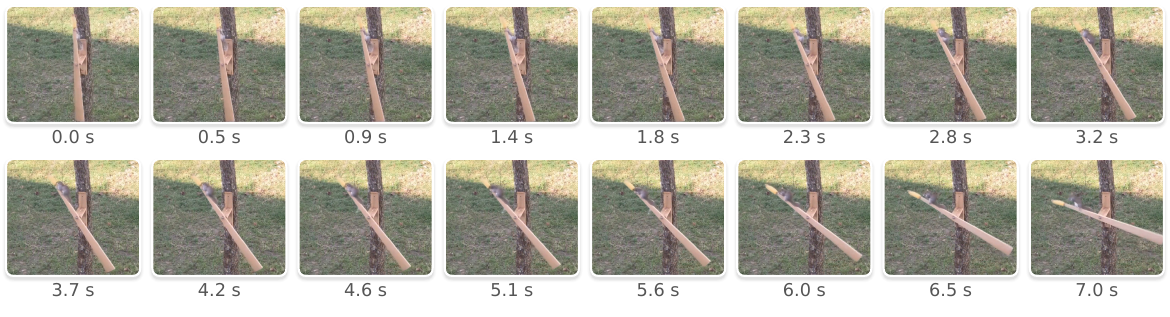}\par\raggedright
\par\smallskip
\textcolor{black!55}{\scriptsize Reasoning type: rotation.}
\qualsec{Multiple-choice question}
In what direction(s) is the pointer rotating?\par
\begin{tabular}{@{}l@{}}A. Counter-clockwise then clockwise. \\ B. No rotation. \\ C. Clockwise throughout. \\ D. Counter-clockwise throughout. \\ E. Clockwise then counter-clockwise.\end{tabular}
\qualsec{Answers}
\renewcommand{\arraystretch}{1.15}
\begin{tabular}{@{}p{0.28\linewidth}p{0.32\linewidth}p{0.32\linewidth}@{}}
Ground truth & \cellcolor{qualbase}\molmo{} & \cellcolor{qualours}\molmo{} + ReGAIN (ours) \\
\midrule
D. Counter-clockwise throughout. & \cellcolor{qualbase}C. Clockwise throughout. \miss & \cellcolor{qualours}D. Counter-clockwise throughout. \hit \\
\end{tabular}
\end{qualbox}
\caption{\textbf{Qualitative example on TOMATO.} The pointer rotates counter-clockwise. \molmo{} answers the opposite direction (C), whereas \molmo{} + ReGAIN answers correctly (D). \hit: correct. \miss: wrong.}
\label{fig:qual_tomato_3}
\end{figure}

TOMATO asks questions that require reasoning over several frames of a video, e.g., about the direction of a movement or of a rotation (Sec.~\ref{supp:tomato}). Figs.~\ref{fig:qual_tomato_1}--\ref{fig:qual_tomato_3} show three such questions. Each reply is parsed into an option with the official parser of TOMATO~\cite{tomato}. 

\newpage

\subsection{Video-Index}
\label{supp:qual_videoindex}
\begin{figure}[H]
\begin{qualbox}{Video-Index, example 1}
\centering\includegraphics[width=\linewidth, height=0.3\textheight, keepaspectratio]{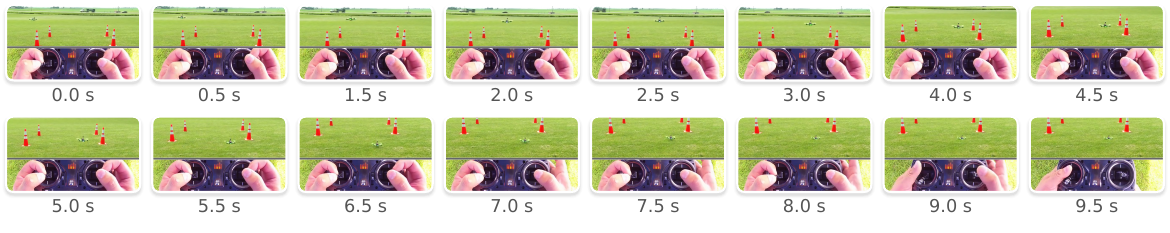}\par\raggedright
\par\smallskip
\textcolor{black!55}{\scriptsize Source benchmark: Vinoground. Video duration: 10 seconds.}
\qualsec{Multiple-choice question}
Which caption matches this video?\par
\begin{tabular}{@{}p{\linewidth}@{}}A. a small drone was on the ground before it is flying into the air under the owner's control \\ B. a small drone was flying into the air before it is on the ground under the owner's control\end{tabular}
\qualsec{Answers}
\renewcommand{\arraystretch}{1.15}
\begin{tabular}{@{}p{0.28\linewidth}p{0.32\linewidth}p{0.32\linewidth}@{}}
Ground truth & \cellcolor{qualbase}\molmo{} & \cellcolor{qualours}\molmo{} + ReGAIN (ours) \\
\midrule
B & \cellcolor{qualbase}A \miss & \cellcolor{qualours}B \hit \\
\end{tabular}
\end{qualbox}
\caption{\textbf{Qualitative example on Video-Index.} The drone flies and then lands. \molmo{} picks the caption with the two events in the reverse order (A), whereas \molmo{} + ReGAIN picks the correct caption (B). \hit: correct. \miss: wrong.}
\label{fig:qual_videoindex_1}
\end{figure}

\begin{figure}[H]
\begin{qualbox}{Video-Index, example 2}
\centering\includegraphics[width=\linewidth, height=0.3\textheight, keepaspectratio]{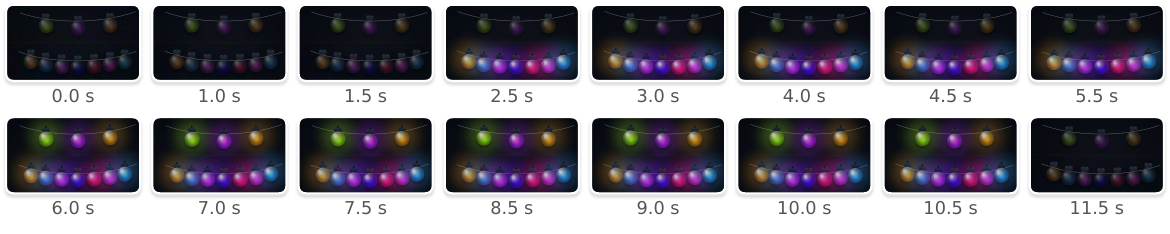}\par\raggedright
\par\smallskip
\textcolor{black!55}{\scriptsize Source benchmark: TimeBlind. Video duration: 12 seconds.}
\qualsec{Multiple-choice question}
Which ending pattern matches the video?\par
\begin{tabular}{@{}p{\linewidth}@{}}A. Both strips turn off at the same time. \\ B. The bottom strip stays on after the top strip turns off.\end{tabular}
\qualsec{Answers}
\renewcommand{\arraystretch}{1.15}
\begin{tabular}{@{}p{0.28\linewidth}p{0.32\linewidth}p{0.32\linewidth}@{}}
Ground truth & \cellcolor{qualbase}\molmo{} & \cellcolor{qualours}\molmo{} + ReGAIN (ours) \\
\midrule
A & \cellcolor{qualbase}B \miss & \cellcolor{qualours}A \hit \\
\end{tabular}
\end{qualbox}
\caption{\textbf{Qualitative example on Video-Index.} At the end of the video, both strips of lights turn off at the same time. \molmo{} answers that the bottom strip stays on longer (B), whereas \molmo{} + ReGAIN answers correctly (A). \hit: correct. \miss: wrong.}
\label{fig:qual_videoindex_2}
\end{figure}

\begin{figure}[H]
\begin{qualbox}{Video-Index, example 3}
\centering\includegraphics[width=\linewidth, height=0.3\textheight, keepaspectratio]{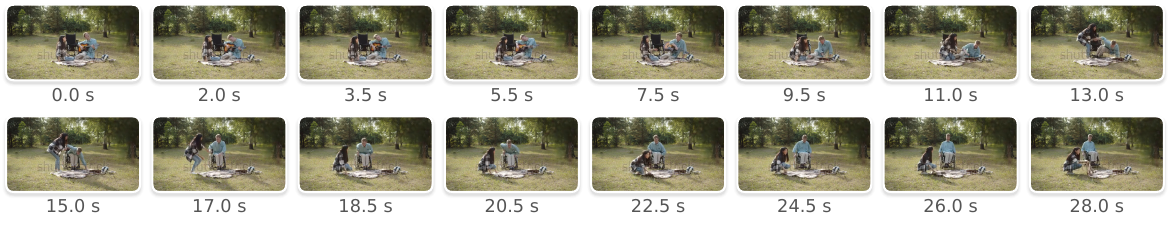}\par\raggedright
\par\smallskip
\textcolor{black!55}{\scriptsize Source benchmark: AoTBench. Video duration: 28 seconds.}
\qualsec{Multiple-choice question}
Which caption best describes this video?\par
\begin{tabular}{@{}p{\linewidth}@{}}A. The girl with black hair helped the boy in blue clothes out of the wheelchair, and the boy sat on the lawn playing guitar. \\ B. The boy put down his guitar, and the black-haired girl helped the boy in blue clothes up and sat in a wheelchair.\end{tabular}
\qualsec{Answers}
\renewcommand{\arraystretch}{1.15}
\begin{tabular}{@{}p{0.28\linewidth}p{0.32\linewidth}p{0.32\linewidth}@{}}
Ground truth & \cellcolor{qualbase}\molmo{} & \cellcolor{qualours}\molmo{} + ReGAIN (ours) \\
\midrule
B & \cellcolor{qualbase}A \miss & \cellcolor{qualours}B \hit \\
\end{tabular}
\end{qualbox}
\caption{\textbf{Qualitative example on Video-Index.} The boy puts down his guitar and is helped into the wheelchair. \molmo{} picks the caption with the events in the reverse order (A), whereas \molmo{} + ReGAIN picks the correct caption (B). \hit: correct. \miss: wrong.}
\label{fig:qual_videoindex_3}
\end{figure}

Video-Index selects multiple-choice questions from existing video benchmarks on which shortcut attacks fail, e.g., answering from the question and options without the video (Sec.~\ref{supp:videoindex}). Figs.~\ref{fig:qual_videoindex_1}--\ref{fig:qual_videoindex_3} show three such questions, taken from Vinoground~\cite{vinoground}, TimeBlind~\cite{timeblind}, and AoTBench~\cite{seeingaot}, which ask about the order of events or about how a video ends. Both models reply with a single option letter.

\newpage

\subsection{TimeBlind}
\label{supp:qual_timeblind}
\begin{figure}[H]
\begin{qualbox}{TimeBlind, example 1}
\centering\includegraphics[width=\linewidth, height=0.42\textheight, keepaspectratio]{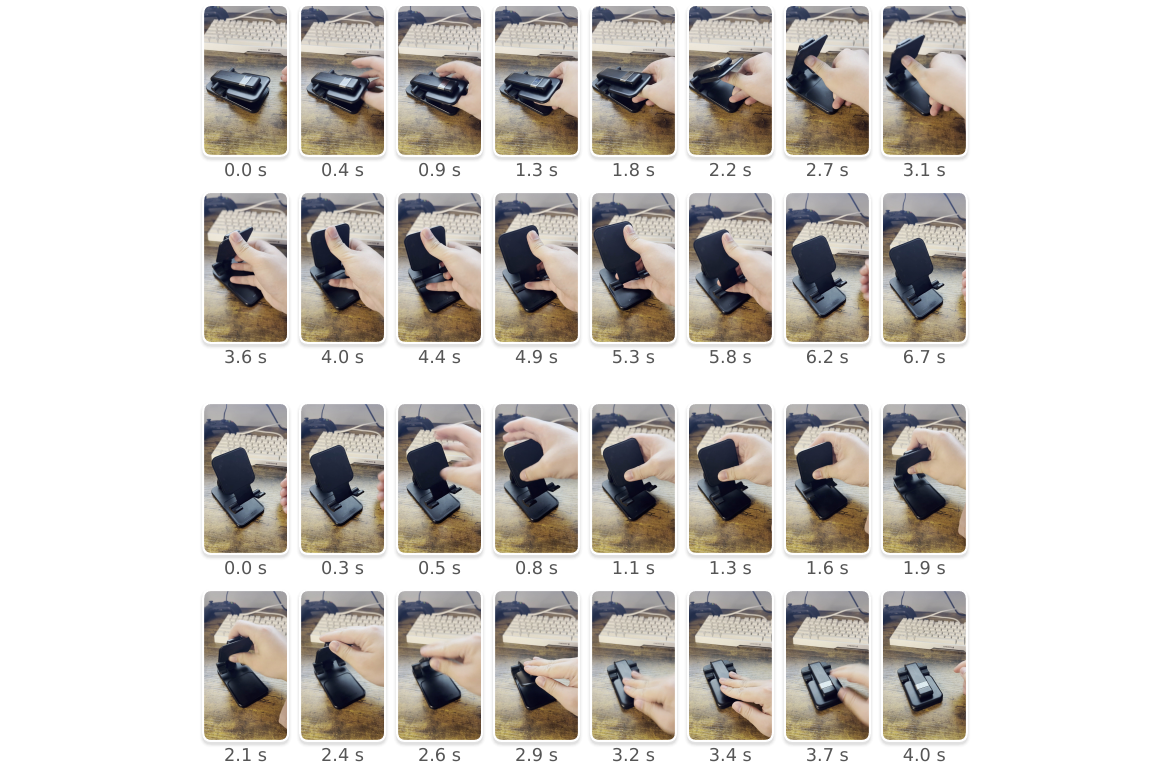}\par\raggedright
\par\smallskip
\textcolor{black!55}{\scriptsize Top: video 1. Bottom: video 2. Category: fine-grained actions.}
\qualsec{Questions, asked on both videos}
Q1. Is the phone stand unfolded from a folded position?\par
Q2. Is the phone stand folded from an unfolded position?
\qualsec{Answers}
\renewcommand{\arraystretch}{1.15}
\begin{tabular}{@{}p{0.10\linewidth}p{0.14\linewidth}p{0.18\linewidth}p{0.22\linewidth}p{0.24\linewidth}@{}}
Question & Video & Ground truth & \cellcolor{qualbase}\molmo{} & \cellcolor{qualours}\molmo{} + ReGAIN (ours) \\
\midrule
Q1 & Video 1 & Yes & \cellcolor{qualbase}Yes \hit & \cellcolor{qualours}Yes \hit \\
Q1 & Video 2 & No & \cellcolor{qualbase}Yes \miss & \cellcolor{qualours}No \hit \\
Q2 & Video 1 & No & \cellcolor{qualbase}Yes \miss & \cellcolor{qualours}No \hit \\
Q2 & Video 2 & Yes & \cellcolor{qualbase}Yes \hit & \cellcolor{qualours}Yes \hit \\
\midrule
\multicolumn{3}{@{}l}{Instance (I-Acc)} & \cellcolor{qualbase}2/4 \miss & \cellcolor{qualours}4/4 \hit \\
\end{tabular}
\end{qualbox}
\caption{\textbf{Qualitative example on TimeBlind.} In video 1, the phone stand is unfolded, and in video 2, it is folded. \molmo{} answers ``yes'' to both questions on both videos, whereas \molmo{} + ReGAIN answers all four trials correctly. \hit: correct. \miss: wrong.}
\label{fig:qual_timeblind_1}
\end{figure}

\begin{figure}[H]
\begin{qualbox}{TimeBlind, example 2}
\centering\includegraphics[width=\linewidth, height=0.32\textheight, keepaspectratio]{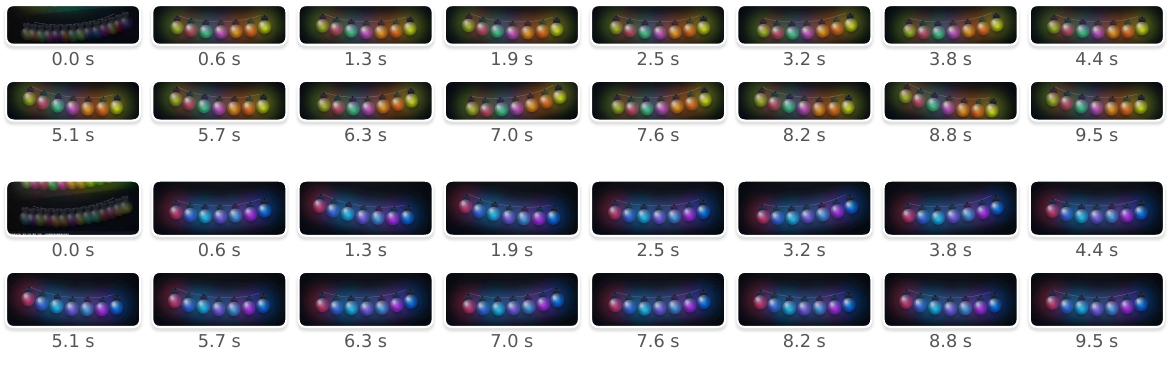}\par\raggedright
\par\smallskip
\textcolor{black!55}{\scriptsize Top: video 1. Bottom: video 2. Category: magnitude.}
\qualsec{Questions, asked on both videos}
Q1. Does the swaying motion gradually get wider over time?\par
Q2. Does the swaying motion gradually get smaller over time?
\qualsec{Answers}
\renewcommand{\arraystretch}{1.15}
\begin{tabular}{@{}p{0.10\linewidth}p{0.14\linewidth}p{0.18\linewidth}p{0.22\linewidth}p{0.24\linewidth}@{}}
Question & Video & Ground truth & \cellcolor{qualbase}\molmo{} & \cellcolor{qualours}\molmo{} + ReGAIN (ours) \\
\midrule
Q1 & Video 1 & Yes & \cellcolor{qualbase}Yes \hit & \cellcolor{qualours}Yes \hit \\
Q1 & Video 2 & No & \cellcolor{qualbase}Yes \miss & \cellcolor{qualours}No \hit \\
Q2 & Video 1 & No & \cellcolor{qualbase}Yes \miss & \cellcolor{qualours}No \hit \\
Q2 & Video 2 & Yes & \cellcolor{qualbase}Yes \hit & \cellcolor{qualours}Yes \hit \\
\midrule
\multicolumn{3}{@{}l}{Instance (I-Acc)} & \cellcolor{qualbase}2/4 \miss & \cellcolor{qualours}4/4 \hit \\
\end{tabular}
\end{qualbox}
\caption{\textbf{Qualitative example on TimeBlind.} In video 1, the swaying motion gets wider over time, and in video 2, it gets smaller. \molmo{} answers ``yes'' to both questions on both videos, whereas \molmo{} + ReGAIN answers all four trials correctly. \hit: correct. \miss: wrong.}
\label{fig:qual_timeblind_2}
\end{figure}

\begin{figure}[H]
\begin{qualbox}{TimeBlind, example 3}
\centering\includegraphics[width=\linewidth, height=0.32\textheight, keepaspectratio]{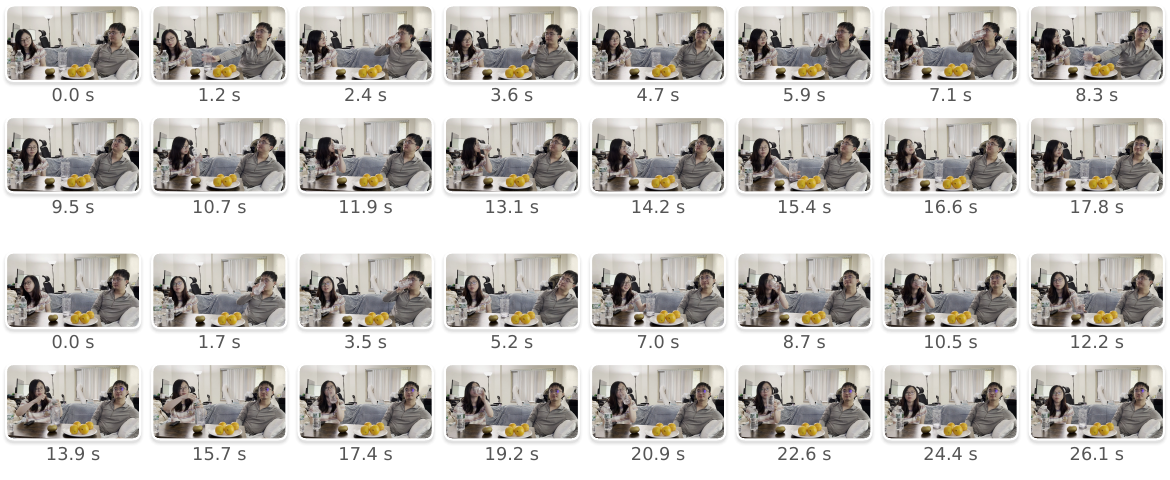}\par\raggedright
\par\smallskip
\textcolor{black!55}{\scriptsize Top: video 1. Bottom: video 2. Category: cross-event comparison.}
\qualsec{Questions, asked on both videos}
Q1. In the video, does the boy pick up the cup more often than the girl does?\par
Q2. Does the boy pick up the cup less often than the girl in the video?
\qualsec{Answers}
\renewcommand{\arraystretch}{1.15}
\begin{tabular}{@{}p{0.10\linewidth}p{0.14\linewidth}p{0.18\linewidth}p{0.22\linewidth}p{0.24\linewidth}@{}}
Question & Video & Ground truth & \cellcolor{qualbase}\molmo{} & \cellcolor{qualours}\molmo{} + ReGAIN (ours) \\
\midrule
Q1 & Video 1 & Yes & \cellcolor{qualbase}No \miss & \cellcolor{qualours}Yes \hit \\
Q1 & Video 2 & No & \cellcolor{qualbase}No \hit & \cellcolor{qualours}No \hit \\
Q2 & Video 1 & No & \cellcolor{qualbase}No \hit & \cellcolor{qualours}No \hit \\
Q2 & Video 2 & Yes & \cellcolor{qualbase}No \miss & \cellcolor{qualours}Yes \hit \\
\midrule
\multicolumn{3}{@{}l}{Instance (I-Acc)} & \cellcolor{qualbase}2/4 \miss & \cellcolor{qualours}4/4 \hit \\
\end{tabular}
\end{qualbox}
\caption{\textbf{Qualitative example on TimeBlind.} In video 1, the boy picks up the cup more often than the girl, and in video 2, less often. \molmo{} answers ``no'' to both questions on both videos, whereas \molmo{} + ReGAIN answers all four trials correctly. \hit: correct. \miss: wrong.}
\label{fig:qual_timeblind_3}
\end{figure}

Each instance of TimeBlind consists of two videos with nearly identical static content but a different temporal structure, and two complementary questions whose correct answers flip between the two videos (Sec.~\ref{supp:timeblind}). An instance counts as correct under I-Acc only if all four trials, i.e., each question on each video, are answered correctly. Figs.~\ref{fig:qual_timeblind_1}--\ref{fig:qual_timeblind_3} show three instances that \molmo{} + ReGAIN answers correctly, but \molmo{} does not. 

\newpage

\subsection{Vinoground}
\label{supp:qual_vinoground}
\begin{figure}[H]
\begin{qualbox}{Vinoground, example 1}
\centering\includegraphics[width=\linewidth, height=0.42\textheight, keepaspectratio]{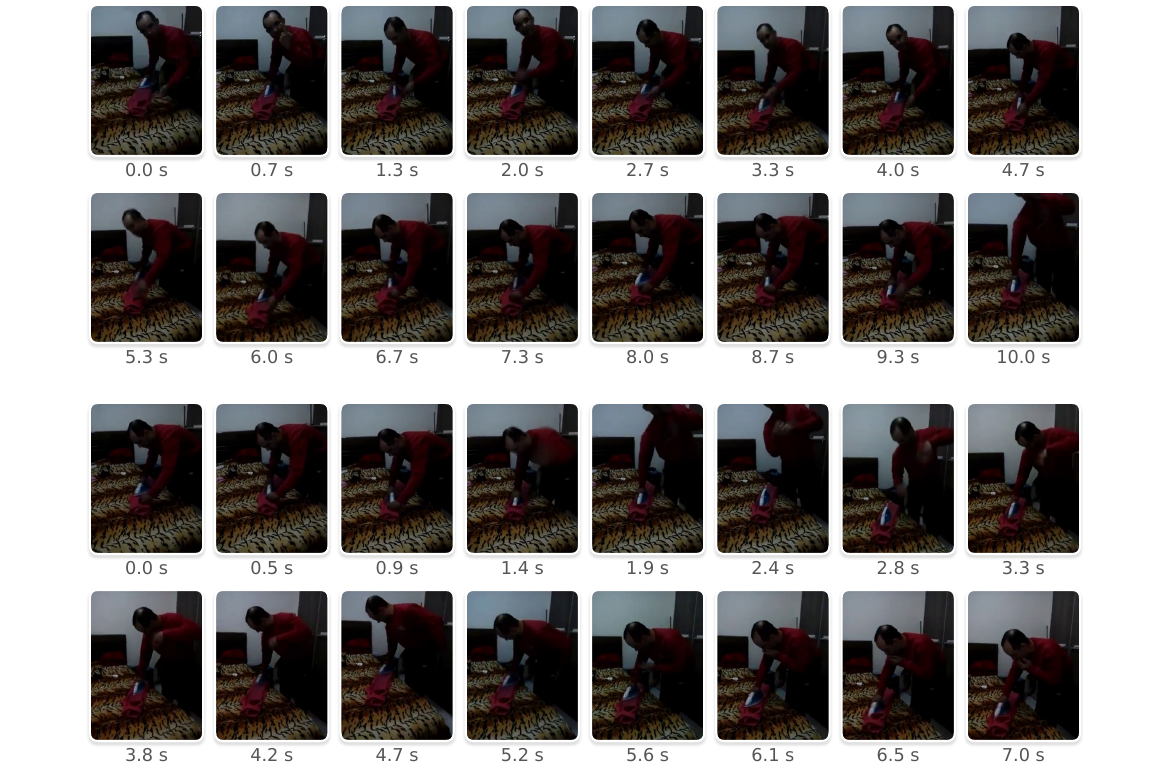}\par\raggedright
\par\smallskip
\textcolor{black!55}{\scriptsize Top: video 1. Bottom: video 2. Major category: action.}
\qualsec{Counterfactual captions}
Caption 1 (video 1): the man irons before the iron hurts his hand\par
Caption 2 (video 2): the iron hurts his hand before the man irons
\qualsec{Answers}
\textcolor{black!55}{\scriptsize Text score: one video, both captions. Video score: one caption, both videos concatenated with a 2-second black screen in between, video 2 first.}\par\smallskip
\renewcommand{\arraystretch}{1.15}
\begin{tabular}{@{}p{0.22\linewidth}p{0.18\linewidth}p{0.24\linewidth}p{0.28\linewidth}@{}}
Question & Ground truth & \cellcolor{qualbase}\molmo{} & \cellcolor{qualours}\molmo{} + ReGAIN (ours) \\
\midrule
Text, video 1 & Caption 1 & \cellcolor{qualbase}Caption 1 \hit & \cellcolor{qualours}Caption 1 \hit \\
Text, video 2 & Caption 2 & \cellcolor{qualbase}Caption 1 \miss & \cellcolor{qualours}Caption 2 \hit \\
Video, caption 1 & Video 1 & \cellcolor{qualbase}Video 2 \miss & \cellcolor{qualours}Video 1 \hit \\
Video, caption 2 & Video 2 & \cellcolor{qualbase}Video 2 \hit & \cellcolor{qualours}Video 2 \hit \\
\midrule
Pair (group score) & & \cellcolor{qualbase}2/4 \miss & \cellcolor{qualours}4/4 \hit \\
\end{tabular}
\end{qualbox}
\caption{\textbf{Qualitative example on Vinoground.} \molmo{} chooses caption 1 for both videos and video 2 for both captions, whereas \molmo{} + ReGAIN answers all four questions correctly. \hit: correct. \miss: wrong.}
\label{fig:qual_vinoground_1}
\end{figure}

\begin{figure}[H]
\begin{qualbox}{Vinoground, example 2}
\centering\includegraphics[width=\linewidth, height=0.32\textheight, keepaspectratio]{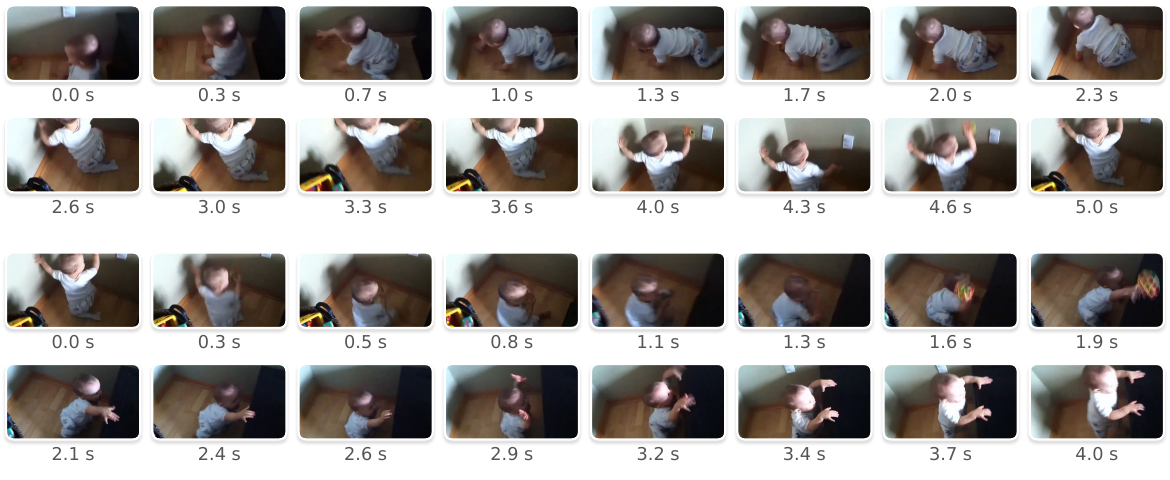}\par\raggedright
\par\smallskip
\textcolor{black!55}{\scriptsize Top: video 1. Bottom: video 2. Major category: object.}
\qualsec{Counterfactual captions}
Caption 1 (video 1): the toddler was empty-handed before he had the ball in his hand\par
Caption 2 (video 2): the toddler had the ball in his hand before he was empty-handed
\qualsec{Answers}
\textcolor{black!55}{\scriptsize Text score: one video, both captions. Video score: one caption, both videos concatenated with a 2-second black screen in between, video 1 first.}\par\smallskip
\renewcommand{\arraystretch}{1.15}
\begin{tabular}{@{}p{0.22\linewidth}p{0.18\linewidth}p{0.24\linewidth}p{0.28\linewidth}@{}}
Question & Ground truth & \cellcolor{qualbase}\molmo{} & \cellcolor{qualours}\molmo{} + ReGAIN (ours) \\
\midrule
Text, video 1 & Caption 1 & \cellcolor{qualbase}Caption 1 \hit & \cellcolor{qualours}Caption 1 \hit \\
Text, video 2 & Caption 2 & \cellcolor{qualbase}Caption 1 \miss & \cellcolor{qualours}Caption 2 \hit \\
Video, caption 1 & Video 1 & \cellcolor{qualbase}Video 1 \hit & \cellcolor{qualours}Video 1 \hit \\
Video, caption 2 & Video 2 & \cellcolor{qualbase}Video 1 \miss & \cellcolor{qualours}Video 2 \hit \\
\midrule
Pair (group score) & & \cellcolor{qualbase}2/4 \miss & \cellcolor{qualours}4/4 \hit \\
\end{tabular}
\end{qualbox}
\caption{\textbf{Qualitative example on Vinoground.} \molmo{} chooses caption 1 for both videos and video 1 for both captions, whereas \molmo{} + ReGAIN answers all four questions correctly. \hit: correct. \miss: wrong.}
\label{fig:qual_vinoground_2}
\end{figure}

\begin{figure}[H]
\begin{qualbox}{Vinoground, example 3}
\centering\includegraphics[width=\linewidth, height=0.32\textheight, keepaspectratio]{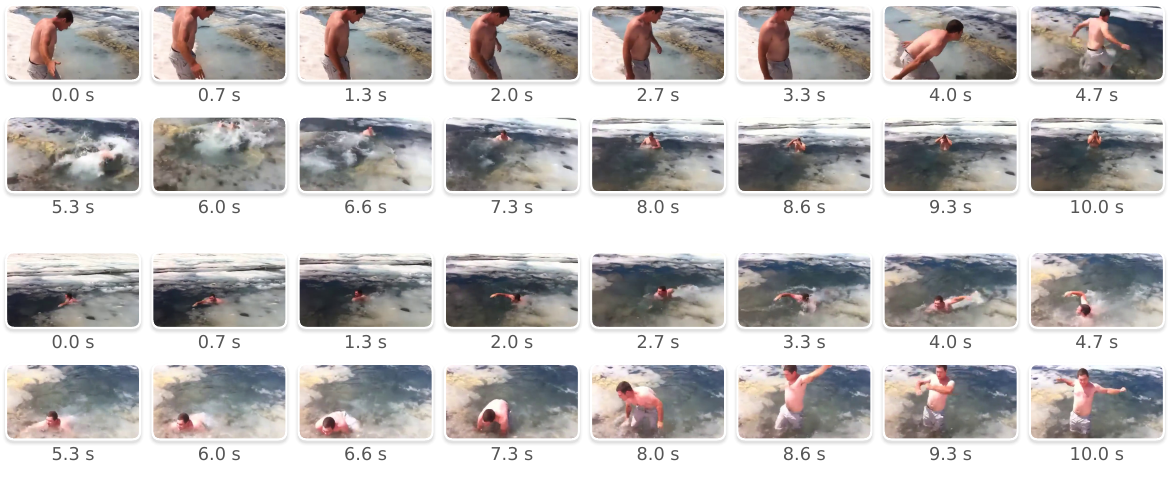}\par\raggedright
\par\smallskip
\textcolor{black!55}{\scriptsize Top: video 1. Bottom: video 2. Major category: action. Minor category: cyclical.}
\qualsec{Counterfactual captions}
Caption 1 (video 1): a man was standing on top of an ice sheet before he is swimming in the ice cold water\par
Caption 2 (video 2): a man was swimming in the ice cold water before he is standing on top of an ice sheet
\qualsec{Answers}
\textcolor{black!55}{\scriptsize Text score: one video, both captions. Video score: one caption, both videos concatenated with a 2-second black screen in between, video 1 first.}\par\smallskip
\renewcommand{\arraystretch}{1.15}
\begin{tabular}{@{}p{0.22\linewidth}p{0.18\linewidth}p{0.24\linewidth}p{0.28\linewidth}@{}}
Question & Ground truth & \cellcolor{qualbase}\molmo{} & \cellcolor{qualours}\molmo{} + ReGAIN (ours) \\
\midrule
Text, video 1 & Caption 1 & \cellcolor{qualbase}Caption 1 \hit & \cellcolor{qualours}Caption 1 \hit \\
Text, video 2 & Caption 2 & \cellcolor{qualbase}Caption 1 \miss & \cellcolor{qualours}Caption 2 \hit \\
Video, caption 1 & Video 1 & \cellcolor{qualbase}Video 1 \hit & \cellcolor{qualours}Video 1 \hit \\
Video, caption 2 & Video 2 & \cellcolor{qualbase}Video 1 \miss & \cellcolor{qualours}Video 2 \hit \\
\midrule
Pair (group score) & & \cellcolor{qualbase}2/4 \miss & \cellcolor{qualours}4/4 \hit \\
\end{tabular}
\end{qualbox}
\caption{\textbf{Qualitative example on Vinoground.} \molmo{} chooses caption 1 for both videos and video 1 for both captions, whereas \molmo{} + ReGAIN answers all four questions correctly. \hit: correct. \miss: wrong.}
\label{fig:qual_vinoground_3}
\end{figure}

Each pair of Vinoground consists of two short videos and two captions that contain the same events in the opposite order, such that each caption describes one of the two videos (Sec.~\ref{supp:vinoground}). For the text score, the model chooses the caption of each video, and for the video score, the part of the concatenated video, i.e., before or after the black screen, that matches each caption. A pair counts as correct under the group score only if all four answers are correct. Figs.~\ref{fig:qual_vinoground_1}--\ref{fig:qual_vinoground_3} show three pairs that \molmo{} + ReGAIN answers correctly, but \molmo{} does not. 

\newpage

\subsection{S-EMBER}
\label{supp:qual_sember}
\begin{figure}[H]
\begin{qualbox}{S-EMBER, example 1}
\centering\includegraphics[width=\linewidth, height=0.32\textheight, keepaspectratio]{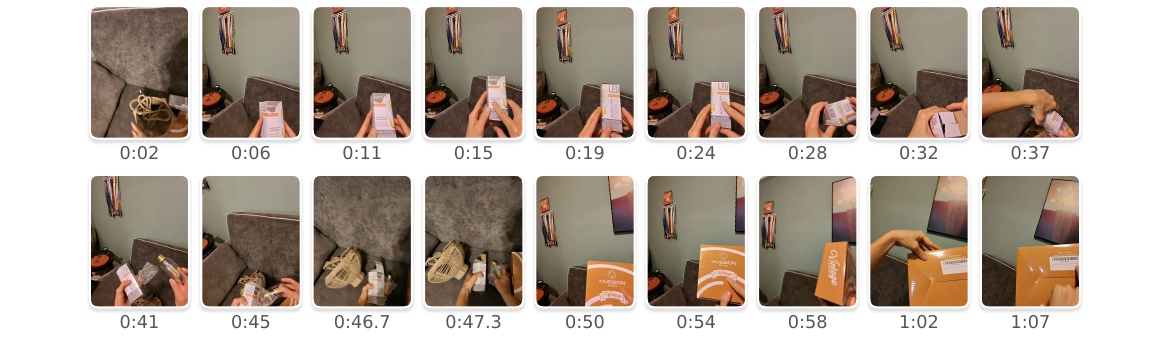}\par\raggedright
\par\smallskip
\textcolor{black!55}{\scriptsize Egocentric video of 8:25. The question is asked at 1:09, such that the models see only the first 1:09. Question type: location trace.}
\qualsec{Question}
Where did I put the light bulb before picking up the orange box?\par
\textcolor{black!60}{Reference answer:} You put the light bulb on the sofa, along with the bulb box next to the basket-like object.
\qualsec{Predicted time windows, within the part of the video seen by the models}
\centering\semtimeline{69}{46}{48}{0}{4}{46}{48}{0.00}{1.00}\par\raggedright
\qualsec{Answers}
\renewcommand{\arraystretch}{1.15}
\begin{tabular}{@{}>{\raggedright\arraybackslash}p{0.24\linewidth}>{\raggedright\arraybackslash}p{0.38\linewidth}p{0.15\linewidth}p{0.13\linewidth}@{}}
 & Free-form answer & Answer judged & R1@0.5 \\
\midrule
\cellcolor{qualbase}\molmo{} & \cellcolor{qualbase}I put the light bulb in a wicker basket on the couch. & \cellcolor{qualbase}wrong \miss & \cellcolor{qualbase}IoU 0.00 \miss \\
\cellcolor{qualours}\molmo{} + ReGAIN (ours) & \cellcolor{qualours}I put the light bulb on the couch next to the box. & \cellcolor{qualours}correct \hit & \cellcolor{qualours}IoU 1.00 \hit \\
\end{tabular}
\end{qualbox}
\caption{\textbf{Qualitative example on S-EMBER.} \molmo{} predicts a window at the start of the video and places the light bulb in a wicker basket, whereas \molmo{} + ReGAIN predicts the ground-truth window and a correct answer. \hit: correct. \miss: wrong.}
\label{fig:qual_sember_1}
\end{figure}

\begin{figure}[H]
\begin{qualbox}{S-EMBER, example 2}
\centering\includegraphics[width=\linewidth, height=0.32\textheight, keepaspectratio]{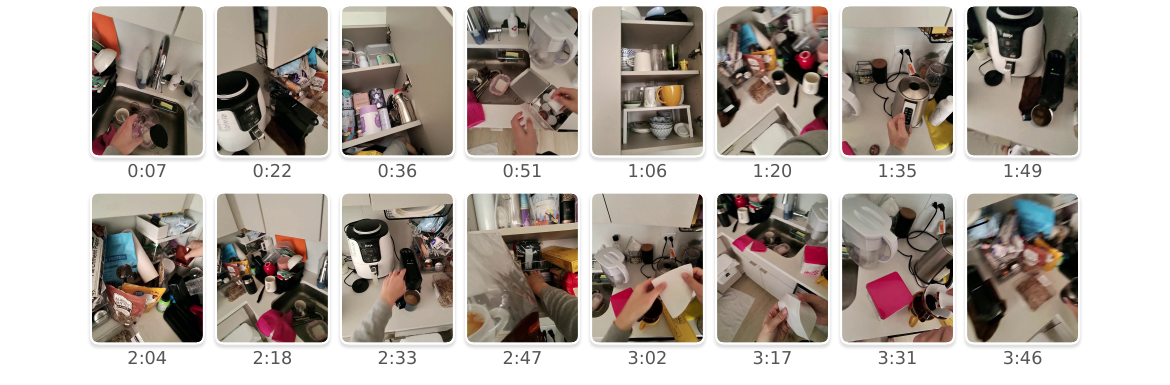}\par\raggedright
\par\smallskip
\textcolor{black!55}{\scriptsize Egocentric video of 6:11. The question is asked at 3:53, such that the models see only the first 3:53. Question type: time duration.}
\qualsec{Question}
How much time passed from when I first pressed the Nespresso button to when I removed the mug from under the spout?\par
\textcolor{black!60}{Reference answer:} About 1 minute and 54 seconds.
\qualsec{Predicted time windows, within the part of the video seen by the models}
\centering\semtimeline{233}{102}{218}{100}{110}{108}{222}{0.07}{0.92}\par\raggedright
\qualsec{Answers}
\renewcommand{\arraystretch}{1.15}
\begin{tabular}{@{}>{\raggedright\arraybackslash}p{0.24\linewidth}>{\raggedright\arraybackslash}p{0.38\linewidth}p{0.15\linewidth}p{0.13\linewidth}@{}}
 & Free-form answer & Answer judged & R1@0.5 \\
\midrule
\cellcolor{qualbase}\molmo{} & \cellcolor{qualbase}1 minute and 10 seconds & \cellcolor{qualbase}wrong \miss & \cellcolor{qualbase}IoU 0.07 \miss \\
\cellcolor{qualours}\molmo{} + ReGAIN (ours) & \cellcolor{qualours}117 seconds & \cellcolor{qualours}correct \hit & \cellcolor{qualours}IoU 0.92 \hit \\
\end{tabular}
\end{qualbox}
\caption{\textbf{Qualitative example on S-EMBER.} Both models start their window near the first press of the button. The window of \molmo{} ends after 10 seconds, and its answer of 1 minute and 10 seconds is wrong, whereas the window of \molmo{} + ReGAIN extends to the removal of the mug, with an IoU of 0.92, and its answer of 117 seconds is judged correct. \hit: correct. \miss: wrong.}
\label{fig:qual_sember_2}
\end{figure}

\begin{figure}[H]
\begin{qualbox}{S-EMBER, example 3}
\centering\includegraphics[width=\linewidth, height=0.32\textheight, keepaspectratio]{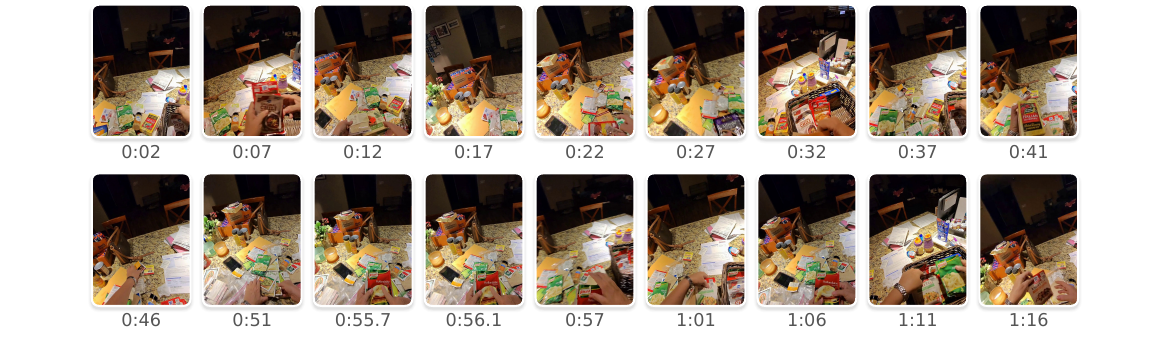}\par\raggedright
\par\smallskip
\textcolor{black!55}{\scriptsize Egocentric video of 8:38. The question is asked at 1:18, such that the models see only the first 1:18. Question type: visual detail recall.}
\qualsec{Question}
What did it say on the red packet I pointed at earlier?\par
\textcolor{black!60}{Reference answer:} Knorr Hollandaise sauce mix.
\qualsec{Predicted time windows, within the part of the video seen by the models}
\centering\semtimeline{78}{54}{59}{13}{16}{54}{57}{0.00}{0.60}\par\raggedright
\qualsec{Answers}
\renewcommand{\arraystretch}{1.15}
\begin{tabular}{@{}>{\raggedright\arraybackslash}p{0.24\linewidth}>{\raggedright\arraybackslash}p{0.38\linewidth}p{0.15\linewidth}p{0.13\linewidth}@{}}
 & Free-form answer & Answer judged & R1@0.5 \\
\midrule
\cellcolor{qualbase}\molmo{} & \cellcolor{qualbase}The red packet says ``Turkey Gravy'' on it. This can be seen when the person picks up the red packet from the basket and holds it up to the camera. & \cellcolor{qualbase}wrong \miss & \cellcolor{qualbase}IoU 0.00 \miss \\
\cellcolor{qualours}\molmo{} + ReGAIN (ours) & \cellcolor{qualours}Hollandaise & \cellcolor{qualours}correct \hit & \cellcolor{qualours}IoU 0.60 \hit \\
\end{tabular}
\end{qualbox}
\caption{\textbf{Qualitative example on S-EMBER.} \molmo{} predicts a window at 13--16 seconds, when a packet is held up to the camera, and reads ``Turkey Gravy'', whereas \molmo{} + ReGAIN predicts a window at the moment of pointing, with an IoU of 0.60, and reads ``Hollandaise''. \hit: correct. \miss: wrong.}
\label{fig:qual_sember_3}
\end{figure}

Each question of S-EMBER is asked at a given time of a long egocentric video, and the model sees the video only up to that time (Sec.~\ref{supp:sember_bench}). The model outputs a free-form answer and a time window that supports it. R1@0.5 counts a question as correct if the predicted window has an IoU of at least 0.5 with the ground-truth window, regardless of the answer. Separately, an LLM judges the answer against the reference answer. Figs.~\ref{fig:qual_sember_1}--\ref{fig:qual_sember_3} show three questions, with the predicted windows drawn on the part of the video seen by the models. The frames shown are evenly spaced over this part only, i.e., up to the time of the question, and are not the exact frames given to the models. When the even spacing misses the ground-truth window, we add two frames from inside it (Figs.~\ref{fig:qual_sember_1} and~\ref{fig:qual_sember_3}).

\newpage
\section{Q\&A}
\label{sec:supp_qa}

\noindent\textbf{Why do we set $\lambda_\text{align}=3.0$?} With $\lambda_\text{align}=1.0$, the CKA of the layers $S$ increases by only $+0.03$ on held-out videos instead of $+0.19$ (with $\lambda_\text{align}=3.0$), and the gains of \molmo{} decrease from \gainup{6.8} to \gainup{5.3} on TimeBlind I-Acc and from \gainup{6.4} to \gainup{4.2} on Vinoground Group (Sec.~\ref{supp:align_weight}).

\noindent\textbf{Why is the target bounded?} Matching the vision encoder exactly ($\kappa_\ell=1$) drops \molmo{} below the baseline model, \gaindn{2.7} on TimeBlind I-Acc and \gaindn{3.2} on Vinoground Group (Sec.~\ref{supp:align_target}).

\noindent\textbf{Why is the margin $\delta$ different for Molmo2 and Qwen3.5?} We choose $\delta$ based on how far the minimum CKA lies below that of the other LLM layers (Sec.~\ref{sec:implementation}). On \molmo{}, $\delta=0.20$ yields the largest average gain over both benchmarks among the margins tested, whereas on \qwenthreefivenine{}, $\delta=0.05$ yields the largest gains and $\delta=0.20$ drops performance below the baseline model (Sec.~\ref{supp:align_target}).

\noindent\textbf{Why align the layers around the CKA minimum?} Aligning them yields larger gains than aligning the early, late, or all layers (Table~\ref{tab:abl_layers}), and a window of $\pm1$ layers yields larger gains than a single layer or wider windows (Sec.~\ref{supp:align_layers}).

\noindent\textbf{Why is LoRA added to all LLM layers, although the alignment loss is computed only on $S$?} Adding LoRA only to $S$ yields the smallest gains, \gainup{2.0} on TimeBlind I-Acc and \gainup{2.6} on Vinoground Group (Sec.~\ref{supp:lora}).

\noindent\textbf{Why drop one frame for the positive view?} Dropping 3 or 5 frames yields smaller gains, e.g., \gainup{2.6} and \gainup{2.4} on Vinoground Group instead of \gainup{6.4} (Sec.~\ref{supp:positive}).

\noindent\textbf{Why only two negative views?} Four negative views yield smaller gains on \molmo{} and similar gains on \qwenthreefivenine{}, while increasing the training time by $1.46\times$ (Sec.~\ref{supp:negatives}).

\noindent\textbf{Are the gains robust across random seeds?} Across three seeds, our method improves TimeBlind I-Acc of \molmo{} by \gainup{6.7} and Vinoground Group by \gainup{5.3} on average, with standard deviations of $0.1$ and $0.9$ (Sec.~\ref{supp:seeds}).

\noindent\textbf{Which categories improve, and which do not?} The results per category of each benchmark are in Sec.~\ref{supp:categories}, including the drop on action count in TOMATO.

\noindent\textbf{How is \name{} different from prior work?} Table~\ref{tab:related} compares \name{} with prior methods that improve the temporal understanding of MLLMs or add a loss on their internal representations (Sec.~\ref{sec:related}).

\definecolor{sigLM}{HTML}{6B6A66}
\definecolor{sigRL}{HTML}{B5561D}
\definecolor{sigFeat}{HTML}{1F5F99}
\newcommand{\lm}[1]{\textcolor{sigLM}{#1}}
\newcommand{\rl}[1]{\textcolor{sigRL}{#1}}
\newcommand{\ft}[1]{\textcolor{sigFeat}{#1}}
\newcommand{\hd}[1]{\begin{tabular}[b]{@{}c@{}}#1\end{tabular}}

\begin{table}[H]
\centering
\footnotesize
\setlength{\tabcolsep}{4pt}
\renewcommand{\arraystretch}{1.15}
\caption{\textbf{Comparison with prior work.} Methods that improve the temporal understanding of MLLMs (top) or add a loss on their visual representations (middle). Training signal: \lm{language modeling (LM), i.e., next-token prediction on target responses}, \rl{reinforcement learning (RL) rewards on the response}, or \ft{losses on the representations inside the LLM}. No labels: trains without annotated answers or captions. Post-training: applied to an MLLM after instruction tuning. Temporal order: uses the order of frames as a training signal. LLM features: the loss is computed on the representations inside the LLM rather than on its response. Reference: model whose features are the target.}
\begin{tabular}{@{}l l l c c c c l@{}}
\toprule
Method & Data & Training signal & \hd{No\\labels} & \hd{Post-\\training} & \hd{Temporal\\order} & \hd{LLM\\features} & Reference \\
\midrule
Video-R1~\cite{videor1}           & image, video        & \lm{LM}, then \rl{RL reward}                  & \miss & \hit  & \hit  & \miss & -- \\
ArrowRL~\cite{seeingaot}          & video               & \rl{RL reward}                                & \miss & \hit  & \hit  & \miss & -- \\
Visual Jigsaw~\cite{visualjigsaw} & image, video, RGB-D & \rl{RL reward}                                & \hit  & \hit  & \hit  & \miss & -- \\
VT-Contrast~\cite{shapeoftime}    & video               & \lm{LM} + \ft{contrastive loss}               & \miss & \hit  & \hit  & \hit  & -- \\
\midrule
VIRAL~\cite{viral}                & image               & \lm{LM} + \ft{cosine alignment}               & \miss & \miss & \miss & \hit  & DINOv2 \\
ROSS~\cite{ross}                  & image               & \lm{LM} + \ft{denoising loss}                 & \miss & \miss & \miss & \hit  & VAE \\
\midrule
\rowcolor{oursrow}
\name{} (ours)                    & video               & \ft{CKA alignment} + \ft{contrastive order loss} & \hit & \hit & \hit  & \hit  & own encoder \\
\bottomrule
\end{tabular}
\label{tab:related}
\end{table}
\newpage
\section{Implementation Details}
\label{sec:supp_impl}




\begin{table}[H]
\centering
\small
\setlength{\tabcolsep}{11pt}
\renewcommand{\arraystretch}{1.1}
\caption{\textbf{Training settings.} Top: fine-tuning settings, shared by all models. Bottom: settings of the three objectives.}
\begin{tabular}{@{}l l@{}}
\toprule
\multicolumn{2}{c}{\cellcolor{hdrblue}Fine-tuning} \\
\midrule
\divrow{Model} \\
\midrule
Trained modules   & LLM, with LoRA~\cite{lora} \\
Frozen modules    & vision encoder, connector \\
LoRA              & rank 16, $\alpha{=}64$, dropout 0.05 \\
LoRA layers       & all linear projections of all LLM layers \\
\midrule
\divrow{Data} \\
\midrule
Training videos   & 51,984 (26,984 from CiA~\cite{cia}, 25,000 from LLaVA-Video~\cite{llavavideo}) \\
Held-out videos   & 1,000 \\
Frames per video  & 16 \\
Prompt            & ``Describe this video in one sentence.'' \\
\midrule
\divrow{Optimization} \\
\midrule
Epochs     & 2  \\
Batch size        & 512 (effective) \\
Optimizer         & AdamW~\cite{adamw}, $\beta_1{=}0.9$, $\beta_2{=}0.999$, weight decay 0.05 \\
Learning rate     & $1{\times}10^{-5}$, cosine decay \\
Gradient clipping & 1.0 \\
Precision / GPUs  & bfloat16 / 8 NVIDIA A100 \\
Seed  & 42 \\
Checkpoint & last training step \\
\midrule
\multicolumn{2}{c}{\cellcolor{hdrpeach}Objectives} \\
\midrule
\divrow{Alignment loss (Sec.~\ref{sec:restore})} \\
\midrule
Frame representation & average over the patch features or visual tokens of each frame \\
Layers $S$           & e.g., 20--22 for \molmo, 18--20 for \qwenthreefivenine \\
Margin $\delta$      & 0.20 for Molmo2 models, 0.05 for all other models \\
Weight $\lambda_{\text{align}}$ & 3.0 \\
\midrule
\divrow{Order loss (Sec.~\ref{sec:use})} \\
\midrule
Representation       & final token representation at the last LLM layer \\
Positive view        & one randomly chosen frame dropped \\
Negative views       & reverse, shuffle \\
Temperature $\tau$   & 0.1 \\
Weight $\lambda_{\text{order}}$ & 1.0 \\
\midrule
\divrow{KL term (Sec.~\ref{sec:objective})} \\
\midrule
Captions             & generated by the baseline model \\
Caption prompt       & “Describe this video in one sentence." \\
Weight $\lambda_{\text{KL}}$ & 1.0 \\
\bottomrule
\end{tabular}
\label{tab:training_settings}
\end{table}
\newpage
\section{Benchmark Details}
\label{sec:supp_benchmarks}

\subsection{Temporal reasoning benchmarks}

\subsubsection{TimeBlind}
\label{supp:timeblind}
\begin{figure}[H]
\begin{exbox}{TimeBlind}
\exnote{Top: video~1. Bottom: video~2.}\par
\includegraphics[width=\linewidth]{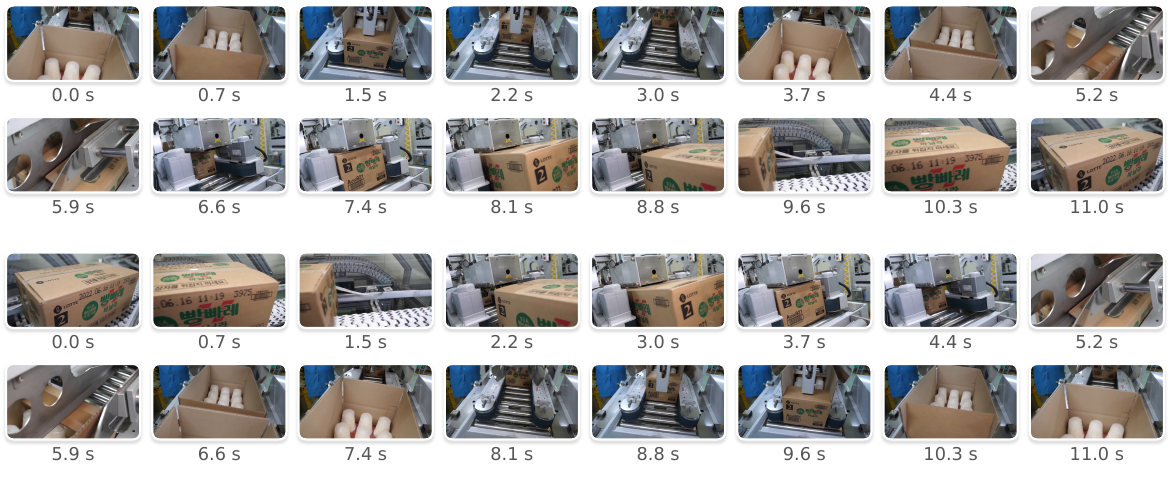}\par
\exq{Q1}{How does the box's state change?}
\exopts{A. It goes from open to closed. \par B. It goes from closed to open.}
\exans{video~1 \exright{A} \quad video~2 \exright{B}}
\exq{Q2}{How does the box's state change?}
\exopts{A. It goes from closed to open. \par B. It goes from open to closed.}
\exans{video~1 \exright{B} \quad video~2 \exright{A}}
\begin{exscoring}
\item \exmetric{Acc} each of the four trials, i.e., each question on each video, counts on its own.
\item \exmetric{Q-Acc} a question counts only if it is answered correctly for both videos.
\item \exmetric{V-Acc} a video counts only if both of its questions are answered correctly.
\item \exmetric{I-Acc} the instance counts only if all four trials are correct. As the correct answer flips between the two videos, a model that gives the same answer for both videos never gets an instance correct.
\end{exscoring}
\end{exbox}
\caption{\textbf{Scoring on TimeBlind.} One instance with two videos and two complementary questions, scored by Acc, Q-Acc, V-Acc, and I-Acc.}
\label{fig:score_timeblind}
\end{figure}

TimeBlind~\cite{timeblind} uses minimal pairs to evaluate whether MLLMs understand how events unfold over time. Each of its $600$ instances consists of two videos with nearly identical static content but a different temporal structure, and two questions whose correct answers flip between the two videos (Fig.~\ref{fig:score_timeblind}). The questions are either yes/no or two-choice questions, and span $11$ categories at three levels: events (fine-grained actions and state transitions), event attributes (speed, force, magnitude, duration, direction, and repetition), and structural event logic (temporal topology, causal contingency, and cross-event comparison).
The model sees one video and one question at a time, such that each instance yields four trials. Acc is the accuracy over all trials. Q-Acc counts a question as correct only if the model answers it correctly for both videos, which requires telling the two videos apart, as the correct answer flips between them. V-Acc instead counts a video as correct only if the model answers both of its questions correctly. I-Acc counts an instance as correct only if all four trials are correct, and is therefore the strictest metric.

\newpage

\subsubsection{Vinoground}
\label{supp:vinoground}
\begin{figure}[H]
\begin{exbox}{Vinoground}
\exnote{Text score. Top: video~1. Bottom: video~2.}\par
\includegraphics[width=\linewidth]{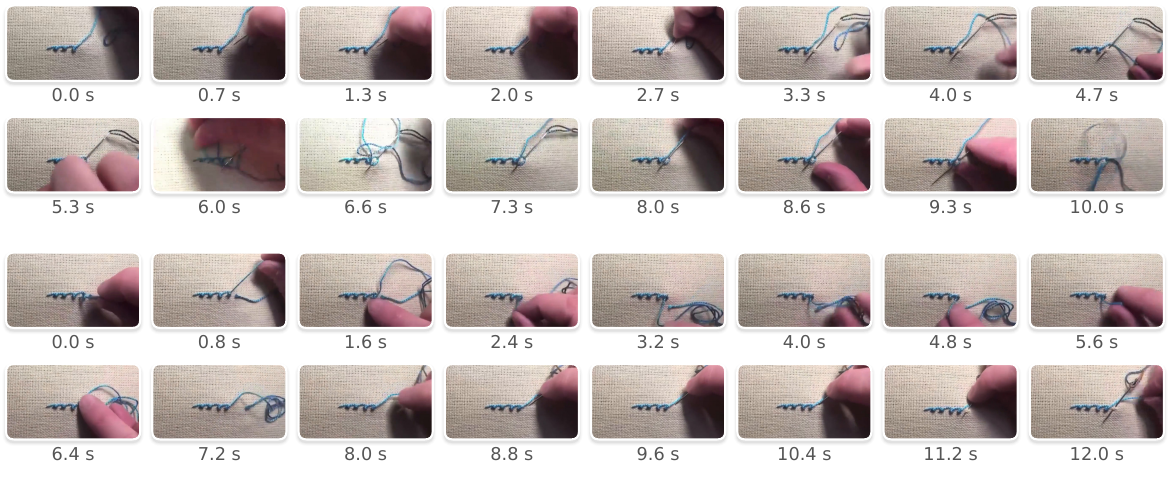}\par
\exq{Q}{Which caption best describes this video?}
\exopts{A. a person first uses a needle to poke the yarn through the fabric before he ties a knot with the yarn \par B. a person first ties a knot with the yarn before he uses a needle to poke the yarn through the fabric}
\exans{video~1 \exright{A} \quad video~2 \exright{B}}
\medskip
\exnote{Video score. Both videos, concatenated with a $2$-second black screen.}\par
\includegraphics[width=\linewidth]{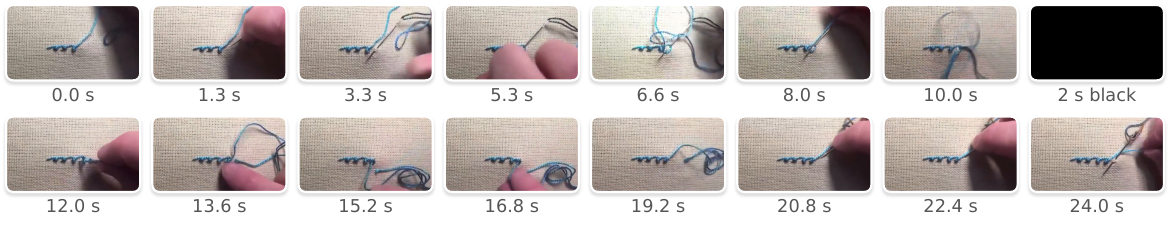}\par
\exq{Q1}{Which part of the video matches the caption ``a person first uses a needle to poke the yarn through the fabric before he ties a knot with the yarn''?}
\exopts{A. Before the black screen. \par B. After the black screen.}
\exans{\exright{A}}
\exq{Q2}{Which part of the video matches the caption ``a person first ties a knot with the yarn before he uses a needle to poke the yarn through the fabric''?}
\exopts{A. Before the black screen. \par B. After the black screen.}
\exans{\exright{B}}
\begin{exscoring}
\item \exmetric{Text} the pair counts only if the correct caption is chosen for both videos.
\item \exmetric{Video} the pair counts only if the correct part of the video is chosen for both captions.
\item \exmetric{Group} the pair counts only if both its text and video scores are correct.
\end{exscoring}
\end{exbox}
\caption{\textbf{Scoring on Vinoground.} One counterfactual pair, scored by the text score (one video, both captions), the video score (one caption, both videos concatenated), and the group score.}
\label{fig:score_vinoground}
\end{figure}

Vinoground~\cite{vinoground} consists of $500$ counterfactual pairs of short videos and captions. The two captions of a pair contain the same words in a different order, e.g., the same two actions in reverse order, and each caption describes one of the two videos (Fig.~\ref{fig:score_vinoground}). Each pair belongs to one of three major categories (object, action, and viewpoint), and may also belong to one or more of four minor categories (interaction, cyclical, spatial, and contextual).
For the text score, the model is given one video and both captions, and a pair is counted as correct only if the model chooses the correct caption for both videos. For the video score, the model is given one caption and both videos, which are concatenated into a single video with a $2$-second black screen in between, and a pair is counted as correct only if the model chooses the correct part of the video, i.e., before or after the black screen, for both captions. The group score counts a pair as correct only if both its text and video scores are correct.

\newpage

\subsubsection{TOMATO}
\label{supp:tomato}
\begin{figure}[H]
\begin{exbox}{TOMATO}
\exnote{Reasoning type: direction. Video type: object.}\par
\includegraphics[width=\linewidth]{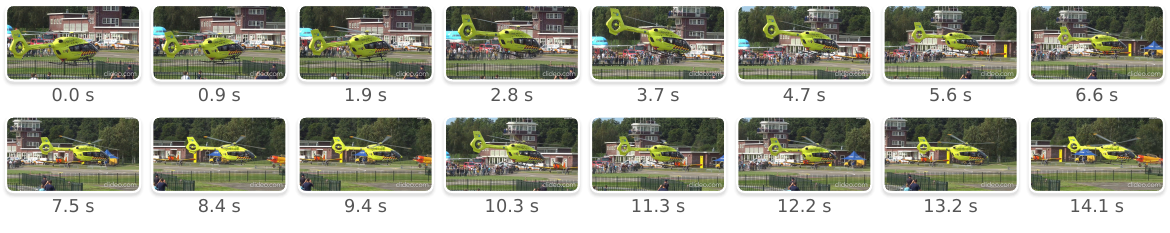}\par
\exq{Q}{What directional shifts can be observed in the helicopter's motion from the footage?}
\exopts{A. Upwards then leftwards. \par B. Leftwards then downwards. \par C. Rightwards then leftwards. \par D. Downwards then upwards \par E. Upwards then downwards. \par F. Upwards then rightwards.}
\exans{\exright{F}}
\begin{exscoring}
\item \exmetric{Accuracy} the question counts as correct if the option letter in the reply is the answer. The accuracy is computed over all $1{,}484$ questions, and is also reported per reasoning type and per video type, where this question counts toward direction and object.
\end{exscoring}
\end{exbox}
\caption{\textbf{Scoring on TOMATO.} One multiple-choice question, scored by accuracy.}
\label{fig:score_tomato}
\end{figure}

TOMATO~\cite{tomato} evaluates visual temporal reasoning with $1{,}484$ human-annotated multiple-choice questions on $1{,}417$ videos (Fig.~\ref{fig:score_tomato}). The questions cover six reasoning types, i.e., rotation, direction, velocity and frequency, shape and trend, visual cues, and action count, and the videos are of three types: human, object, and simulated. We report the accuracy over all questions, along with its breakdown by reasoning type.

\newpage

\subsubsection{TempCompass}
\label{supp:tempcompass}
\begin{figure}[H]
\begin{exbox}{TempCompass}
\exnote{Temporal aspect: direction. This is the reversed copy of the video, i.e., the chef takes the bread off the burger.}\par
\includegraphics[width=\linewidth]{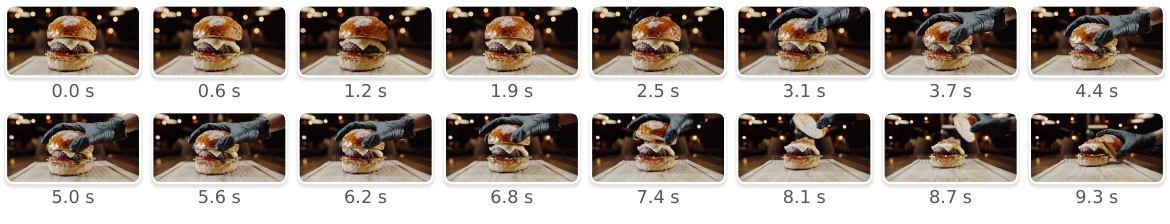}\par
\exq{Multiple-choice}{Which action is the chef performing with the bread?}
\exopts{A. putting it on top of the burger \par B. picking it up from the burger \par C. inserting it inside the burger}
\exans{\exright{B}}
\exq{Yes/no}{Is the chef removing the bread from the burger?}
\exans{\exright{yes}}
\exq{Caption matching}{Which caption matches the video better?}
\exopts{Caption A: The chef is removing the bread from the top of the burger. \par Caption B: The chef is putting the bread on top of the burger.}
\exans{\exright{Caption A}}
\exq{Caption generation}{A video and multiple pieces of information will be provided to you. One of these pieces of information matches the content of the video, while the remaining ones do not. Your objective is to pinpoint the information that is in harmony with the video and craft a suitable video caption. Ensure that the generated video caption is brief.}
\exopts{Information A: \{'subject': 'chef', 'direction': 'removing it from the top of the burger'\} \par Information B: \{'subject': 'chef', 'direction': 'putting it on top of the burger'\} \par Information C: \{'subject': 'chef', 'direction': 'putting it inside the burger'\} \par Information D: \{'subject': 'chef', 'direction': 'throwing it away'\} \par Generated Caption:}
\exans{\exright{A}, judged from the generated caption}
\begin{exscoring}
\item \exmetric{Multiple-choice, yes/no, caption matching} the reply is matched to an answer option by rule. If no option matches, the LLM judge decides whether the reply agrees with the ground-truth answer.
\item \exmetric{Caption generation} the LLM judge answers the multiple-choice question using the generated caption as context, and the caption counts as correct if the judge picks the correct answer.
\item \exmetric{Overall} the accuracy over all $7{,}540$ questions, pooled across the four formats.
\end{exscoring}
\end{exbox}
\caption{\textbf{Scoring on TempCompass.} One video with a question in each of the four formats, scored by accuracy.}
\label{fig:score_tempcompass}
\end{figure}

TempCompass~\cite{tempcompass} evaluates five temporal aspects, i.e., action, speed, direction, attribute change, and event order, on $410$ videos. Many of these videos come in conflicting pairs or triplets that share the same static content but differ in one temporal aspect, e.g., a video and its reversed copy. The $7{,}540$ questions come in four formats: multiple-choice ($1{,}580$), yes/no ($2{,}453$), caption matching ($1{,}503$), and caption generation ($2{,}004$) (Fig.~\ref{fig:score_tempcompass}). We report the overall accuracy over all $7{,}540$ questions. For multiple-choice, yes/no, and caption matching, the reply is first matched to an answer option by rule, and if no option matches, an LLM judge decides whether the reply agrees with the ground-truth answer. For caption generation, the LLM judge answers the multiple-choice question using the generated caption as context, such that the caption counts as correct if the judge picks the correct answer. Since the original judge (\texttt{gpt-3.5-turbo-1106}) is no longer available, we use \texttt{gpt-4o-mini}~\cite{gpt4omini}.

\newpage

\subsubsection{Video-Index}
\label{supp:videoindex}
\begin{figure}[H]
\begin{exbox}{Video-Index}
\exnote{Capability group: perception. This question comes from TOC-Bench.}\par
\includegraphics[width=\linewidth]{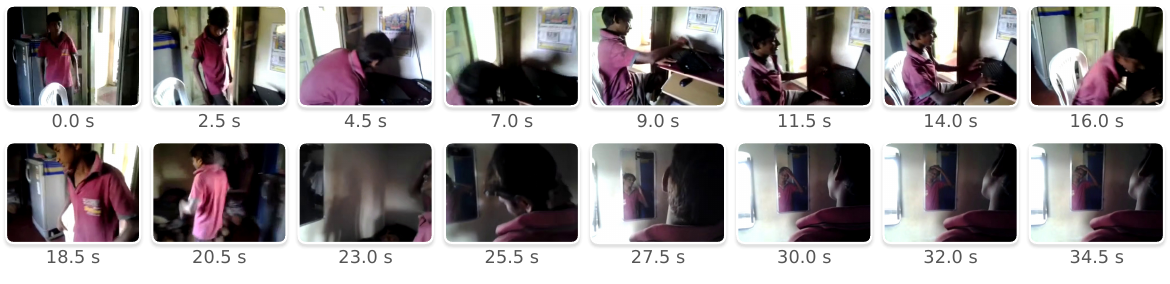}\par
\exq{Q}{Does refrigerator ever leave the frame in the video?}
\exopts{A. refrigerator never leaves the frame \par B. refrigerator does leave the frame}
\exans{\exright{B}}
\begin{exscoring}
\item \exmetric{Accuracy} each question counts on its own, and the accuracy is the mean over all $840$ questions. It is also reported per capability group, where this question counts toward perception, and per video duration.
\end{exscoring}
\end{exbox}
\caption{\textbf{Scoring on Video-Index.} One multiple-choice question, scored by accuracy.}
\label{fig:score_videoindex}
\end{figure}

Video-Index~\cite{video-index} is a benchmark of $840$ multiple-choice questions selected from $76$ existing video benchmarks, with $210$ questions in each of four capability groups: perception, temporal, spatial and physical, and reasoning and knowledge (Fig.~\ref{fig:score_videoindex}). To select these questions, Video-Index applies shortcut attacks, e.g., answering from the question and answer options without the video, and keeps the hardest questions on which these attacks fail. We report the overall accuracy, along with its breakdown by capability group and video duration (Fig.~\ref{fig:videoindex}).

\newpage

\subsection{Temporal grounding}

\subsubsection{S-EMBER}
\label{supp:sember_bench}
\begin{figure}[H]
\begin{exbox}{S-EMBER}
\exnote{Egocentric video of $7{:}40$ minutes. The question is asked at $2{:}39$, so the model sees only $0{:}00$--$2{:}39$.}\par
\includegraphics[width=\linewidth]{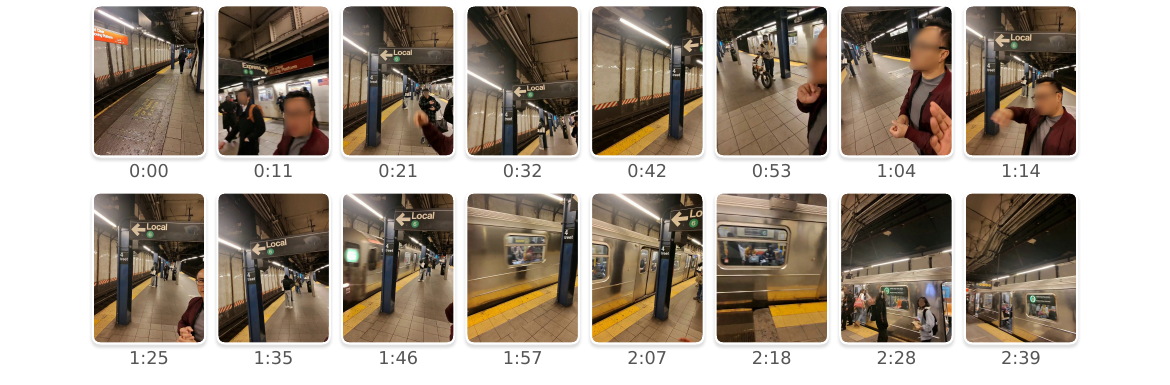}\par
\exq{Q}{How long was I by the train platform before the first local train arrived?}
\exq{Reference answer}{You were standing by the train platform for 1 minute and 35 seconds before the first local train arrived.}
\exq{Ground-truth window}{$0{:}10$--$1{:}45$}
\begin{exscoring}
\item \exmetric{R1@0.5} the question counts as correct if the predicted time window has an IoU of at least $0.5$ with the ground-truth window ($0{:}10$--$1{:}45$), regardless of whether the answer is correct.
\item \exmetric{Answer accuracy} the question counts as correct if an LLM judge finds that the free-form answer agrees with the reference answer.
\end{exscoring}
\end{exbox}
\caption{\textbf{Scoring on S-EMBER.} One question about the part of a long egocentric video seen so far, scored by R1@0.5 and answer accuracy.}
\label{fig:score_sember}
\end{figure}

S-EMBER~\cite{sember} evaluates temporal grounding in long egocentric videos with $9{,}448$ questions on $3{,}141$ videos recorded with smart glasses. The questions span eight types: time duration, temporal ordering, visual detail recall, location trace, counting objects or events, spatial-aware reasoning, sequential action, and object comparison. Each question is asked at a given time in the video, and the model sees the video only up to that time. The model outputs a free-form answer and a time window $[\text{start}, \text{end}]$ that supports it (Fig.~\ref{fig:score_sember}). We report R1@0.5, i.e., the percentage of questions for which the predicted window has an IoU of at least $0.5$ with the ground-truth window, regardless of whether the answer is correct. We also report the answer accuracy, i.e., the percentage of questions for which an LLM judge, Gemini~3.1 Flash-Lite, finds that the answer agrees with the reference answer. The results are in Sec.~\ref{supp:sember}.

\subsection{General understanding}

To evaluate whether our method preserves general understanding, we use Video-MME, MMMU, and DREAM-1K.

\subsubsection{Video-MME}
\label{supp:videomme}
\begin{figure}[H]
\begin{exbox}{Video-MME}
\exnote{Short video of $53$ seconds, with three questions.}\par
\includegraphics[width=\linewidth]{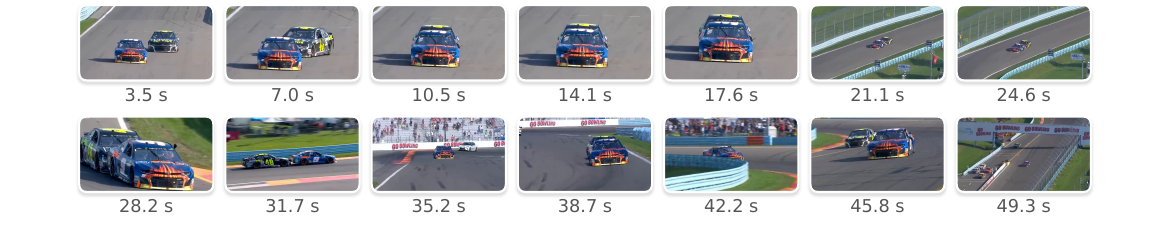}\par
\exq{Q1}{What happened to the blue car with a decoration of fire on the hood?}
\exopts{A. Its tire blew out and cannot move. \par B. It ran out of fuel. \par C. It was caught on fires. \par D. None of the above.}
\exans{\exright{B}}
\exq{Q2}{Which of the following sentences is accurate based on the video?}
\exopts{A. There are no cars on the road except these two cars. \par B. The broken car restarted by itself. \par C. The green and black car gives the front car a push to the start/finish line. \par D. None of the above.}
\exans{\exright{C}}
\exq{Q3}{What are the red texts recognized on the white wall?}
\exopts{A. GO BOWLING. \par B. DO BOWLING. \par C. GO DOWLING. \par D. DO DOWLING.}
\exans{\exright{A}}
\begin{exscoring}
\item \exmetric{Accuracy} each question counts on its own, and the accuracy is computed over all $2{,}700$ questions.
\end{exscoring}
\end{exbox}
\caption{\textbf{Scoring on Video-MME.} One short video with three multiple-choice questions, scored by accuracy.}
\label{fig:score_videomme}
\end{figure}

Video-MME~\cite{videomme} evaluates general video understanding with $2{,}700$ multiple-choice questions on $900$ videos, i.e., three questions per video, each with four options (Fig.~\ref{fig:score_videomme}). The videos span six visual domains and three durations: short (under $2$ minutes), medium ($4$ to $15$ minutes), and long ($30$ to $60$ minutes). We report the accuracy over all $2{,}700$ questions.

\subsubsection{MMMU}
\label{supp:mmmu}
\begin{figure}[H]
\begin{exbox}{MMMU}
\exnote{Discipline: business. Subject: marketing.}\par
\begin{center}\includegraphics[width=0.45\linewidth]{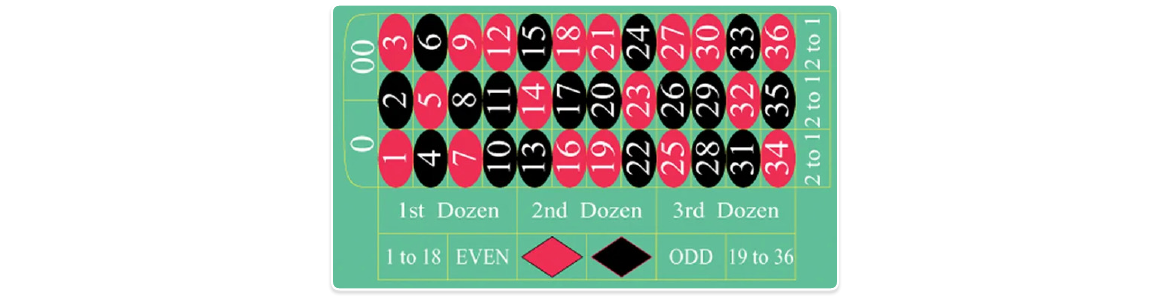}\end{center}
\exq{Q}{The casino game, roulette, allows the gambler to bet on the probability of a ball, which spins in the roulette wheel, landing on a particular color, number, or range of numbers. The table used to place bets contains of 38 numbers, and each number is assigned to a color and a range. Compute the probability of winning the following type of bets: Betting on three numbers in a line, as in 1-2-3}
\exopts{A. 1/38 \par B. 2/38 \par C. 3/38 \par D. 6/38}
\exans{\exright{C}}
\begin{exscoring}
\item \exmetric{Accuracy} each question counts on its own, and the accuracy is computed over all $900$ questions of the validation split.
\end{exscoring}
\end{exbox}
\caption{\textbf{Scoring on MMMU.} One multiple-choice question on an image, scored by accuracy.}
\label{fig:score_mmmu}
\end{figure}

MMMU~\cite{mmmu} evaluates college-level understanding of images with questions, mostly multiple-choice, from $30$ subjects across six disciplines: art and design, business, science, health and medicine, humanities and social science, and tech and engineering (Fig.~\ref{fig:score_mmmu}). We report the accuracy over the $900$ questions of its validation split.

\subsubsection{DREAM-1K}
\label{supp:dream1k}
\begin{figure}[H]
\begin{exbox}{DREAM-1K}
\exnote{Animation of $4.1$ seconds with two shots.}\par
\includegraphics[width=\linewidth]{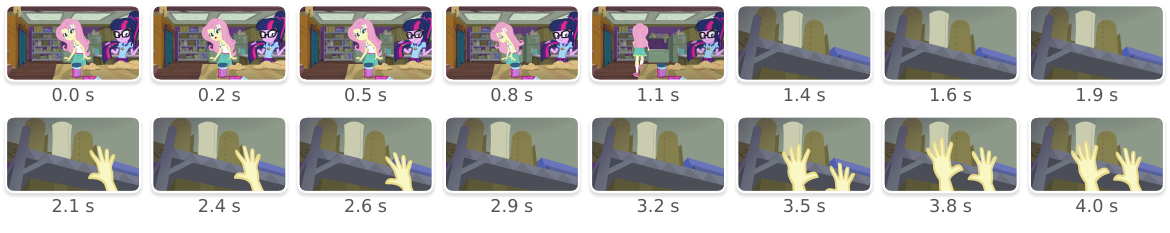}\par
\exq{Prompt}{Describe the video in detail.}
\exq{Reference description}{The girl with pink hair is saying something as she walks backwards, the girl with black hair blinks as she looks ahead. The camera cuts to the top of a bookshelf, a hand reaches up, not able to reach anything, then two hands reach up, still unable to reach anything.}
\exq{Reference events}{}
\exopts{1. The girl with pink hair walks backwards \par 2. The girl with black hair blinks \par 3. A hand reaches up to the top of the bookshelf \par 4. Two hands reach up towards the top of the bookshelf}
\begin{exscoring}
\item \exmetric{Recall} the fraction of the four reference events that the generated description entails, judged by an LLM.
\item \exmetric{Precision} the LLM extracts the events from the generated description, and precision is the fraction of them that the reference description entails.
\item \exmetric{F1} the harmonic mean of recall and precision, each averaged over the $200$ videos of each source and then over the five sources.
\end{exscoring}
\end{exbox}
\caption{\textbf{Scoring on DREAM-1K.} One video with its reference description and events, scored by the event-level F1.}
\label{fig:score_dream1k}
\end{figure}

DREAM-1K~\cite{dream1k} evaluates detailed video description on $1{,}000$ videos from five sources, i.e., live-action movies, animation movies, stock videos, YouTube videos, and TikTok-style short videos. Each video has a human-written reference description, and the model is prompted to describe the video in detail. The evaluation extracts the events from both the reference and the generated descriptions, and an LLM judges entailment between them. Recall is the fraction of the reference events that the generated description entails, and precision is the fraction of the events extracted from the generated description that the reference description entails. 
We report the event-level F1, i.e., the harmonic mean of the recall and precision, each averaged over the $200$ videos of each source and then over the five sources (Fig.~\ref{fig:score_dream1k}).

\subsection{Average over five benchmarks}

The average gain of \gainup{4.4} on \molmo is the mean of its gains in the main metric of each of the five temporal reasoning benchmarks in Table~\ref{tab:main}, i.e., $+6.8\%$ on TimeBlind I-Acc, $+6.4\%$ on Vinoground Group, $+4.9\%$ on TOMATO accuracy, $-0.1\%$ on TempCompass overall accuracy, and $+3.9\%$ on Video-Index overall accuracy.

\end{document}